\documentclass[referee,pdflatex,sn-basic]{sn-jnl}

\usepackage{graphicx}
\usepackage{amsmath,amssymb,amsfonts}
\usepackage{booktabs}
\usepackage{longtable}
\usepackage{array}
\usepackage{tabularx}
\usepackage{calc}
\usepackage{placeins}
\usepackage{needspace}
\usepackage{etoolbox}
\makeatletter
\patchcmd{\@maketitle}{\else\vskip21pt\fi}{\else\vskip0pt\fi}{}{\PackageError{review}{Title spacing patch failed}{Check the journal class version.}}
\patchcmd{\@maketitle}{\removelastskip\vskip20pt}{\removelastskip\vskip0pt}{}{\PackageError{review}{Title spacing patch failed}{Check the journal class version.}}
\patchcmd{\@maketitle}{\vskip20pt}{\vskip8pt}{}{\PackageError{review}{Author spacing patch failed}{Check the journal class version.}}
\patchcmd{\@maketitle}{\removelastskip\vskip24pt}{\removelastskip\vskip8pt}{}{\PackageError{review}{Address spacing patch failed}{Check the journal class version.}}
\patchcmd{\@maketitle}{\removelastskip\vskip24pt}{\removelastskip\vskip4pt}{}{\PackageError{review}{Abstract spacing patch failed}{Check the journal class version.}}
\makeatother
\usepackage{xcolor}

\selectfont
\AtBeginEnvironment{longtable}{%
  \footnotesize\setlength{\tabcolsep}{2.4pt}%
  \sloppy}
\title[Data-Usage Protocols in Industrial Anomaly Detection]{Data-Usage Protocols in Industrial Anomaly Detection: A Critical Review of Comparison Boundaries and Deployment Requirements}

\author[1,2]{\fnm{Jinshan} \sur{Zhang}}\email{zhangjs@dzu.edu.cn}

\author*[1]{\fnm{Weiyou} \sur{Zhang}}\email{zhangweiyou111@163.com}

\author[2]{\fnm{Foo Wah} \sur{Low}}\email{lowfw@utar.edu.my}

\author[2]{\fnm{Hou Kit} \sur{Mun}}\email{munhk@utar.edu.my}

\author[3]{\fnm{Panlong} \sur{Tan}}\email{tanpl@nankai.edu.cn}

\author*[2]{\fnm{Yan Chai} \sur{Hum}}\email{humyc@utar.edu.my}

\affil*[1]{\orgdiv{School of Energy and Mechanical Engineering}, \orgname{Dezhou University}, \orgaddress{\street{No. 566 University Rd. West}, \city{Dezhou}, \postcode{253023}, \state{Shandong}, \country{China}}}

\affil*[2]{\orgdiv{Lee Kong Chian Faculty of Engineering and Science}, \orgname{Universiti Tunku Abdul Rahman}, \orgaddress{\street{Jalan Sungai Long, Bandar Sungai Long}, \city{Kajang}, \postcode{43000} \state{Selangor}, \country{Malaysia}}}

\affil[3]{\orgname{Haihe Laboratory of Information Technology Application Innovation}, \orgaddress{\street{East of Haiyuan East Road}, \city{Tianjin}, \postcode{300459}, \state{Tianjin}, \country{China}}}

\abstract{Few-shot, zero-shot and training-free industrial anomaly detectors can use different information before and during scoring. This critical review defines a twelve-field data-usage protocol covering target sample roles, source supervision, model priors, adaptation, reference construction, test access and alarm provenance. Source-linked evidence from 33 settings in 30 papers supports rules for assessing whether results are comparable for a stated claim. On the MVTec Anomaly Detection dataset, MuSc's reported image-level area under the receiver operating characteristic curve exceeds WinCLIP's by 6.0 percentage points under their published protocols. MuSc's dependence on other test images limits the result's relevance to immediate single-part inspection. A published pool-partition experiment quantifies the trade-off between discrimination, latency and memory. For an illustrative budget of 240 expected false alarms per 99,950 normal parts, a rank-based threshold construction requires at least 416 exchangeable normals for calibration. Independent verification requires at least 1,247 normal parts for a one-sided 95\% confidence bound if zero false alarms are observed. The protocol, evidence ledger and reporting checklist connect benchmark results to the conditions required for deployment claims.}


\begin{document}
\maketitle

\FloatBarrier
\section{Introduction}\label{sec:introduction}

Industrial anomaly detection (IAD) supports surface inspection, assembly-completeness verification, geometric quality control, and
traceable production decisions \citep{zJ2RZM9HY}. Unlike closed-set object detection or semantic segmentation, the anomalous class is not a stable list of defect categories. An anomaly is a deviation relative to product design,
process conditions, camera configuration, material state, and quality policy \citep{zUVC32UTQ,z4XGIF7MH}. Defects may appear as tiny scratches, contamination, dents, missing parts, incorrect assembly, transparent-edge distortions, reflections, local deformations, or logical inconsistencies among components. New products often have no real defects before launch, and historical defects rarely cover future failure modes \citep{zNQXFQUVV}. Normal-only and one-class learning have consequently become common starting points \citep{zNQXFQUVV,zUVC32UTQ,z4XGIF7MH}.

The central difficulty is not merely the scarcity of defect samples. Anomalies are open-ended \citep{zUVC32UTQ,z4XGIF7MH}; their meaning depends on product specifications, process windows, imaging conditions, and quality policy. A visual deviation that warrants an alarm on one line may be acceptable variation on another \citep{zEZG26X3Z,z8EJZ39SW}. IAD is thus simultaneously a representation problem and a systems problem: the detector must identify a deviation, while the surrounding system must determine what evidence is admissible, where the alarm threshold lies, and who is responsible for the decision.

This systems character is especially consequential in high-mix, low-volume (HMLV) manufacturing. Products change frequently, so a new inspection system may have to start with only a small set of normal observations collected during first-piece inspection. A requirement for a large normal corpus, model retraining, and category-specific threshold selection can make data waiting, calibration, and line downtime more costly than the inference itself. Zero-shot and target-training-free solutions shorten initialization, but they move uncertainty to pretrained priors, reference coverage, and threshold portability. The sample budget is consequently an operational variable, jointly constrained by product-onboarding time, quality risk, and maintenance responsibility
\citep{z8EJZ39SW,zEZG26X3Z}.

As the field has moved from convolutional reconstruction to pretrained embeddings, external memories, vision foundation models, and large vision-language models (LVLMs)
\citep{zEZG26X3Z}, architecture taxonomies have remained useful for explaining how anomaly scores are produced. They are less informative about the conditions under which those scores can be trusted. The review consequently separates two complementary questions. Technical mechanisms explain how a detector works; data-usage protocols specify what the detector has observed, updated, stored, and calibrated before deployment. Both perspectives are needed for a fair comparison.

The Protocol Matrix, reporting checklist, and deployment roadmap are analytical instruments distilled from recurring practices, failure modes, and reporting gaps in the literature. They are neither a new detection algorithm nor a claim of mandatory community consensus. Their purpose is to make the evidence and evaluation premises behind published results visible, comparable, and revisable.

The central comparison rule concerns the claim being made. An algorithmic advantage requires either matched information resources or a controlled account of the resources that differ. A cross-protocol comparison is still useful when the additional supervision, target access, latency and calibration cost are reported as part of the outcome. This distinction keeps fair algorithm comparison separate from operational choice.

Five contributions are presented.
\begin{enumerate}
\item A twelve-field data-usage protocol vector \(\boldsymbol{\mathcal{P}}\) is defined for individual industrial anomaly detection settings. Operational rules are specified for recording how examples are selected, what information is used for fitting and scoring, and how an alarm threshold is set.
\item Full-normal, few-normal, and zero-target-normal methods are synthesized according to the information used at each stage. Distinct dependencies on source supervision, fitted reference statistics, other test images, and product-specific knowledge are identified within methods reported under the same shot label.
\item A reusable evidence base on the information requirements of industrial anomaly detection is established from 33 settings reported in 30 papers. Protocol assignments can be independently reassessed and revised at the field level, and additional settings can be incorporated using the same coding rules.
\item A decision procedure for comparability is developed and applied to six published settings on MVTec AD. The reported 6.0-percentage-point image-level AUROC gap between MuSc and WinCLIP is classified as conditional on their published scoring protocols. MuSc's access to other test images is identified as incompatible with immediate single-part inspection.
\item Sample-size requirements are derived for an illustrative false-positive rate of approximately 0.24\%. A minimum of 416 exchangeable normal samples is obtained for rank-based threshold calibration, and 1,247 independent normal parts are required for a one-sided 95\% verification with zero observed false alarms. A tiered reporting checklist is provided for documenting these and other deployment conditions.
\end{enumerate}

\subsection{The General Problem: Comparison Under Unequal Information Budgets}

The difficulty addressed here is not specific to industrial inspection. Whenever empirical results are compared across studies, the comparison is only as sound as the assumption that the studies consumed comparable information. That assumption can fail. A language model evaluated with access to retrieved context is not competing on the same terms as one evaluated without it. A segmentation model fine-tuned on the test domain is not competing on the same terms as one transferred zero-shot. A clinical detector calibrated against held-out patient data is not competing on the same terms as one whose decision threshold was chosen by inspecting the test labels. In each case the reported number is real, but the protocol that produced it differs, and the difference is usually documented only partially.

Four properties make this problem general rather than domain-specific. First, the information budget of a method is multi-dimensional: it includes data volume, supervision type, which parameters are updated, what is retained at inference, what may be observed at test time, and how the decision threshold is obtained. Second, these dimensions are not interchangeable, so a single scalar such as ``amount of training data'' cannot summarize them. Third, the dimensions are sometimes reported in a vocabulary that names the mechanism but not the protocol: a paper will describe mutual scoring across unlabelled test samples without stating that its inference is transductive. Fourth, a leaderboard can mix protocols when it records scores without their information-use conditions.

Industrial visual inspection exposes these issues sharply because normal references, source defects, product specifications and unlabeled test pools are all legitimate but different resources. The general concern about leakage and evaluation validity predates this review. Cawley and Talbot analyze selection bias, and Kapoor and Narayanan organize leakage mechanisms and model information sheets \citep{z2S5NREA5,kapoor_leakage_2023}. The contribution here is a domain-specific mapping from these concerns to dense anomaly scoring, normal-reference memory, product knowledge and operational thresholds. Transfer to other domains is a research direction, not a validation result of this review (Section~\ref{sec:limitations}).

\begin{figure}[t]
\centering
\includegraphics[width=\textwidth,height=0.78\textheight,keepaspectratio]{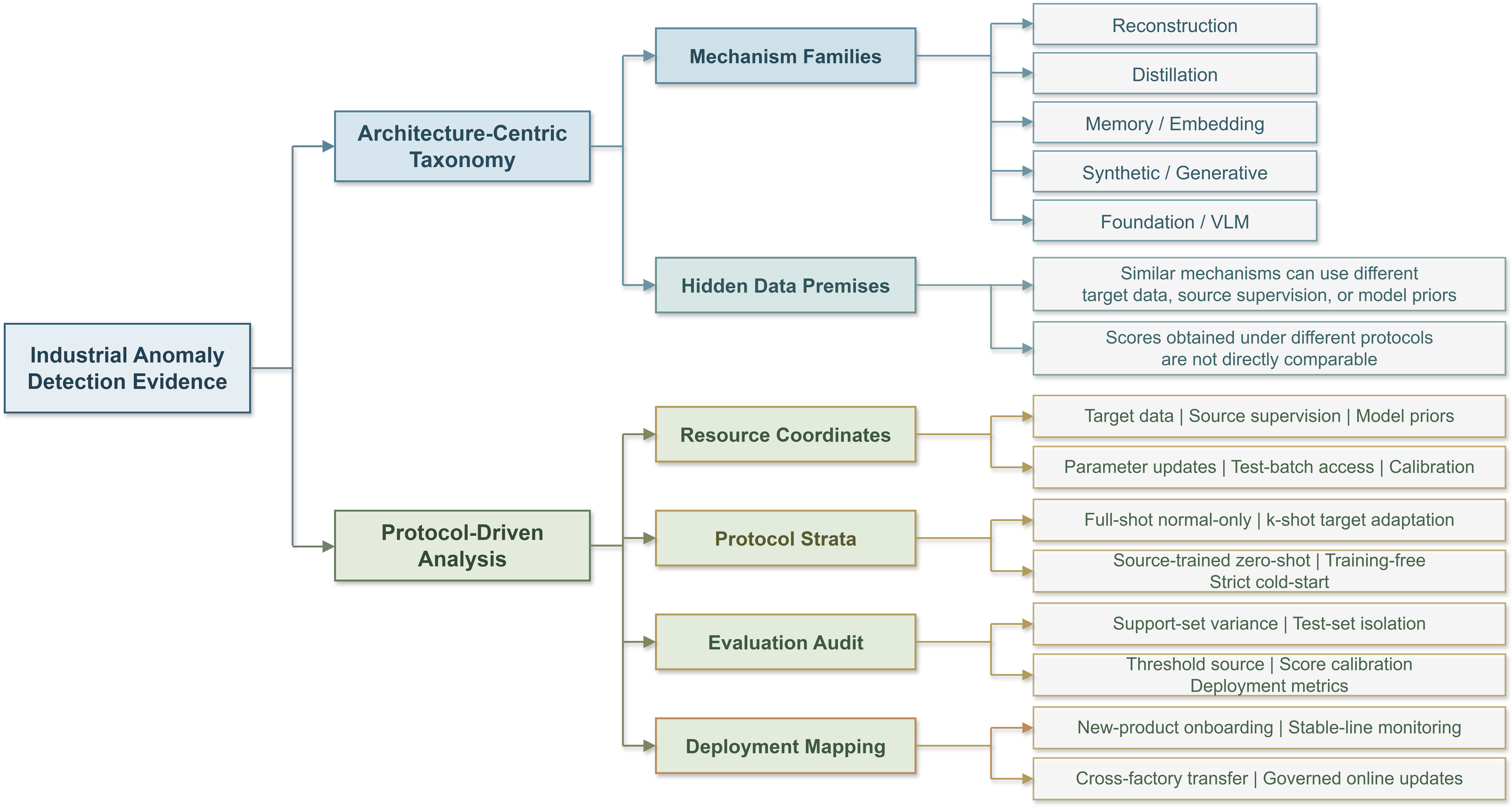}
\caption{Two complementary views of industrial anomaly detection. An architecture-centric taxonomy explains how an anomaly score is produced; a protocol-driven analysis records the data, supervision and calibration premises under which that score may be compared with another}\label{fig:overview}
\end{figure}

The review follows a question-driven structure. It begins with the industrial problem and the limits of architecture-centred organization. The discussion then develops the protocol perspective, tests it against full-shot, few-shot, and zero-shot evidence, examines the conditions for valid comparison, and links evaluation to deployment and future research. Figure~\ref{fig:overview} presents the two complementary views used throughout the paper. Architecture-centric taxonomies clarify reconstruction, distillation, memory, synthesis, and foundation-model mechanisms, but leave resource differences implicit. A protocol-driven account exposes target data, source supervision, model priors, updates, test-batch access, calibration, and deployment assumptions, thereby showing which results are directly comparable.

\subsection{Notation}

Table~\ref{tab:nomenclature} lists the symbols used throughout the review. The components of the protocol vector \(\boldsymbol{\mathcal{P}}\) are summarized here and defined in Section~\ref{sec:protocol-framework}, so that the evaluation and deployment chapters can be read independently.

\begin{longtable}{@{}p{0.115\textwidth}p{0.315\textwidth}p{0.50\textwidth}@{}}
\caption{Nomenclature. The first block defines the observed setting; the second block defines the target data-usage protocol; the third block defines provenance variables.}\label{tab:nomenclature}\\
\toprule
Symbol & Meaning & Notes \\
\midrule
\endfirsthead
\toprule
Symbol & Meaning & Notes \\
\midrule
\endhead
\multicolumn{3}{@{}l}{\textit{Study-level quantities}}\\
\(t\) & Target product category & The category being inspected \\
\(s(x)\) & Image-level anomaly score & Higher values indicate greater deviation \\
\(M(x)\) & Pixel-level anomaly map & Localized anomaly evidence \\
\(D_t^N,\;D_t^A\) & Target normal and anomaly images & Available data for category \(t\) \\
\(D_s\) & Source industrial data & Data outside the target category \\
\midrule
\multicolumn{3}{@{}l}{\textit{Protocol vector \(\boldsymbol{\mathcal{P}}\) (target data-usage)}}\\
\(N_t\) & Target normal data & \(0\), exact \(k\), or all; the number of target normal images available \\
\(A_t\) & Target anomaly data & Whether target defects, labels, or masks enter training, selection, or calibration \\
\(S_s\) & Source-stage data and supervision & Normal images, anomaly labels, masks, text, or expert outputs consumed before target evaluation \\
\(U_\theta\) & Parameter update & Components updated: detector, student, prompt, adapter, LoRA, prototype, or discriminator \\
\(M_t\) & Memory / reference & Target reference used for comparison: gallery, coreset, prototype, subspace, index, or in-context example \\
\(B_t\) & Other target-test access & Per-sample, causal history, joint test pool, or unverified; timing and update rules recorded \\
\(T_t\) & Threshold policy & Alarm threshold and the data source it was derived from \\
\(C_t\) & Calibration and model selection & Checkpoints, score normalization, fusion weights, post-processing \\
\(D_{\mathrm{op}}\) & Deployment assumptions & Cycle time, sensing, compute, economic loss, human review, update and rollback \\
\midrule
\multicolumn{3}{@{}l}{\textit{Provenance variables}}\\
\(A_{\mathrm{syn}}\) & Synthetic anomaly prior & Rule-based corruption, feature noise, GAN, diffusion, cross-domain injection \\
\(P_{\mathrm{pre}}\) & Pretraining prior & ImageNet, CLIP, DINO, SAM, diffusion, or LVLM priors \\
\(K_t\) & Target-specific engineering knowledge & CAD, BOM, quality manuals, tolerances, defect vocabulary, and their versions \\
\midrule
\multicolumn{3}{@{}l}{\textit{Evaluation and cost quantities}}\\
\(S_{\mathrm{cal}}\) & Calibrated operating performance & Performance under an alarm policy fixed before target testing \\
\(C_{\mathrm{boot}},\;C_{\mathrm{run}}\) & Start-up and routine cost & Onboarding cost and steady-state operating cost \\
\(\lambda_i\) & Cost weights & Plant-specific priorities over missed defects, false alarms, and cost terms \\
\midrule
\multicolumn{3}{@{}l}{\textit{Abbreviations}}\\
AUROC & Area under the receiver operating characteristic curve & Threshold-free ranking summary \\
AUPRO & Area under the per-region overlap curve & Region-level localization summary \\
AUPRC & Area under the precision--recall curve & Ranking summary under class imbalance \\
F1-max & Maximum F1 over thresholds & Oracle diagnostic when selected on target test labels \\
FAR & False-alarm rate & Operating-point quantity \\
FPR & False-positive rate & Operating-point quantity \\
IAD & Industrial anomaly detection & \\
LVLM & Large vision-language model & \\
MLLM & Multimodal large language model & \\
PU & Positive--unlabelled & Learning from labelled positives and unlabelled data \\
SOTA & State of the art & \\
\bottomrule
\end{longtable}

\FloatBarrier
\section{Technical Evolution and the Protocol Gap}\label{sec:evolution-gap}

Technical progress in industrial anomaly detection has changed where a detector obtains evidence about normality and defects. Reconstruction and one-class methods typically learn normal variation from a designated target training set. Pretrained backbones supply reusable features, while a target gallery or fitted reference statistics can supply product-specific information \citep{zUVC32UTQ,z4XGIF7MH,zJ2RZM9HY,zBII9PYJ2,zEZG26X3Z,zGHYX8ITJ,z2SHDAWHV}. Language-conditioned methods can also draw on defect descriptions or supervised fitting on source products. Joint-pool methods obtain evidence from other test images during scoring, and additional sensing can reveal defects that are difficult to observe in RGB images \citep{zRQQA3FW2,zR6DYHXEF,zI9RP3Z7D,li_mulsen_2025}. A reduction in target training images can therefore change which evidence is used, where it comes from, and when it becomes available.

The \emph{protocol gap} arises when a benchmark result is used to support a claim with different information requirements, or when the available record leaves those requirements unresolved. WinCLIP, AnomalyCLIP and MuSc each use zero designated target-normal support images in the MVTec AD settings examined here. WinCLIP scores each query with fixed pretrained CLIP and text prompts. AnomalyCLIP tests transfer to MVTec AD with anomaly-aware prompts fitted on VisA. MuSc uses other unlabeled target test images to score a query, making the score dependent on its test pool \citep{zRQQA3FW2,zR6DYHXEF,zI9RP3Z7D}. The published scores describe performance under those settings. A comparison for immediate single-part inspection requires each score to use the information available when the part arrives (Section~\ref{sec:worked-protocol-comparison}).

The distinction also matters when a score is turned into an alarm. Image-level AUROC summarizes ranking across thresholds. Recall at a plant's false-positive budget requires a threshold chosen and independently verified for that budget. The normal images used to construct a reference set, the samples used to calibrate a threshold, and the samples used to verify it have different roles. A low support-image count therefore establishes only one component of the data requirement. The worked example in Section~\ref{sec:engineering-quantification} starts from a line's review capacity and shows how this requirement leads to separate calibration and validation questions.

\subsection{Review Scope and Evidence Coding}

The present work is a critical, framework-driven review rather than an exhaustive systematic review or a meta-analysis of performance. Searches combined industrial and visual anomaly detection, few-shot, zero-shot, training-free, cold-start and benchmark names. IEEE Xplore, ACM Digital Library, SpringerLink, Semantic Scholar, open repositories and backward/forward citation chaining supplied candidate records. The review covers 2016--October 2026, with earlier foundational references. The search and coding choices support explanation of protocol boundaries; they do not define a probability sample of the field.

The bibliography supports the review's conceptual, methodological and application claims. Within it, 116 canonical visual method or evaluation papers form a deduplicated inventory. One paper is counted once in annual composition, including when a conference and preprint version or several method settings are available. The source-linked evidence ledger contains protocol annotations for 33 experimental settings from 30 papers in the inventory. Settings were selected for contrast across target budgets, source supervision, target fitting, fixed versus joint-pool inference, and visual versus multimodal inputs. The case set is purposive, so its counts characterize the extraction.

Each setting was read for all twelve fields. E marks a claim directly stated in the source. R adds a documented interpretation of a passage or mechanism. U marks a field that could not be verified during evidence extraction. Of the 396 protocol field records, 162 were coded as E, 94 as R, and 140 as U (35.4\%). The threshold and calibration/model-selection fields were unverified in 22 and 23 settings, respectively. Exact page matching checks the traceability of the records. Independent semantic double coding remains to be conducted. Nonvisual calibration and process-monitoring studies inform engineering requirements and are outside the visual inventory \citep{heddoub_conformal_2026,gong_fixedfpr_2026,yuan_conformal_2026}.

The inventory supports paper-level summaries of target-normal budgets, scoring dependencies and documented benchmark experiments. The twelve-field ledger describes individual experimental settings. Online Resource~2 provides the inclusion and coding rules for the paper-level summaries.

The source record gives document names, page numbers and document hashes; copyrighted PDFs are not redistributed. Benchmark links record actual experiments supported by passages or result tables. A benchmark named only in related work does not qualify. An unlisted method--benchmark pair remains unverified, not an experimental zero.

Language models assisted in identifying candidate passages and preparing draft field annotations. OpenAI's ChatGPT and Codex assisted drafting and revision. Codex also assisted with figure-formatting code, including accessibility styling for the annual inventory chart. Scripted checks compared the released excerpts with the indicated source pages. The authors retain responsibility for literature selection, field interpretations and the final manuscript. Independent human double coding remains to be conducted.

\begin{table}[htbp]
\centering
\caption{Scope of seven related reviews on common comparison questions. The entries summarize the emphasis of each review and the examples discussed. The same questions are applied across rows.}\label{tab:survey-comparison}
\footnotesize
\begin{tabularx}{\textwidth}{@{}>{\raggedright\arraybackslash}p{0.16\textwidth}>{\raggedright\arraybackslash}X>{\raggedright\arraybackslash}X>{\raggedright\arraybackslash}X@{}}
\toprule
Review & Data and supervision & Test-time evidence & Thresholds and use conditions \\
\midrule
\citet{zUVC32UTQ} & Learning objectives and supervision regimes across anomaly detection & Representative evaluation challenges and datasets & False positives and practical challenges across domains \\
\citet{z4XGIF7MH} & Statistical and deep objectives, including one-class and semi-supervised settings & Common evaluation issues and comparisons between objectives & Explicit false-alarm probability, scoring thresholds and statistical foundations \\
\citet{zJ2RZM9HY} & Industrial method taxonomy with dedicated few-shot and noisy-data settings & Image, pixel and 3D benchmarks; normal-reference matching & Metrics, limitations and industrial application challenges \\
\citet{zBII9PYJ2} & Industrial architectures, pretrained models and multiple supervision regimes & Industrial benchmark and foundation-model examples, including zero-shot approaches & Threshold determination, false-positive control and application constraints \\
\citet{zEZG26X3Z} & Industrial image methods organized by architecture and task & Benchmark and metric comparisons; modality and defect characteristics & Application challenges, with examples of false-positive and throughput concerns \\
\citet{z8EJZ39SW} & Visual anomaly detection and segmentation, including synthetic and scarce data & Classical and deep inspection pipelines, few- and zero-shot examples & Threshold-based methods and real-time inspection considerations \\
\citet{tran_robotics_2026} & Data-efficient visual learning for robotic monitoring & Dynamic scenes, open-set anomalies and relevant datasets & Edge latency, multimodal sensing and robotic middleware \\
\bottomrule
\end{tabularx}
\end{table}

The reviews in Table~\ref{tab:survey-comparison} provide complementary accounts of learning objectives, supervision, benchmarks and operating criteria. The contribution of this review is to connect these dimensions within each reported experimental setting. The twelve-field protocol records the conditions jointly, and the ledger links verifiable assignments to the original studies and marks unresolved fields. The decision procedure then uses those conditions to judge a specific claim. An algorithmic attribution requires control of the relevant information and evaluation conditions. A comparison between systems can characterize a performance--resource trade-off when both configurations are eligible for the stated use. Work on selection bias and leakage informs the assessment of evaluation boundaries \citep{z2S5NREA5,kapoor_leakage_2023}. Section~\ref{sec:comparison-decision} formalizes the claim-specific checks, and Section~\ref{sec:worked-protocol-comparison} applies them to published results.

\section{Problems Identified and Trends Observed in the Literature}\label{sec:gaps-trends}

The literature identifies three comparison failures that the framework addresses. A declared shot count can hide inspection of a larger candidate pool, and training-free inference can still involve fitting target reference statistics. Joint-pool scoring can use information that arrives too late for an immediate reject decision. A maximum F1 score selected using test labels can document discrimination while leaving the actual alarm threshold unvalidated. These failures become consequential as pretrained and multimodal approaches draw on a wider range of evidence. The framework records where each input enters, and the worked cases in Section~\ref{sec:worked-protocol-comparison} show how the resulting evidence changes a comparison.

\section{The Data-Usage Protocol Framework}\label{sec:protocol-framework}

This chapter asks what should define a fair comparison boundary when architecture alone is insufficient. It first keeps the theoretical layer separate from the method catalogue, then develops the protocol vector, decision rules, taxonomy boundaries, and mechanisms through which data-use choices affect performance, cost, and generalization.

\subsection{Formal Definitions, Protocol Vector, and Decision Rules}

Let the target product category be \(t\), with target normal images
\(D_t^N\), target anomaly images and masks \(D_t^A\), and source
industrial data \(D_s\). A detector produces an image score \(s(x)\) and
a pixel anomaly map \(M(x)\).

\textbf{Definition 1 (IAD data-usage protocol).} A protocol is the
complete set of target data, external supervision, update, reference,
evaluation, and operating assumptions required to reproduce a reported
method setting:

\[
\boldsymbol{\mathcal{P}}=(N_t,A_t,S_s,U_\theta,M_t,B_t,T_t,C_t,D_{\mathrm{op}};A_{\mathrm{syn}},P_{\mathrm{pre}},K_t).
\]

The vector is a multi-axis record, not a statistically independent set of coordinates or a single hierarchy. Target-normal availability provides a useful display axis, while the remaining attributes can combine subject to constraints. A target-reference bank requires a stated acquisition source; source-supervised and transductive inference may coexist; and a causal streaming history differs from access to future test samples. No total ordering of information cost is implied. 

The vector follows the path from product onboarding to an alarm decision. \(N_t\) records the number and eligibility of designated target-normal images, together with their actual role. Five quantities are distinguished per category where applicable. The \emph{candidate pool} is the set available or inspected before selection; the \emph{final support} is the selected set available to the reported fit or reference construction; \emph{training data} determine parameters or fitted target statistics; \emph{model-selection data} determine prompts, layers, checkpoints, fusion or other choices; and \emph{calibration data} determine score normalization or the alarm rule. An image may occupy several roles, which must be recorded along with counts, splits and overlap. An independent validation set remains outside these five roles. A report of one final support image leaves the size of the candidate pool unresolved unless the source establishes it. \(A_t\) records real target defects and annotations used in any of these stages. \(S_s\) records source-stage data and supervision. \(U_\theta\) identifies gradient updates and distinguishes them from statistical fitting. \(M_t\) records the references retained or constructed for a query. Thus a frozen backbone can still depend on target data through a fitted subspace or gallery.

The remaining variables describe evaluation and operation. \(B_t\) indicates whether a query may be judged using other unlabeled target samples. \(T_t\) records the alarm threshold and its data source. \(C_t\) covers calibration, checkpoint selection, score normalization, fusion weights, and other model-selection operations. \(D_{\mathrm{op}}\) specifies cycle time, sensing, compute, economic loss, human review, update, and rollback assumptions. Together, these fields prevent a study from reporting only the number of training images while leaving target-data use during inference and decision making implicit.

Three provenance variables record where capability originates. \(A_{\mathrm{syn}}\) describes rule-based corruption, feature noise, GANs, diffusion, or cross-domain anomaly injection. \(P_{\mathrm{pre}}\) describes priors inherited from ImageNet, CLIP, DINO, SAM, diffusion models, or LVLMs. \(K_t\) records target-product computer-aided design (CAD) files, bill-of-materials (BOM) documents, quality manuals, defect vocabularies, tolerance rules, and other non-image engineering knowledge
\citep{z38TUL7DG,z3PV649Z3,zMS7VVL82,zYG564IW6}. The semicolon in \(\boldsymbol{\mathcal{P}}\) groups the synthetic, pretrained and engineering-knowledge provenance fields. Traceability can vary within either group; incomplete pretraining documentation does not imply that product rules or synthetic-data sources are equally inaccessible.

The variable \(B_t\) distinguishes three observable data flows. Per-sample inference uses the current query plus a model and references fixed before that query. Causal streaming inference may use past samples and bounded updates but cannot use future arrivals. Joint-pool inference lets one query depend on other members of a declared test collection. MuSc is a joint-pool example because unlabeled images score one another \citep{zI9RP3Z7D}. The shorthand \(B_t=1\) below denotes joint-pool access; the released ledger uses the explicit categories. A zero target-training-image count does not imply zero target information at inference.

Threshold policy \(T_t\) is distinct from calibration and model selection \(C_t\). An oracle F1 diagnostic, a transferred alarm threshold, normal-validation score normalization and test-selected checkpoint are four different facts. A field may remain unverified in the ledger without being absent from the source.

When no target image is used but target-product CAD specifications,
quality manuals, defect descriptions, or tolerance rules are provided,
these inputs should be recorded as target-specific engineering knowledge
\(K_t\), rather than treated as zero information. AnomalyVLM, for
example, uses benchmark-derived defect vocabulary and empirically specified
region/count rules in the reported experiments. It is target-image zero-shot but
knowledge-conditioned. Strict cold-start additionally requires
\(K_t=0\), or only domain-generic rules fixed before the target product
is known \citep{cao_personalizing_2025}.

\begin{figure}[t]
\centering
\includegraphics[width=\textwidth,height=0.67\textheight,keepaspectratio]{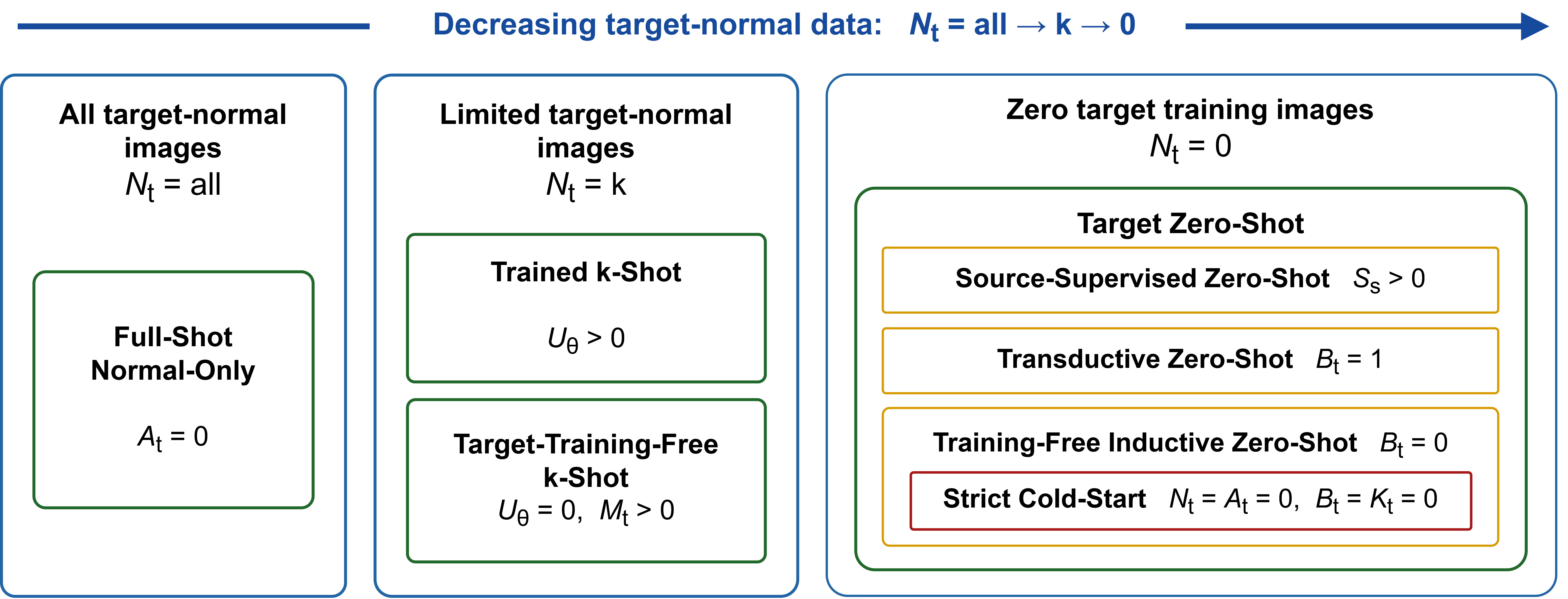}
\caption{The protocol continuum, ordered by designated target-normal availability. Source supervision and joint test-pool access may coexist. Here \(B_t=0\) denotes independent-query access and \(B_t=1\) joint test-pool access; causal-history inference is specified separately in the text. In addition to the restrictions shown in the inset, strict cold-start excludes IAD source training, target adaptation and target calibration. Generic pretrained priors must still be declared. Table~\ref{tab:protocol-regions} specifies the full decision rules}\label{fig:protocol-continuum}
\end{figure}

Figure~\ref{fig:protocol-continuum} uses target-normal availability as its organizing axis. Target fitting, source supervision and joint test-pool access are separate attributes. A setting can combine source supervision and joint test-pool access. For coding and eligibility, the definitions in Table~\ref{tab:protocol-regions} apply to each attribute independently. The strict cold-start conditions include restrictions on both source IAD supervision and target calibration.

The overlapping attributes and their decision rules are summarized in
Table~\ref{tab:protocol-regions}.

\begin{longtable}{@{}>{\raggedright\arraybackslash}p{0.24\dimexpr\linewidth-4\tabcolsep\relax}>{\raggedright\arraybackslash}p{0.33\dimexpr\linewidth-4\tabcolsep\relax}>{\raggedright\arraybackslash}p{0.43\dimexpr\linewidth-4\tabcolsep\relax}@{}}
\caption{Overlapping protocol attributes and their decision rules. Rows describe constraints that can combine, rather than disjoint or progressively nested method families.}\label{tab:protocol-regions}\\
\toprule
Attribute or setting & Defining information & Required qualifications \\
\midrule
\endfirsthead
\toprule
Attribute or setting & Defining information & Required qualifications \\
\midrule
\endhead
\bottomrule
\endlastfoot
Full-normal / k-normal & \(N_t=\mathrm{all}\) or an exact \(k\) designated normals & Separate the selected support from any larger pool inspected for selection. \\
Target zero-shot & \(N_t=0\) designated normal training/reference images & Record source training, knowledge, pretraining and any unlabeled target-test pool separately. \\
Target adaptation & Target gradient updates in \(U_\theta\) & State which parameters and labels are used; statistical fitting and reference construction remain distinct. \\
Target-training-free reference inference & No target gradient update; a target reference in \(M_t\) & Source training may still occur. Include support selection, reference fitting and calibration costs. \\
Source-supervised & Explicit source-stage data in \(S_s\) & May coexist with target adaptation or joint-pool inference; state source-target separation. \\
Independent-query inference & No other query is required by the scoring rule & A fixed reference or source-trained model is compatible with this attribute. \\
Joint-pool / causal-history inference & Other target-test samples contribute to \(B_t\) & Distinguish future-pool access from past-only state; record order, composition and reset rules. \\
Strict cold-start claim & No designated target data, target adaptation or target calibration; no IAD source training & Generic pretrained priors and domain-generic engineering rules must still be declared; all decision rules are fixed before target access. \\
\end{longtable}

Protocol identification should follow the full pipeline: target-anomaly use, target-normal count, source supervision, parameter updates, memory/reference construction, test-batch visibility, threshold provenance, calibration and model selection, and finally operational assumptions. A threshold selected after examining target test labels to maximize the F1 score is an oracle threshold: it uses information that would be unavailable when the system is deployed, and is therefore recorded in \(T_t\)
\citep{tsai_multi-scale_2022,z2S5NREA5}. Selecting a checkpoint or fusion weight with target test labels records target-test selection in \(C_t\), while constructing mutual scores or prototypes from the unlabeled target test set makes \(B_t=1\)
\citep{promptad_official_code_2024,zI9RP3Z7D}. These settings may remain scientifically useful, but they have access to more target information than a fixed single-sample detector and should not be presented as strict cold-start.

The taxonomy is intended to do more than relabel methods. It identifies the resources that contribute to an observed benchmark score. Conceptually, performance can be written as

\[
S_{\mathrm{obs}}=F(Q_{\mathrm{repr}},V_N,K_A,U_\theta,M_t,B_t,T_t,C_t,S_{\mathrm{shift}}),
\]

where \(Q_{\mathrm{repr}}\) denotes the quality of the learned image representation, \(V_N\) the coverage of real normal variation, \(K_A\) boundary knowledge supplied by real, source-domain, or synthetic anomalies, and \(S_{\mathrm{shift}}\) the distribution change from training and validation to deployment. Architecture comparisons usually emphasize \(Q_{\mathrm{repr}}\) and the scoring function, but may attribute benefits from other resources to the network design. PatchCore partly benefits from broad normal coverage \(V_N\) and memory \(M_t\); AnomalyCLIP from source-domain anomaly knowledge \(K_A\); MuSc from target-batch access \(B_t\); test-optimal F1 from oracle \(T_t\); and test-set checkpoint selection from \(C_t\)
\citep{zGHYX8ITJ,zR6DYHXEF,zI9RP3Z7D,tsai_multi-scale_2022,promptad_official_code_2024}. The equation is not intended to identify every contribution numerically. Its purpose is to remind readers that these resources must be matched before a difference is attributed to an algorithm.

Two methods with similar \(S_{\mathrm{obs}}\) may require very different launch times, computation, and maintenance. A guiding deployment utility can therefore be used to place operational cost and risk alongside predictive performance:

\[
U_{\mathrm{dep}}=S_{\mathrm{cal}}-\lambda_1 C_{\mathrm{boot}}-\lambda_2 C_{\mathrm{run}}-\lambda_3 R_{\mathrm{shift}}-\lambda_4 R_{\mathrm{update}}-\lambda_5 R_{\mathrm{audit}},
\]

Here, \(S_{\mathrm{cal}}\) is performance under an alarm policy fixed before target testing, \(C_{\mathrm{boot}}\) and \(C_{\mathrm{run}}\) are start-up and routine operating costs, and the remaining terms represent risks from distribution shift, online updates, and limited auditability. The weights \(\lambda_i\) express plant-specific priorities. High-value precision parts may place greater weight on missed defects, whereas very high-volume low-cost products may prioritize false alarms, review workload, and cycle time. The expression is not proposed as a universal industrial score. It formalizes a comparison rule: algorithmic superiority is interpretable only when target data, source supervision, test visibility, and calibration policies are comparable; across protocols, both performance gains and additional resources should be reported.

Plants rarely share a single transferable set of \(\lambda_i\) values, so \(U_{\mathrm{dep}}\) should not be collapsed into a universal ranking. Protocol selection is better treated as a multi-objective Pareto comparison over calibrated performance, start-up cost, running cost, and deployment risk. One setting dominates another only when its calibrated performance is no lower and none of its cost or risk terms is higher. The remaining alternatives are non-dominated choices for different industrial priorities. Studies should report
\((S_{\mathrm{cal}},C_{\mathrm{boot}},C_{\mathrm{run}},R_{\mathrm{shift}},R_{\mathrm{update}},R_{\mathrm{audit}})\)
or observable proxies side by side. This view prevents a zero-shot method from being declared universally preferable merely because it launches faster, or a full-shot method from being treated as the only rational choice because it achieves a higher mean benchmark score.

\subsection{A decision procedure for comparability}\label{sec:comparison-decision}

State the proposed conclusion before checking fields: for example, an architecture effect under matched information, a comparison of two systems with the same onboarding budget, or qualification for immediate single-part inspection at a specified false-positive rate. Declare the evaluation unit and metric, resource constraints, and what is allowed to vary. Apply the branches in order (Table~\ref{tab:decision-tree}).

\begin{enumerate}
\item If a known difference violates eligibility or changes a quantity the conclusion requires fixed, classify the results as \emph{not directly comparable for that conclusion}. A joint test pool violates the immediate single-query constraint. Full-normal and one-shot results cannot isolate an architecture effect at equal normal-image budget.
\item If required evidence is missing, differences could be harmonized, or the comparison concerns distinct operational packages, classify the current result as \emph{conditionally comparable}. State the remaining condition or restrict the comparison to a descriptive performance--resource trade-off. Missing or undocumented calibration blocks a fixed-alarm claim even when ranking remains interpretable.
\item If eligibility and claim-relevant controls are documented, classify the results as \emph{directly comparable for that conclusion}. A within-method experiment can isolate the reported change in pool partition or support budget if the relevant evaluation and settings are held fixed. A system-level comparison only identifies the difference between the systems as configured.
\end{enumerate}

\begin{table}[htbp]
\centering
\caption{Claim-specific comparison decision tree. Start at Step 1 and follow the first applicable branch.}\label{tab:decision-tree}
\footnotesize
\begin{tabularx}{\textwidth}{@{}p{0.08\textwidth}>{\raggedright\arraybackslash}X>{\raggedright\arraybackslash}Xp{0.23\textwidth}@{}}
\toprule
Step & Question & If yes & If no \\
\midrule
1 & Does a known difference violate a declared condition? & Not directly comparable for this claim & Go to Step 2 \\
2 & Is required evidence missing, or must the conclusion be restricted to a trade-off? & Conditionally comparable; state the condition & Go to Step 3 \\
3 & Are the relevant controls verified? & Directly comparable for the declared outcome & Conditionally comparable; document the missing control \\
\bottomrule
\end{tabularx}
\end{table}

Table~\ref{tab:annotation-rules} specifies field-level rules and source examples. Section~\ref{sec:worked-protocol-comparison} applies the branches to published results. A direct classification is specific to the stated comparison; it does not transfer from ranking to alarm performance or from offline to online inspection.

\section{Methodological Evidence Across Data-Usage Protocols}\label{sec:protocol-evidence}

\subsection{What changes when the supply of target normals changes?}

Full-normal methods estimate target variability from the designated training split. PaDiM models position-wise feature distributions, while PatchCore stores a coreset of nominal patch embeddings. Both are sensitive to the coverage of legitimate variation, but their storage and inference requirements differ \citep{zY7NAQZ2W,zGHYX8ITJ}. CFLOW fits feature densities, whereas STPM and reverse distillation detect deviations through learned feature prediction. UniAD amortizes training across product classes and must be assessed on whether that training actually includes the product in question \citep{zJA3KJ5VK,zLI6S5SIP,z4S985P3D,zUGG5YTME}. Reconstruction and distillation can also respond differently to legitimate appearance variation or faithfully reconstruct an abnormal pattern. This is a limitation of how the score is learned; the response at a particular alarm threshold requires separate evidence \citep{zTVXFF4UY,zQZ4S2S85}.

\paragraph{Normality modeling under changing coverage.}
In a mature inspection task, a large nominal training split can expose changes in material, texture and acquisition conditions. A fitted density, reconstructed feature or nearest-neighbor distance relies on a different view of that variability. A memory can retain rare but legitimate examples that an average representation smooths over, while a density model can compress repeated evidence into a tractable likelihood. Distillation instead measures discrepancies between a teacher and a student, which may respond to local appearance or global logical arrangement depending on the feature path \citep{zTVXFF4UY,zLI6S5SIP,z4S985P3D,zQZ4S2S85}. There is an analogous distinction between a single model trained separately for each product and a unified detector trained across known categories \citep{zUGG5YTME,z874S5BY4}. The latter can reduce operational maintenance without demonstrating transfer to an unseen product. For claims about adding a new product, the relevant test is whether its target category, imaging conditions and calibration data were excluded from any shared fit.

A memory also defines a resource budget at inference. Initial collection, storing the resulting embeddings and searching the index are separate costs. Subsampling patches after embedding all training images changes storage and retrieval, whereas acquiring fewer normal products changes how much variation is observed before fitting. Approximate indexing introduces a further latency--accuracy trade-off \citep{zUWK8V4YB,zGHYX8ITJ}. This distinction matters when moving from a line with ample archives to a new product for which a nominal gallery must be built under a fixed acquisition budget.

Synthetic supervision changes the information supplied to the decision function. CutPaste corrupts normal images, DRAEM and DeSTSeg train with simulated defects, and SimpleNet and GLASS use synthesized feature deviations \citep{zNNDWH37V,zSTGFXKJ7,zF4QL5X2B,zCSLY7GA8,zI3X8Y9MU}. The use of no measured target defects is compatible with intensive use of target normals and a strong synthetic prior. Results should therefore state which real examples, textures, masks or defect descriptions informed synthesis, and whether selection used held-out real defects. Diffusion and multimodal synthesis can broaden the generated defect vocabulary. Benefit to an inspector is established downstream on real defects with the target split and decision policy fixed \citep{li_vlanodiff_2026,zhang_maskdiffusion_2024,bi_mcdaas_2026,zFKKUSWRY,zXG6FMHKX}.

A useful boundary in the generative literature is whether the scarce examples describe normality or defects. AnomalyDiffusion, Dual-Interrelated Diffusion and SeaS condition synthesis on real defect evidence, while cross-domain injection and pretrained synthesis can instead import a defect prior and fit a downstream detector \citep{zW4TNEFZV,zNW9WZZGG,zEYUNCBFE,zKVPSCZM2,zF9SVPF8D}. A gain under either design should be compared with a detector trained with the same real information and without the proposed generation step. This makes the extra supervision attributable, even when the generation method changes the effective size of the training set. A visual fidelity score on generated data and detector recall on held-out physical defects answer different questions. Reporting both can reveal a generator that improves appearance without broadening the set of defects detected.

With few target normals, RegAD amortizes registration learning on seen categories, while PromptAD adapts prompts on target data and uses target visual memory. WinCLIP+ and AnomalyDINO score against small nominal galleries, FastRecon fits query features using normal references, and SubspaceAD fits a target PCA subspace \citep{z5ZMKP8IX,z7GUHELTS,zRQQA3FW2,z2SHDAWHV,zWQGGI7UZ,z39BSK438}. DictAS illustrates that fitted reference statistics can matter even where a backbone is fixed \citep{z827PT2GF}. These choices expose distinct start-up costs. For example, a fit on one image can still depend on which images were eligible, how it was selected and whether source products covered the same appearance variation. A few-shot result should preserve those details and repeat selection or report its uncertainty.

A useful stress test varies which images are available for selection before varying the final shot count. AnomalyDINO's reported three runs use successive blocks of \(k\) training images (PDF p.~6); this establishes the selection procedure and a lower bound of \(3k\) eligible images for the complete experiment. It does not imply that one scored model uses all \(3k\) or that the authors screened for unusually informative samples \citep{z2SHDAWHV}. The comparison question differs from a line where exactly \(k\) verified normals arrive and their quality cannot be selected. Repeated support draws should document both the selection rule and the variance across draws. If selection uses anomaly labels or test performance, the information consumed by that decision is recorded separately. Changes to trainable prompts and adapters need the same accounting. Parameter-efficient updates reduce the size of the artifact to store or roll back, but their fitted values can still depend strongly on the composition of a small support set \citep{zQ9SVVLW4,zTCYJWFKL,zIGWXIWFC,zKCYKMXMD}.

\subsection{Where zero-target-normal methods obtain their evidence}

WinCLIP uses fixed image/text features with anomaly descriptions. AnomalyCLIP, AA-CLIP, AdaCLIP and FiLo obtain additional anomaly-relevant supervision from auxiliary data, under different source and target splits \citep{zRQQA3FW2,zR6DYHXEF,zIFKIQSF2,zVWFX8QY5,zERVY6FE8}. Their performance can support transfer across a declared split. If the comparison excludes industrial source supervision, eligibility must be assessed separately from the target-shot label. General pretraining remains relevant in both cases, especially if benchmark overlap cannot be established.

MuSc and DNPR use other unlabeled target images during scoring or reference refinement. MuSc-V2 additionally illustrates dependence on the sensor modalities in the pool \citep{zI9RP3Z7D,zLGPM5L7C,zJMS2NK76}. For offline batches, pool size, construction and defect composition are resources to be reported. For immediate inspection, access to future queries is an eligibility condition. A past-only history defines a separate causal regime with a warm-up requirement. The quantitative consequence of pool partitioning is examined in Section~\ref{sec:worked-protocol-comparison}.

\subsection{Foundation-model and multimodal evidence}

\begin{figure}[t]
\centering
\includegraphics[width=\textwidth,height=0.72\textheight,keepaspectratio]{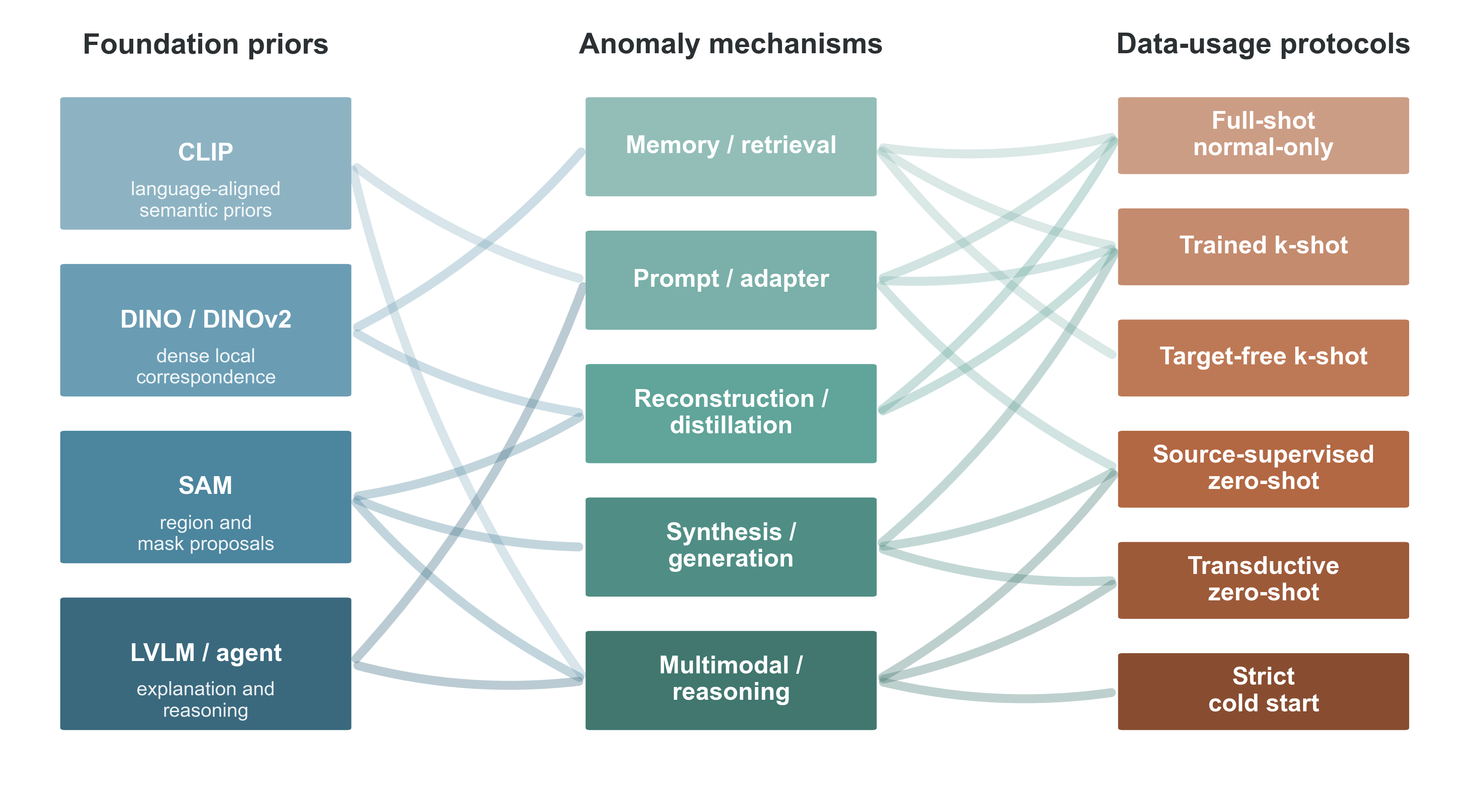}
\caption{Which mechanisms the foundation priors support, and which protocols those mechanisms reach. CLIP carries language alignment, DINO-style features carry local correspondence, SAM carries region proposals and LVLMs carry explanation; the usable evidence stays bounded by target references, source supervision, memory, calibration and deployment constraints}\label{fig:foundation-mechanisms}
\end{figure}

Foundation models supply reusable representations, text semantics or region proposals across all target-normal regimes (Fig.~\ref{fig:foundation-mechanisms}). In-context imagery, learned prompts and target knowledge create distinct data dependencies even when the same backbone is used. AnomalyVLM illustrates how benchmark defect vocabulary and region/count rules can enter an otherwise target-image zero-shot evaluation \citep{cao_personalizing_2025}. For visual-language inspection, scoring, localization and the factual correctness of a language explanation require separate evaluation \citep{zDZZ4PVL9,zGNJ5X9LQ}. With geometry or thermal sensing, some defects become observable only with the additional modality. Robustness to alignment error, missing inputs and changes in sensing must be measured separately from detector ranking \citep{zhu_real-iad_2025,li_mulsen_2025,fan_manta_2025,tran_robotics_2026}.

Multimodal IAD adds sensors, registration, synchronization, missing-data,
and acquisition-cost assumptions. M3DM, Crossmodal Feature Mapping,
BridgeNet, Tuned Reverse Distillation, and Beyond Single-Modal Boundary
span fused memories, modality mappings, few-shot 2D/3D transfer, and
single-modality defects
\citep{zDUQW6DZ2,zMXDVU3MX,zCHGVPFTJ,zMH6CAB6W,z4369HM2Z}.
These fields, rather than modality count alone, define the deployment protocol.

The evolution of 3D IAD also does not reduce to deep networks replacing
geometry. 3D-ST uses teacher--student geometric reconstruction, whereas
BTF shows that rotation-invariant fast point feature histograms (FPFH) with red--green--blue (RGB) data can outperform learned
representations under some MVTec 3D-AD conditions
\citep{bergmann_anomaly_2023,horwitz_back_2023}. Anomaly-ShapeNet and
IMRNet add synthetic point-cloud defects or iterative reconstruction;
DRAIN and ITNM use RGB-depth fusion or incremental normal templates, with
synthetic-to-real, alignment, budget, and contamination risks
\citep{li_towards_2024,li_3d_2024,wang_incremental_2024}. Real-IAD D3 and
MulSen-AD further vary point-cloud precision and thermography
\citep{zhu_real-iad_2025,li_mulsen_2025}. Recent multimodal and 3D entries include
multi-scale window attention over CLIP, a bidirectional 2D--3D prediction network,
gated prototype transfer, and a training-free unified multimodal design
\citep{zhou_mswaclip_2026,zhao_bpmf_2026,li_protoxmodal_2026,ma_zuma_2026}. A multimodal protocol is consequently a physical claim about which defects each sensor can observe, not merely a list of input channels.

\paragraph{Diagnostic systems and their evidence.}
An operational diagnostic chain can combine a detector's calibrated scores and regions with a product drawing, tolerance rule or historical case. The retrieval corpus and its version then become part of the protocol. For example, a documentation-assisted multimodal system produces handling recommendations, while an anomaly-instruction-tuned model can transfer to a held-out product after exposure to other defect data \citep{liu_mllmqa_2026,xu_anomalyov_2025}. Those designs call for evaluation of localization, supported factual claims and abstention alongside classification. An output that cites a plausible defect reason is only actionable if the cited region and product rule are correct. A system that cannot establish either should be evaluated on whether it defers to a human or a separately qualified detector \citep{zBEYJ8N5K,zX37R6LGQ,zDZZ4PVL9}.

Benchmark controls help establish which evidence is responsible for a gain. Compare an RGB-only configuration with an RGB--depth configuration on the same synchronized products and defect strata, then examine whether improved recall comes from previously invisible defects or a different threshold. Evaluate any sensor outage with the fallback and alarm rule fixed in advance. For a language interface, removing a product document and removing the reference gallery are different interventions. This type of separation supports an explanation of where robustness comes from and what a factory must supply.

\begin{figure}[t]
\centering
\includegraphics[width=\textwidth,height=0.67\textheight,keepaspectratio]{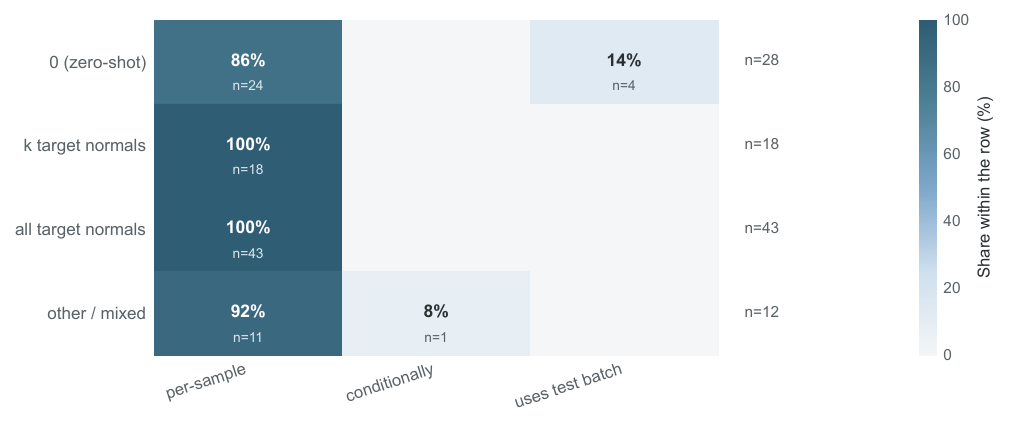}
\caption{Row-normalized scoring-dependency shares in 101 scoped paper records from the 116-paper inventory. Counts and row totals are shown; unlabelled cells contain zero included records. Here \textit{conditionally} denotes explicitly named reference/batched variants, not an unverified field or a generic caveat. Ten non-applicable synthesis/dataset records and five unresolved records are excluded from the denominators. Other/mixed budgets retain the selected multi-regime scopes. Of the 28 zero-normal records, four use other test images. Shares apply to these scoped records}\label{fig:matrix-protocol-plane}
\end{figure}

Figure~\ref{fig:matrix-protocol-plane} summarizes the relationship between target-normal budgets and scoring dependencies at the paper level. Among 28 zero-normal records, 24 use per-query scoring and four use other test images. All 18 k-normal and 43 full-normal records in the resolved subset use per-query scoring. Of the twelve mixed-budget records, eleven are per-query and one includes explicitly named reference-based and batched variants. These scoped counts show that target-normal budget alone does not determine test access. Within-image patch grouping and rendered views of the same unit do not count as access to other queries.

\section{Protocol-Aware Evaluation and Comparison}\label{sec:protocol-evaluation}

This chapter asks how methods operating under different protocols can be compared. Benchmarks are treated as stress tests of protocol assumptions rather than as a catalogue of datasets. The method matrix audits resource premises, while the evaluation analysis separates threshold-free ranking from deployable decision making.

\subsection{Protocol Implications of Benchmarks, Metrics, and Research Trends}

\subsubsection{Benchmark Scope, Task Boundaries, and Scene Complexity}\label{benchmark-task-boundaries-and-scene-complexity}

MVTec-AD remains the historical reference point for IAD, but many methods
have saturated image-level AUROC, and sub-percentage differences can be
smaller than support sampling or resolution effects
\citep{zVMGTFLA9}. A fixed-protocol study across all eight MVTec AD~2
categories makes this concrete for training-free localisation: resolution, spatial
structure, illumination and seed choice are varied systematically, and the
resulting spread is comparable to the differences usually reported as method gains
\citep{vo_benchmarkscores_2026}. Two dataset releases push coverage further, one
toward category and scale diversity and one toward severely imbalanced 3D micro
anomalies \citep{zhu_realiad_variety_2026,wang_iec3dimad_2026}, while a
hidden-test challenge across manufacturing and retail logistics reports that the
best regular-setting method reaches only about 57\% pixel-level SegF1 on MVTec AD~2
\citep{hecklerkram_vand_2026}. VisA increases object complexity and explicitly
discusses one-class, two-class, and 5/10/high-shot settings
\citep{z8SKHIXN4}. BTAD, distributed as BTech in some toolkits, was introduced with VT-ADL. It
contains three high-resolution industrial products, 1,799 normal
training images, and 1,031 test images \citep{zU78F5UL7}. MPDD targets painted metal
parts and contains six product classes, 1,064 training images, and 282
test images. Its varying pose, position, distance, illumination, and
non-homogeneous backgrounds make it a useful check beyond controlled
laboratory acquisition \citep{zMPDD2021}.

KolektorSDD and KolektorSDD2 define a complementary supervision
boundary. KolektorSDD contains 399 electrical-commutator surface images,
including 52 visible cracks with pixel masks. KolektorSDD2 expands to
3,335 color images, including 356 defective images, with a fixed
train/test split \citep{z2ZTQTGDV,z8733L2HP}. Both are real, highly
imbalanced, and rich in subtle defects, but their source papers
primarily study fully, weakly, or mixed-supervised learning. They should
not be merged directly with MVTec-style normal-only results. Their
appropriate roles are few-defect supervision, annotation efficiency,
low-false-alarm review, and supervision-boundary analysis.

Pose and open-world benchmarks change the definition of normality
further. The MAD dataset introduced with the Pose-agnostic Anomaly Detection (PAD) benchmark comprises MAD-Sim and
MAD-Real, covering 20 LEGO objects, more than 11,000 multi-pose images,
and three anomaly types. MAD-Sim is generated programmatically in
Blender and enables controlled view coverage, but synthetic-to-real
shift must be reported explicitly \citep{zIGZAHUWU}. Kaputt moves to
retail logistics: 238,421 images cover 48,376 distinct items; 100,267
query images carry defect-severity/type labels and 138,154 images serve
as unlabeled references. Each query has only one to three references
under substantial pose, background, and packaging variation
\citep{zKAPUTT2025}. This is highly relevant to reference-conditioned
few-shot and open-item generalization, but differs from one-class
protocols with complete normal training sets. Evaluation must disclose
item-identity splits, reference quality, defective-reference
contamination, and supervision use.

Real-IAD introduces large-scale, real, multi-view acquisition
\citep{zPQQXKRUQ}. AeBAD creates explicit train-test domain shifts
\citep{zU84U7WF6}. MVTec-AD2 introduces dark-field and backlight
acquisition, transparent or overlapping objects, high-variance normal
data, tiny defects, distribution shifts, and a private evaluation server
\citep{zVMGTFLA9}. Their value lies not in extending a single leaderboard,
but in providing complementary failure evidence under controlled
surfaces, pose/background shifts, different supervision granularity,
limited references, domain shifts, and open categories.

3D and multimodal benchmarks expand the definition of abnormality. MVTec
3D-AD combines RGB and depth/point information \citep{zEXHXCRGX},
Real3D-AD emphasizes high-precision 360-degree point clouds
\citep{zBLMEFI8L}, Eyecandies provides controlled illumination,
depth, and normal maps \citep{zPX2C2SXF}, and IEC3D-AD targets
bearings, rings, and bolts \citep{z2J9XY83F}. For LVLMs and agents,
MMAD evaluates discrimination, classification, localization,
description, and analysis \citep{zDZZ4PVL9}; MMR-AD expands to 188
product categories and large-scale region-text annotation
\citep{zGNJ5X9LQ}.

Table~\ref{tab:benchmarks} summarizes the modalities, scale, task boundaries, and protocol
relevance of the representative benchmarks discussed above.

\Needspace{14\baselineskip}
\begin{longtable}[]{@{}
 >{\raggedright\arraybackslash}p{(\linewidth - 6\tabcolsep) * \real{0.2500}}
 >{\raggedright\arraybackslash}p{(\linewidth - 6\tabcolsep) * \real{0.2500}}
 >{\raggedright\arraybackslash}p{(\linewidth - 6\tabcolsep) * \real{0.2500}}
 >{\raggedright\arraybackslash}p{(\linewidth - 6\tabcolsep) * \real{0.2500}}@{}}
\caption{Representative benchmarks and their protocol value.}\label{tab:benchmarks}\\

\toprule\noalign{}
\begin{minipage}[b]{\linewidth}\raggedright
Benchmark
\end{minipage} & \begin{minipage}[b]{\linewidth}\raggedright
Modalities and scale
\end{minipage} & \begin{minipage}[b]{\linewidth}\raggedright
Main challenge
\end{minipage} & \begin{minipage}[b]{\linewidth}\raggedright
Protocol value
\end{minipage} \\
\midrule\noalign{}
\endfirsthead
\toprule\noalign{}
\begin{minipage}[b]{\linewidth}\raggedright
Benchmark
\end{minipage} & \begin{minipage}[b]{\linewidth}\raggedright
Modalities and scale
\end{minipage} & \begin{minipage}[b]{\linewidth}\raggedright
Main challenge
\end{minipage} & \begin{minipage}[b]{\linewidth}\raggedright
Protocol value
\end{minipage} \\
\midrule\noalign{}
\endhead
\bottomrule\noalign{}
\endlastfoot
MVTec AD \citep{zNQXFQUVV} & 2D RGB, 15 classes & Classic structural/texture defects &
Historical comparison, but saturation \\
VisA \citep{z8SKHIXN4} & 2D RGB, 12 classes & Complex objects and diverse defects &
Support-set and cross-class generalization \\
BTAD / BeanTech \citep{zU78F5UL7} & 3 classes; 1,799 train / 1,031 test & High-resolution
industrial surfaces & Small cross-dataset check; aliases counted once \\
MPDD \citep{zMPDD2021} & 6 classes; 1,064 train / 282 test & Pose, distance, illumination,
complex background & Robustness beyond controlled benchmarks \\
KolektorSDD / KolektorSDD2 \citep{z2ZTQTGDV,z8733L2HP} & 399 / 3,335 images; real cracks and surface
defects & Extreme imbalance, pixel/image labels & Supervision boundary
and annotation efficiency \\
MAD-Sim / MAD-Real \citep{zIGZAHUWU} & 20 classes, 11k+ multi-pose images & Unseen pose,
occlusion, synthetic-to-real shift & Pose-agnostic and multi-view
reference robustness \\
Kaputt \citep{zKAPUTT2025} & 238,421 images, 48,376 items & Open stock-keeping unit (SKU), random pose, 1--3
references & Reference-conditioned logistics cold start \\
Real-IAD \citep{zPQQXKRUQ} & Large real multi-view collection & View, background,
acquisition variation & Memory coverage and multi-view robustness \\
Real-IAD D3 \citep{zhu_real-iad_2025} & 20 classes; RGB, pseudo-3D, and micrometer-scale point
clouds & Fine defects, strict alignment, and resolution & Separates
appearance, relative-depth, and true-geometry gains \\
MANTA \citep{fan_manta_2025} & 38 tiny-object classes; 137.3k five-view images plus visual text
& Tiny objects, multi-view inspection, and knowledge reasoning & Jointly
evaluates detection, cross-view consistency, and explanation \\
MulSen-AD \citep{li_mulsen_2025} & 15 classes; RGB, laser point clouds, and lock-in infrared &
Appearance, geometry, and internal defects & Adds sensor visibility and
acquisition cost to the protocol \\
AeBAD \citep{zU84U7WF6} & Blade images and video & Misalignment, scale, domain shift &
Threshold transfer across conditions \\
MVTec AD 2 \citep{zVMGTFLA9} & Advanced scenarios, private test & Lighting, transparent
objects, tiny defects & Reduced test-set manual tuning \\
MVTec 3D-AD / Real3D-AD \citep{zEXHXCRGX,zBLMEFI8L} & RGB and depth (RGB-D) data and point clouds & Geometry,
registration, sensor noise & Sensor and fusion cost in the protocol \\
MMAD / MMR-AD \citep{zDZZ4PVL9,zGNJ5X9LQ} & Images, text, regions, question answering (QA) & Explanation, reasoning,
hallucination & Detection vs.~language capability \\
\end{longtable}

New benchmarks further expand observable anomaly evidence beyond a
single RGB surface. Real-IAD D3 synchronizes 5,000 normal and 3,450
anomalous samples across 20 products and provides high-resolution RGB,
photometric-stereo pseudo-3D, and micrometer-scale point clouds. Its
strict alignment makes it possible to separate appearance,
relative-depth, and true-geometry contributions
\citep{zhu_real-iad_2025}. MANTA covers 38 tiny-object categories and
approximately 137.3k five-view images, including about 8.6k anomalous
images with pixel labels, together with anomaly knowledge and visual
question-answering content. It therefore tests cross-view consistency,
fine-grained observation, and language reasoning in addition to detector
scores \citep{fan_manta_2025}.

MulSen-AD treats anomaly observability itself as a benchmark variable:
RGB captures appearance, laser point clouds capture geometry, and
lock-in infrared thermography captures subsurface and internal defects.
Its 15 products and 2,035 multi-sensor samples show that some misses
arise because a defect is physically invisible to one sensor, not merely
because a model failed to learn it \citep{li_mulsen_2025}. Multimodal
results must therefore report acquisition hardware, registration,
thermal excitation time, missing modalities, and fusion policy. Directly
merging their AUROC with ordinary RGB benchmarks hides the additional
sensing resources.

\paragraph{Choosing a benchmark for the claim.}
Real-IAD and AeBAD can expose cross-view or acquisition shifts that are weakly represented in a fixed surface-inspection split \citep{zPQQXKRUQ,zU84U7WF6}. VisA permits several supervision regimes, while KolektorSDD and KolektorSDD2 provide real defect labels for examining annotation efficiency under highly imbalanced supervision \citep{z8SKHIXN4,z2ZTQTGDV,z8733L2HP}. The latter should be used to compare access to target defects explicitly. An RGB-only normal-reference claim also differs from the retail-logistics setting in Kaputt, where query items come with one to three unlabeled references and background, packaging and viewpoint can change \citep{zKAPUTT2025}. A reported gain there is sensitive to whether item identities were separated before model development and whether the reference images themselves can contain damage. Pose-agnostic MAD offers a complementary controlled view experiment, with the synthetic-to-real split declared \citep{zIGZAHUWU}.

MVTec AD~2 provides a hidden evaluation service and acquisition challenges that include dark-field illumination, overlapping objects, transparency and very small defects \citep{zVMGTFLA9}. A recent fixed-protocol analysis varies resolution, illumination, spatial structure and seed across its categories; it shows why preprocessing and support selection deserve control alongside backbone choice \citep{vo_benchmarkscores_2026}. One can use a hidden evaluation to restrict threshold peeking, but the relevance to a deployment claim still depends on the test parts, operating policy and visibility constraints. A dataset with an explicit shift is most informative when performance is reported separately by shift and when any recalibration after the shift is documented.

For a geometry claim, MVTec 3D-AD and Real3D-AD test RGB--depth and high-precision point clouds respectively; Eyecandies gives synthetic control of illumination and depth \citep{zEXHXCRGX,zBLMEFI8L,zPX2C2SXF}. The meaningful comparison fixes the inspection objective while varying one observation condition. A fusion method that relies on perfectly aligned frames should be evaluated under a documented perturbation or sensor outage before drawing conclusions about process robustness. For an open-category task, the splitting unit must instead track products, defects and any auxiliary prompts so that a nominally unseen class has not entered a model-selection stage.

\subsubsection{Distinguishing ranking metrics from deployable thresholds}\label{distinguishing-ranking-metrics-from-deployable-thresholds}

\begin{figure}[t]
\centering
\includegraphics[width=\textwidth,height=0.58\textheight,keepaspectratio]{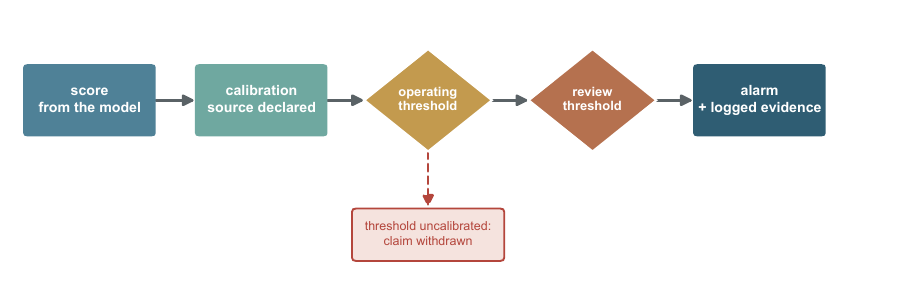}
\caption{From ranking quality to a deployable alarm. A ranking score leaves the operating point open; committing to one requires a declared calibration source. The two thresholds are separate decisions, and without a calibration source the alarm claim is withdrawn rather than reported}\label{fig:ranking-to-alarm}
\end{figure}

Evaluation must first separate two questions: can anomaly scores rank defective samples above normal ones, and what alarms will the system produce at a particular threshold? Image-level AUROC addresses the first question. It measures how often a randomly selected anomaly receives a higher score than a randomly selected normal sample and does not require a fixed operating threshold
\citep{zAIVRZ2W4,z6D7289ZD}. Pixel AUROC applies the same ranking principle at pixel level, where abundant easy background pixels can hide errors on small defects. The area under the per-region-overlap curve (AUPRO) instead measures how completely individual anomaly regions are covered, although its integration limits and implementation must be standardized
\citep{zNQXFQUVV,zVMGTFLA9}. Under severe imbalance, precision--recall curves often show more directly how false positives reduce precision
\citep{zQ8N3WZQT}. These ranking metrics indicate discrimination but do not provide a production threshold. Score-to-decision conversion still requires separate calibration
\citep{guo_calibration_2017}. F1-max or pixel-F1-max obtained by trying thresholds against target test labels is an oracle diagnostic---the attainable result when test answers are known---rather than a deployable outcome (Fig.~\ref{fig:ranking-to-alarm})
\citep{tsai_multi-scale_2022}.

Few-shot evaluation must also show whether conclusions are stable to reference selection. Existing few-shot IAD studies already use repeated draws and report means and variances, confirming that support selection is itself a source of result variation
\citep{z7GUHELTS,z2SHDAWHV}. Support sets should additionally be summarized with confidence intervals and worst random seeds. In a one-shot system, the pose, reflection, or background of the single normal image can reverse the result; a single draw may turn sampling luck into an apparent algorithmic advantage
\citep{z7GUHELTS,z2SHDAWHV,zKCYKMXMD}. Engineering metrics should include initialization time, throughput, peak memory, gallery size, marginal cost per added reference, threshold-recalibration cost, and cross-batch false alarms.

Production evaluation should additionally report results at an operating
point specified before deployment rather than only a complete ROC curve
or a test-optimal F1 score. Reproducible quantities include recall or true-positive rate (TPR) under
a fixed false-alarm budget, false alarms per thousand parts or per shift,
review workload per unit time, and the degradation observed when one
threshold is transferred from development categories to a new product,
batch, or factory. The false-alarm budget should not be treated as a
universal constant: it depends on throughput, cycle time, miss cost, and
review capacity. Thresholds must be derived from an independent
validation set, source data, normal-support statistics, or a pre-approved
cost rule, not selected after inspecting target-test labels
.

Concrete studies reveal several non-equivalent threshold practices.
Multi-scale patch representation selects an F1 threshold from the
target-labelled precision-recall curve. DPAE marks the highest-scoring
70\% of a test batch as anomalous in one setting, implicitly assuming
anomaly prevalence. Zeiser et al.~show that normal and abnormal
reconstruction-error distributions may substantially overlap, while
clustering discriminator features yields a different separation
\citep{tsai_multi-scale_2022,liu_semi-supervised_2021,zeiser_evaluation_2023}.
These are respectively an oracle threshold, a batch-prevalence prior,
and a feature-space decision rule; they cannot be treated as equivalent
evidence under an unspecified F1 or accuracy value. A fourth practice constructs an operating point from an explicit risk target. Split-conformal calibration and fixed-FPR decision layers are relevant examples \citep{heddoub_conformal_2026,gong_fixedfpr_2026,yuan_conformal_2026}. They come from different industrial modalities and are used here as calibration evidence, not as additional visual-detector records. A stated nominal risk requires its sampling and stationarity assumptions; it is not equivalent to an unconditional guarantee under production drift.

With exchangeable normal calibration scores and a scoring function fixed independently of those scores, a split-conformal threshold uses a corrected order statistic. At very small calibration sizes, a requested tail probability may require an uninformative threshold: the attainable finite-sample rank resolution is approximately \(1/(n_{\mathrm{cal}}+1)\). Reusing the same images for reference fitting and calibration needs a justified leave-one-out or other valid construction. A small reference budget \(k\) must therefore be reported separately from a calibration budget \(n_{\mathrm{cal}}\).

\begin{figure}[t]
\centering
\includegraphics[width=\textwidth,height=0.67\textheight,keepaspectratio]{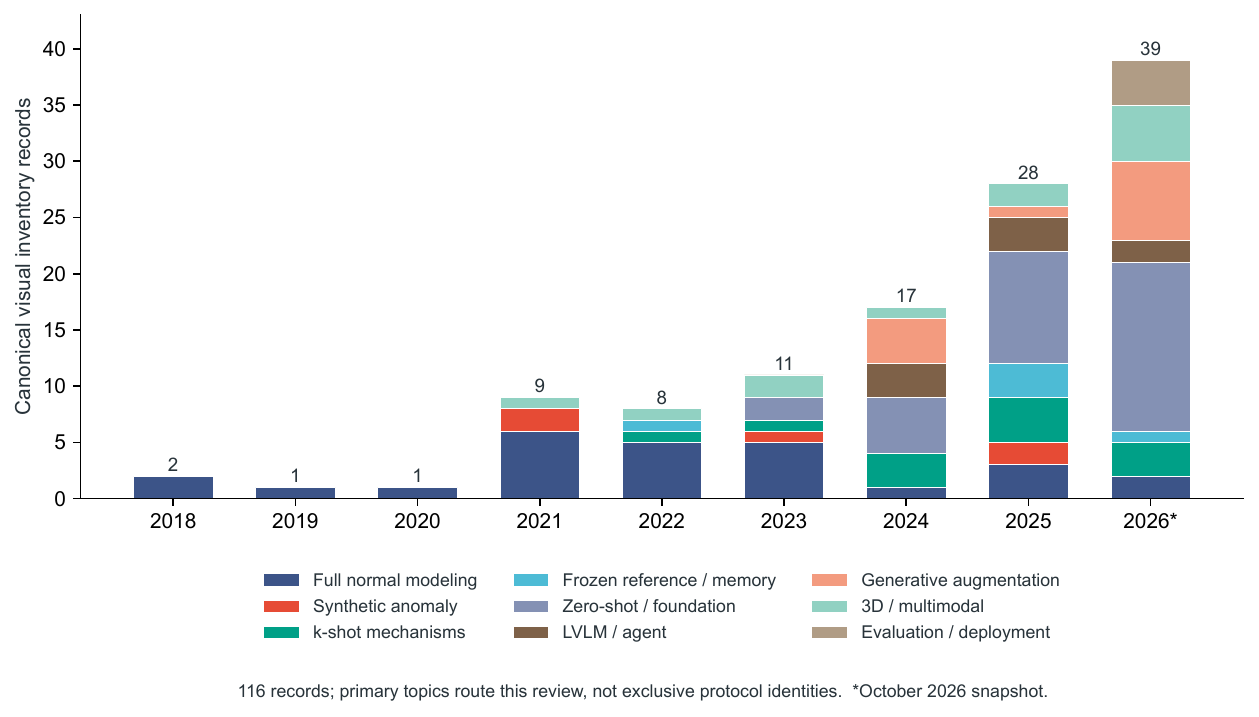}
\caption{Year and primary topic of the 116 canonical visual inventory records. Topics organize this review rather than define exclusive protocol classes. Each paper is counted once. The asterisk marks the October 2026 retrieval snapshot. The completed-year count peaks at 28 in 2025 within this inventory. Codex assisted with chart styling}\label{fig:annual-evolution}
\end{figure}

Figure~\ref{fig:annual-evolution} counts the 116 canonical visual inventory entries once by year and primary review topic. These topics route the narrative and are not mutually exclusive protocol identities: a multimodal paper can also be few-shot or source-trained. The 2026 column is a partial-year October snapshot, and annual composition reflects this review's retrieval choices. No extrapolation or estimate of the field's publication rate is made.

\begin{figure}[!htbp]
\centering
\includegraphics[width=0.98\textwidth,height=0.67\textheight,keepaspectratio]{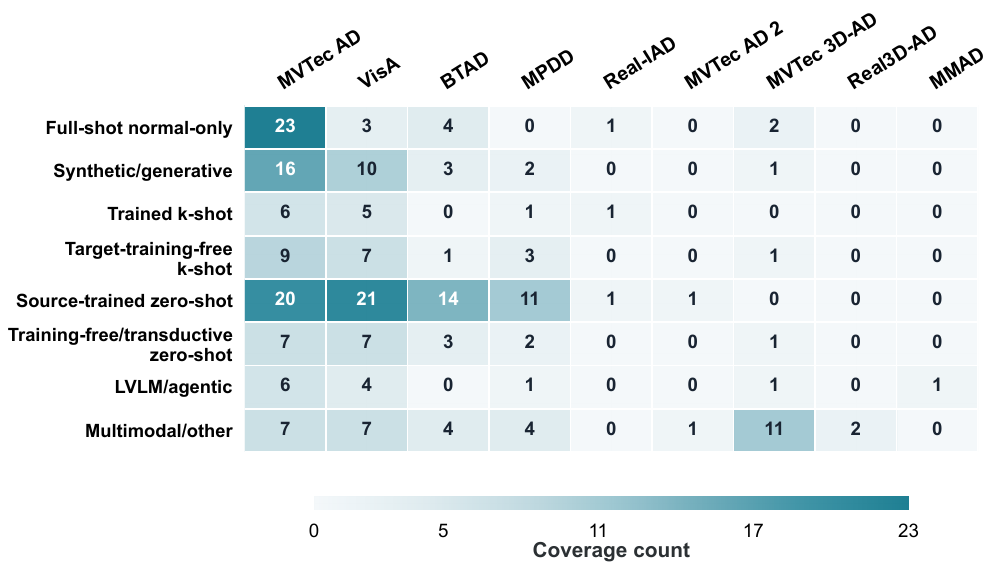}
\caption{Verified paper--benchmark experiment counts in eight primary organizing groups. The 236 positive links from 111 of the 116 inventory papers have PDF-page/excerpt locations. Groups organize the review rather than define disjoint protocol attributes. Synthesis and derived visual-question/prompt tasks are identified in the released records; their metrics are not pooled. MVTec AD and VisA account for 158 of the 236 links. Zero denotes no verified positive link in this extraction}\label{fig:benchmark-coverage}
\end{figure}

Figure~\ref{fig:benchmark-coverage} aggregates 236 positive experiment links across nine benchmarks in the source-located inventory extraction. A canonical paper contributes at most once to a group--benchmark cell. Source-training-only datasets and related-work mentions are excluded; explicitly derived visual-question/prompt evaluations and anomaly-synthesis experiments retain their task scope in Online Resource~2. MVTec AD and VisA account for 94 and 64 verified links, respectively. These counts describe dataset use in this selected literature, not comparable effect sizes, benchmark difficulty or a complete census of experiments. A zero establishes only that no positive link was verified in that cell; it cannot establish an unstudied region. New benchmarks such as Real-IAD Variety and IEC3D-IMAD are discussed for their task value without inventing method-use counts \citep{zhu_realiad_variety_2026,wang_iec3dimad_2026}.

\subsection{Worked comparisons on the same benchmark}\label{sec:worked-protocol-comparison}

Table~\ref{tab:protocol-boundaries} uses image-level AUROC on the standard MVTec AD benchmark to hold the reported task and metric constant. Each row is an original source result with its information resources. Differences in implementation, representations and support draws remain part of the reported setting. Online Resource~2 lists the candidate pool, final support, fitting, model selection and calibration separately for each row.

\begin{table}[!htbp]
\centering
\caption{Five methods and six reported settings on MVTec AD. Values are image-level AUROC in percent; uncertainty is shown when reported for the row. Locations are PDF pages in the cited source versions.}\label{tab:protocol-boundaries}
\footnotesize
\begin{tabularx}{\textwidth}{@{}p{0.24\textwidth}p{0.17\textwidth}>{\raggedright\arraybackslash}X>{\raggedright\arraybackslash}p{0.19\textwidth}@{}}
\toprule
Setting & AUROC & Target normals, prior and query dependency & Source location \\
\midrule
PatchCore (25\% coreset) & 99.1 & All designated target normals before patch-coreset reduction; pretrained ImageNet features and fixed reference bank & \citealp{zGHYX8ITJ}, p.~6, Table 1 \\
WinCLIP & 91.8 & No designated target normals; fixed CLIP and class/state prompts; per query & \citealp{zRQQA3FW2}, p.~7, Table 1 \\
WinCLIP+ & \(93.1\pm2.0\) & One target normal per category; adds visual reference scoring to WinCLIP & \citealp{zRQQA3FW2}, p.~7, Table 1 \\
AnomalyCLIP & 91.5 & No target normals; anomaly-aware prompts fitted on VisA before MVTec AD evaluation; per query & \citealp{zR6DYHXEF}, p.~7, Table 1 \\
MuSc & 97.8 & No designated target normals; pretrained CLIP ViT-L/14; mutual scoring over the unlabeled target pool & \citealp{zI9RP3Z7D}, p.~7, Table 1 \\
AnomalyDINO-S (672) & \(96.6\pm0.4\) & One target normal per category; frozen DINOv2 patch features; fixed target memory at scoring & \citealp{z2SHDAWHV}, p.~6, Table 2 \\
\bottomrule
\end{tabularx}
\end{table}
\FloatBarrier

\paragraph{Joint-pool access changes the conclusion.}
MuSc's reported advantage of 6.0 percentage points over WinCLIP is conditional evidence about two operational packages under the published protocol. A claim of superiority for immediate per-query inspection fails the eligibility step because MuSc sees other target test images. A different, directly interpretable question is how the same MuSc system responds to a smaller pool. In the authors' MVTec AD ablation, splitting each category pool into one, two or three subsets changed image AUROC from 97.8 to 97.1 and 96.7, with subset sizes of 42--167, 21--84 and 14--56. The same paper reports that per-image inference time fell from 998.8 to 513.5~ms and peak GPU memory from 7168 to 5026~MB in its corresponding RTX 3090 measurements (PDF p.~9, Tables 6--7). This controlled comparison supports a pool-partition trade-off in that implementation. It does not establish performance with one arriving image or under different defect concentrations \citep{zI9RP3Z7D}.

\paragraph{The denominator changes the data-efficiency claim.}
PatchCore's 25\% is a patch-coreset fraction after the full normal split has been read, so it does not quantify the number of normal images that must be collected. In WinCLIP's one-shot experiment, the PatchCore baseline and WinCLIP+ report \(83.4\pm3.0\) and \(93.1\pm2.0\), respectively (PDF p.~7, Table 1). That within-study comparison can be read as a one-shot system comparison under the reported design. The representations and scoring rules differ, so a gain cannot be assigned to any one architectural component. Similarly, the published one-shot AnomalyDINO and WinCLIP+ values describe their respective implementations. AnomalyCLIP's 91.5 uses source anomaly supervision, whereas WinCLIP's 91.8 is obtained without that fitting stage. Their numerical proximity is descriptive and does not estimate the effect of source supervision \citep{zGHYX8ITJ,zRQQA3FW2,z2SHDAWHV,zR6DYHXEF}.

\paragraph{The metric limits the alarm claim.}
PatchCore's Table~1 reports error counts at an F1-optimal threshold, while EfficientAD uses a normal-validation subset for map quantiles and distinguishes validation from a test-selected early-stopping comparison. These examples resolve different \(T_t\) and \(C_t\) facts. The ranking table cannot be used to claim superiority at the same false-positive budget without independent fixed-threshold evidence for each setting \citep{zGHYX8ITJ,zQZ4S2S85}.

\subsection{Hidden Data Peeking, Thresholding, and Reporting Requirements}

\FloatBarrier

The comparisons below focus on traceable information flows. A review-topic label is not used as an independent variable for inferring research gaps, because topic and protocol labels can encode the same distinction.

\subsubsection{Hidden data peeking in training, model selection, and threshold calibration}\label{hidden-data-peeking-in-training-model-selection-and-threshold-calibration}

Hidden data peeking occurs when test images or labels do not enter the nominal training set but still influence model selection, score processing, or threshold choice. Model-selection research shows that even an unbiased performance estimate can be overfit when its variance is high and many alternatives are tried before the best is selected \citep{z2S5NREA5}. In IAD, auditable examples include evaluating the target test set after every epoch and saving the highest-AUROC checkpoint, as well as maximizing F1 over target test labels
\citep{promptad_official_code_2024,tsai_multi-scale_2022}. Related risks include tuning image- and pixel-level score fusion by test category, applying min--max or quantile normalization to test scores, and repeatedly selecting prompts, feature layers, or resolutions across target categories. None of these actions changes the nominal number of training images, but all allow target test information to influence model selection and therefore enter the target-data provenance recorded in \(C_t\).

PromptAD illustrates why a method protocol and an implementation-specific evaluation policy require separate records. Training on k target normals is legitimate few-normal-shot learning; a reproduction that selects checkpoints by target-test AUROC additionally consumes target labels in \(C_t\). The official repository citation identifies an implementation resource, but without a frozen commit and code locator it does not establish the policy of every version \citep{promptad_official_code_2024}. Reproductions should declare the version and checkpoint rule, and use fixed epochs or a justified validation criterion when target-test selection is inadmissible.

The following examples distinguish diagnostic use of test labels from deployment claims and identify information flows that require verification. Selecting F1-max on target labels is an oracle \(T_t\)
\citep{tsai_multi-scale_2022}. Marking a fixed top fraction of a test
batch as anomalous supplies an anomaly-prevalence prior that is
unsuitable when online rates vary \citep{liu_semi-supervised_2021}.
For PatchCLIP, the adapter update alone does not establish the source/target split in the material extracted for this review; \(S_s\) and target exclusion require separate verification
\citep{bai_patchclip_2024}. If synthetic anomalies draw material from
target-benchmark defect images, real-anomaly provenance must be recorded
in \(A_t/S_s\), not hidden behind the synthesis operator
\citep{peng_industrial_2024}.

PUFAD also demonstrates that unlabelled is not information-free: pool
size, anomaly prevalence, and repeated patterns directly affect
pseudo-normal selection \citep{an_few-shot_2024}. Protocol audits
must therefore trace thresholds, prevalence priors, unlabelled pools,
generation assets, checkpoints, and adapter weights in addition to
checking whether train and test folders are separate.

\subsubsection{Threshold calibration under zero-data conditions}\label{threshold-decisions-under-zero-data-conditions}

An alarm policy can be designed without target anomaly labels, but a false-alarm budget alone does not determine a numerical threshold. Candidate constructions include transferring a source-validation threshold, estimating a control limit from independently scored normal calibration data, or governed recalibration using confirmed-normal samples. Their validity depends on calibration sample size, score construction and distribution shift; reference-fitting samples cannot automatically be reused as independent calibration samples
\citep{guo_calibration_2017,zEZG26X3Z}. In contrast, F1-max on target test labels is only an oracle indication of potential ranking quality
\citep{tsai_multi-scale_2022}. An LVLM's natural-language yes/no output is also a decision and should be audited for confidence, abstention, sampling temperature, and model-version changes. A multimodal system should additionally test whether its threshold remains valid when one modality is unavailable or misregistered
\citep{zDZZ4PVL9,zGNJ5X9LQ}.

Zeiser et al.~further show that a scalar reconstruction score can
compress normal and anomalous samples into overlapping intervals,
whereas discriminator-feature clustering changes separability and
automatic threshold behavior \citep{zeiser_evaluation_2023}.
Zero-data thresholding is not merely a choice of quantile; it also depends
on whether the anomaly representation retains sufficient
information. A deployable system should define score transformations before evaluating the alarm policy, translate the allowed false-alarm budget into a threshold using declared calibration data and assumptions, and report ranking metrics separately from alarm metrics
\citep{zeiser_evaluation_2023,guo_calibration_2017,zEZG26X3Z}.

\subsubsection{Minimum reporting and supervision-boundary disclosure}\label{minimum-reporting-checklist-and-disclosure-of-supervision-boundaries}

Table~\ref{tab:reporting-checklist} translates the preceding audit issues into a tiered
reporting checklist covering all components of \(\boldsymbol{\mathcal{P}}\). The tiers are
deliberately graded rather than absolute. \emph{Minimum} is the disclosure needed
for a result to be interpretable at all; \emph{recommended} is what comparable
evaluation additionally requires; \emph{ideal} is what would support independent
reproduction. Protocols differ in what they can disclose, because industrial data
and threshold values are frequently proprietary. A tiered checklist is therefore
intended to be adoptable in stages rather than to declare non-compliance. Where a
field cannot be disclosed in full, stating that it exists, how it was derived, and
why it is withheld preserves more comparability than silence.

\begin{longtable}[]{@{}
 >{\raggedright\arraybackslash}p{(\linewidth - 4\tabcolsep) * \real{0.2400}}
 >{\raggedright\arraybackslash}p{(\linewidth - 4\tabcolsep) * \real{0.6800}}
 >{\raggedright\arraybackslash}p{(\linewidth - 4\tabcolsep) * \real{0.0800}}@{}}
\caption{Tiered reporting checklist. M = minimum, R = recommended, I = ideal.}\label{tab:reporting-checklist}\\

\toprule\noalign{}
\begin{minipage}[b]{\linewidth}\raggedright
Item
\end{minipage} & \begin{minipage}[b]{\linewidth}\raggedright
Information
\end{minipage} & \begin{minipage}[b]{\linewidth}\raggedright
Tier
\end{minipage} \\
\midrule\noalign{}
\endfirsthead
\toprule\noalign{}
\begin{minipage}[b]{\linewidth}\raggedright
Item
\end{minipage} & \begin{minipage}[b]{\linewidth}\raggedright
Information
\end{minipage} & \begin{minipage}[b]{\linewidth}\raggedright
Tier
\end{minipage} \\
\midrule\noalign{}
\endhead
\bottomrule\noalign{}
\endlastfoot
Target normal data \(N_t\) & all/k/0, selection, views, batches &
M \\
Target anomaly data \(A_t\) & images, labels, masks, evaluation-only &
M \\
Source-stage data \(S_s\) & normal source tasks, anomalies, masks, text, expert outputs &
M \\
Synthetic anomalies & rules, textures, GAN/diffusion, cross-domain &
R \\
Pretraining prior & backbone, weights, data description, version &
R \\
Target-specific knowledge \(K_t\) & CAD, BOM, manuals, tolerances,
defect vocabulary, and version & R \\
Unlabelled target pool & size, anomaly prevalence, batch order, and
overlap with evaluation data & R \\
Parameter update \(U_\theta\) & backbone, prompt, adapter, student, LoRA
& M \\
Memory/reference \(M_t\) & construction, size, retrieval, updates &
R \\
Test-batch access \(B_t\) & single sample, full pool, history, order &
M \\
Threshold policy \(T_t\) & fixed, source, support, budget, or oracle &
M \\
Calibration/model selection \(C_t\) & checkpoints, score scaling,
fusion, post-processing & M \\
Randomness & support seeds, mean, variance, worst case & R \\
Image-processing/runtime protocol & native resolution,
resize/crop/tiling, tile size/stride/overlap, aggregation, batch/precision,
P50/P95/P99, peak memory & I \\
Operating assumptions \(D_{\mathrm{op}}\) & latency, memory, false-alarm rate (FAR), miss,
economic cost, rollback & R \\
MLLM/API reproducibility & model snapshot, API date, temperature,
prompt, reference order, token cost & I \\
\end{longtable}

Private evaluation servers such as MVTec-AD2 can reduce direct label
tuning, but submission counts and development-set selection still
matter \citep{zVMGTFLA9,z2S5NREA5}. Recent preprints should be clearly distinguished from formally
published versions, and self-reported state-of-the-art (SOTA) claims should remain
conditional.

Supervision boundaries should also be explicit. Mixed-supervision
studies place weak image labels, sparse pixel masks, fully supervised
segmentation, and normal-only detection on a continuum, while classical
segmentation-based surface-defect detection represents the explicitly
pixel-supervised endpoint \citep{z8733L2HP,z2ZTQTGDV}. MAPL-like
methods further propagate sparse labels through pseudo-labeling
\citep{zRR43Z6MU}. Domain-specific inspection likewise illustrates that robustness may rely
on explicit target-domain training and supervision. A Bayesian prompt variant for railway catenary components is a further case: it targets a setting where anomalous samples are few and heterogeneous, which is where prompt posteriors are most useful and most difficult to validate \citep{yang_bclipader_2026}. These
routes can be practical in factories, but placing them in a single
unsupervised or few-shot column understates annotation and review costs.
For reproducible coding across studies, Appendix~A specifies how annotation
granularity, pseudo-label sources, and human verification are recorded.

\subsubsection{How to read the source-linked evidence}\label{disclosure-audit}

\begin{figure}[t]
\centering
\includegraphics[width=\textwidth,height=0.67\textheight,keepaspectratio]{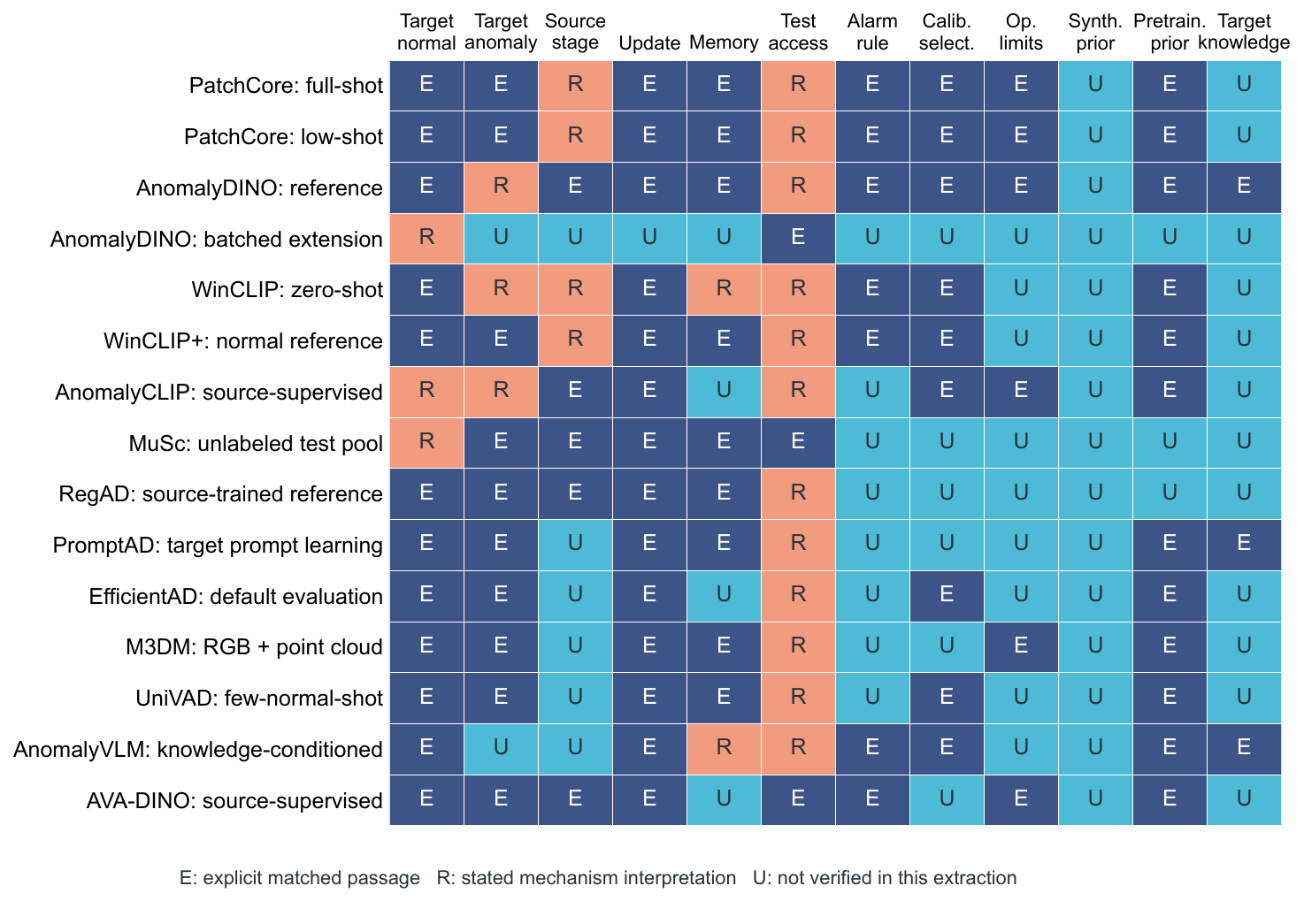}
\caption{Evidence coverage across twelve protocol fields for 15 illustrative settings. Online Resource~2 contains the complete ledger of 33 settings. E denotes an explicit source passage, R a mechanism-based interpretation, and U a field that could not be verified during evidence extraction. The codes describe the evidence for individual fields}\label{fig:disclosure-audit}
\end{figure}

The released ledger uses E for a source statement, R for a recorded interpretation and U for an unresolved field. Figure~\ref{fig:disclosure-audit} illustrates how evidence coverage varies across settings and protocol fields. A paper can provide different evidence for each of its variants. In particular, a verified score construction does not resolve the origin of the alarm threshold. The independently readable source record enables a second coder to assess those choices using the released rules.

\subsection{Engineering Quantification of the Deployment Framework}\label{sec:engineering-quantification}

The deployment framework specifies quantities rather than claiming measured factory performance. Table~\ref{tab:engineering-quantities} gives units and a worked arithmetic illustration. These values are assumptions for explaining a reportable operating point, not estimates extracted from the reviewed corpus. Ranking metrics cannot supply them without calibration and operational observations.

\begin{table}[htbp]
\centering
\caption{Quantification scheme for deployment-relevant evidence. Units and the worked illustration are stated so that the fields can be populated from a real line; the illustrated values are arithmetic examples, not measurements.}\label{tab:engineering-quantities}
\footnotesize
\begin{tabular}{@{}
p{\dimexpr0.2111\textwidth-2\tabcolsep\relax}
p{\dimexpr0.2222\textwidth-2\tabcolsep\relax}
p{\dimexpr0.5667\textwidth-2\tabcolsep\relax}@{}}
\toprule
Variable & Unit & Definition, and an illustrative worked value \\
\midrule
Inspection throughput & parts per hour & Parts processed per unit time at the specified operating point. \emph{Illustration:} at approximately 0.288\,s cycle time and 0.05\,s inference, about 12\,500 parts/h and 100\,000 parts per 8-hour shift. \\
False-alarm budget & alarms per shift & Expected false alarms budgeted per shift, set from review capacity. \emph{Illustration:} two reviewers at 30 reviews/h over 8\,h gives 480 reviews/shift; allocating half to false alarms gives 240/shift. \\
Required operating FPR & dimensionless & False-alarm budget divided by normal parts per shift. \emph{Illustration:} with 50 defects among 100\,000 parts, an expected budget of 240 false alarms over 99\,950 normal parts gives a target FPR \(\le 240/99950\), approximately \(2.40\times10^{-3}\). \\
Detection requirement & recall at that FPR & Fraction of defects that must be caught while holding the budget. \emph{Illustration:} 50 defects/shift require recall at the specified FPR. The review-load example assumes all 50 are caught; this is an assumption, not a detection result. \\
Review load & reviews per hour & Manual reviews generated per hour, including true alarms. \emph{Illustration:} 240 expected false alarms and 50 assumed true alarms over 8\,h give an expected load of 36.25 reviews/h, above the capacity of one reviewer (30/h) and below that of two (60/h). \\
Cost of a missed defect & currency per unit & Scrap, rework, or warranty cost of one escaped defect. \emph{Illustration:} expected loss equals escape rate times volume times unit cost, and is considered jointly with review cost and capacity when choosing the operating point. \\
Recalibration interval & parts or days & Production volume a threshold survives before drift degrades recall. \emph{Illustration:} monitor the false-alarm rate or score drift on confirmed-normal audit samples. Recall additionally needs independently confirmed defects; define the recalibration trigger and its uncertainty. \\
Marginal cost per reference & currency and seconds & Cost of adding one normal reference to the memory: acquisition, storage, and added retrieval latency. \emph{Illustration:} double the k-shot budget from 1 to 2 references and measure the change in both recall and latency. \\
\bottomrule
\end{tabular}
\end{table}

The illustration compares expected review load with staffing capacity under the stated assumptions. A per-shift capacity guarantee also depends on how the workload varies across shifts. Different plants may instead be constrained by misses, cycle time, sensing or maintenance. Miss cost and review cost influence the operating point, while recalibration and reference growth require longitudinal observations. None of these priorities can be ranked from an AUROC value or the hypothetical example alone.

\paragraph{Calibrating and independently verifying the budget.}
Let \(p_0=240/99{,}950\simeq0.24012\%\) be the target marginal false-positive rate per normal part. Freeze the score and use \(n_{\mathrm{cal}}\) separate, exchangeable clean calibration scores. An order-statistic alarm that fires only above the largest calibration score has marginal false-positive probability at most \(1/(n_{\mathrm{cal}}+1)\), by exchangeable ranks (strict inequality is conservative with ties). Thus 416 calibration normals are the minimum for this finite-threshold construction at \(p_0\). This is a marginal statement over calibration and a future normal, so it leaves uncertainty about the false-positive rate of the particular threshold selected.

To verify that fixed threshold, use a disjoint set of independently sampled representative normal parts. Under independent Bernoulli outcomes with a common false-positive probability, zero false alarms in \(n_{\mathrm{val}}\) parts give the exact one-sided 95\% binomial upper limit
\[
p_U=1-0.05^{1/n_{\mathrm{val}}}.
\]
The first sample size for which \(p_U\le p_0\) is 1,247. With any observed false alarm, compute the upper limit from its actual count and plan for a larger sample. If the same data select a threshold or model, the stated independent check no longer applies. Distinct shifts, cameras or lots may require stratified sampling and a dependence-aware design. Estimating recall requires an independent defect audit. An expected 240 false alarms per shift also leaves shift-to-shift variability; a hard review-capacity limit requires a predictive bound or operational reserve.

\paragraph{Sensitivity at the intended decision point.}
A ranking comparison at full AUROC may hide disagreement in the narrow range of false-positive rates that a plant can afford. When two detectors have similar rankings, report recall and its uncertainty at the independently calibrated budget, along with the number and types of defects available for verification. A partial ROC curve can summarize a common low-FPR interval, but its estimate is still limited by the number and representativeness of the normal parts. Aggregate results across categories can additionally conceal that one product generates most alerts. Use product-level denominators and define the aggregation rule before analysis. If a threshold is updated during a line trial, distinguish the fixed-policy validation period from monitoring and any later requalification. A few normal images used for reference-based inference therefore leave a separate question about how many normals are needed for calibration and validation.

\paragraph{What industrial studies have measured.}
EfficientAD reports approximately 2~ms model latency and over 600 images/s on its benchmark setup, which characterizes scoring compute rather than end-to-end inspection \citep{zQZ4S2S85}. A pharmaceutical blow-fill-seal preprint reports a 500~ms acquisition slot and a client test kit of 141 defective and 120 nominal products. With dedicated threshold tuning and a repeated-acquisition rule, it reports sensitivity of 96.76\% and specificity of 95.99\% (Section~6, Table~3) \citep{ferrari_bfs_2026}. The test kit and aggregation rule establish integration evidence for that evaluation. The 120 unique nominal products do not substantiate the illustrative low false-alarm budget, and repeated views of a product are not independent products. A steel rolling mill preprint reports six months of operating-line monitoring and a mean end-to-end alert latency of 280~ms, including capture and alert generation (Section~4) \citep{kurrey_rolling_2025}. Its process-event alerts address a different unit of analysis from part-level visual rejection. Together these cases distinguish compute timing, industrial test-kit evaluation and monitored operation. Each still needs a stated unit, threshold provenance and a denominator for any rare-error claim.

\begin{table}[htbp]
\centering
\caption{Published measurements at three evidence levels. NR means not reported for the corresponding deployment claim in the cited evaluation. Product-level and process-event measures use different units.}\label{tab:measured-deployment}
\footnotesize
\begin{tabularx}{\textwidth}{@{}p{0.21\textwidth}>{\raggedright\arraybackslash}X>{\raggedright\arraybackslash}X>{\raggedright\arraybackslash}X@{}}
\toprule
Study and scope & Latency and throughput & Alarm evidence and sample unit & Duration, drift and rollback \\
\midrule
EfficientAD \citep{zQZ4S2S85}, compute benchmark & Approximately 2 ms and over 600 images/s; image-scoring setup & NR for a fixed production FPR; benchmark discrimination reported & Production duration, drift and rollback NR \\
\citet{ferrari_bfs_2026}, industrial test kit & 500 ms acquisition slot; sustained plant throughput NR & 95.99\% specificity under the repeat policy; 120 nominal products in test kit & Ten acquisitions per product; longitudinal drift and rollback NR \\
\citet{kurrey_rolling_2025}, operating-line process monitoring & 280 ms mean end-to-end per frame; 42 FPS mean server processing & Reported 2.8\% process false-alarm rate; no normal-product FPR denominator & Six months; drift-stratified outcomes and rollback NR \\
\bottomrule
\end{tabularx}
\end{table}

The study-level results in Table~\ref{tab:measured-deployment} are separated from the recommended validation design in Section~\ref{sec:deployment-future}. Where a source reports a test-kit result, validation on repeated acquisitions documents performance under that kit's policy. Claims about live operation additionally depend on the product mix, the time horizon and the way decisions are reconciled with external quality records.

\subsection{From Comparable Metrics to Deployment-Relevant Evidence}

Protocol-aware evaluation must disclose mean performance, support-set variance, target-data access, parameter updates, memory construction, test-pool visibility, and threshold provenance. AUROC and AUPRO describe ranking, but they cannot replace false alarms, missed defects, latency, and maintenance cost at a fixed operating point
\citep{zAIVRZ2W4,zQ8N3WZQT,guo_calibration_2017}. Only when these elements are reported together does a method matrix become reusable evidence rather than a literature index. The endpoint of evaluation is not a leaderboard; it is protocol selection for a concrete industrial setting.

\FloatBarrier
\section{Deployment-Oriented Synthesis and Research Agenda}\label{sec:deployment-future}

The generality of the framework beyond the industrial instantiation is discussed in Section~\ref{sec:limitations}. The final substantive chapter turns the preceding evidence into research judgments and deployment decisions. It synthesizes durable mechanisms and recurring bottlenecks across protocols, then examines product onboarding, cross-product transfer, edge inference, online updates, and human-in-the-loop governance. Open problems are framed as falsifiable research questions rather than as a detached wish list.

\subsection{Durable Mechanisms and Challenges for Reliable Industrial Deployment}

Cross-paper comparison shows that a performance gain sometimes comes less from network architecture than from resource substitution. A method may use a large unlabeled target pool to compensate for too few verified normal images, replace target images with a product quality specification, replace gradient training with prototype fitting, or add depth and thermal sensors to reveal defects that RGB cannot observe
\citep{an_few-shot_2024,cao_personalizing_2025,huang_prototype-based_2023,li_mulsen_2025}. Each substitution can improve detection, but moves cost from annotation, training, or image collection to data acquisition, engineering knowledge, storage, or hardware. Method comparison should ask not only whether performance improves, but which resource pays for the new capability.

\subsubsection{Four protocol-induced sources of uncertainty}\label{four-protocol-induced-sources-of-uncertainty}

Four sources of uncertainty recur across protocols. The first is a \textbf{normal coverage gap}: the reference data omit legitimate poses, material batches, or illumination conditions that will later occur in production, causing unseen normal patterns to be flagged as anomalous. PatchCore, AnomalyDINO, SubspaceAD, and other few-shot memory methods all face this problem
\citep{zGHYX8ITJ,z2SHDAWHV,z39BSK438}. The second is \textbf{prior mismatch}: ImageNet, CLIP, DINO, SAM, or LVLM knowledge learned from large general-purpose corpora may capture object semantics while remaining insensitive to small, low-contrast, or material-specific industrial defects
\citep{z38TUL7DG,z3PV649Z3,zMS7VVL82,zDZZ4PVL9}. The third is \textbf{boundary construction error}. CutPaste, DRAEM, SimpleNet, GLASS, and diffusion-based methods depend on synthetic anomalies; if their texture, scale, or structure differs greatly from real defects, the learned normal--anomaly boundary is misplaced
\citep{zNNDWH37V,zSTGFXKJ7,zCSLY7GA8,zI3X8Y9MU}. The fourth is \textbf{calibration uncertainty}: scores from different products, feature layers, image scales, sensing modalities, and production batches need not share the same range. A higher AUROC indicates better ranking, but does not guarantee more detected defects under a fixed false-alarm budget
\citep{guo_calibration_2017,zAIVRZ2W4}.

\subsubsection{The enduring role and limits of prompt mechanisms}\label{the-enduring-role-and-limits-of-prompt-mechanisms}

A prompt tells a foundation model what comparison it should make. Handwritten text can direct CLIP's general semantics toward normal and anomalous products, while a learned prompt adjusts that description from data. WinCLIP establishes strong handcrafted templates; PromptAD, AnomalyCLIP, AdaCLIP, VCP-CLIP, and PromptMoE demonstrate the additional value of learned prompts
\citep{zRQQA3FW2,z7GUHELTS,zR6DYHXEF,zVWFX8QY5,zSRR6LIVK,z3N6FURKM}. Many industrial defects, however, appear only as a local texture or dimensional deviation and cannot be described precisely by generic words such as damaged or broken. Quality criteria may also depend on material and process tolerances
\citep{zSRR6LIVK}. Prompts are more likely to remain lightweight interfaces among adapters, prototypes, retrieval, and rule engines than to define abnormality through ever larger template lists.

MLLM in-context references can also be viewed as prompt memory, but their
benefit is not monotonic in sample count. In one low-shot evaluation,
GPT-4V improves from zero-shot to one-shot and then loses recall with
three references \citep{schiele_low-shot_2024}. Prompt research must
consequently expand from wording to context capacity, reference order,
visual-token budget, and abstention.

\subsubsection{From static memory banks to governed operational assets}\label{from-static-memory-banks-to-governed-operational-assets}

External memory keeps the normal samples or historical defects used by a detector outside the network parameters. Its value extends beyond accuracy: engineers can inspect, add, delete, and audit concrete references. Billion-scale retrieval infrastructure makes large case libraries feasible \citep{zUWK8V4YB}. Active learning and coreset selection can improve reference acquisition \citep{zYQHF4NXT}, while the separation of parametric and retrieved knowledge in RAG inspires industrial case retrieval \citep{zX37R6LGQ}. Future memories should retain normal patches, defect cases, process batches, camera conditions, and human review results together with contamination detection, version control, and forgetting policies; such version dependencies and feedback loops are recognized sources of technical debt in production machine-learning systems
\citep{sculley_hidden_2015}. Only with such traceability does memory become a governed quality asset rather than an opaque component used to raise a benchmark score.

SMCC and ITNM demonstrate two memory-update paths: joint
feature/cluster-center updates during training and incremental template
absorption during operation
\citep{liu_unsupervised_2023,wang_incremental_2024}. Both expose
governance questions: whether old and new score distributions remain
comparable, how contamination is rolled back, and when a nominal k-shot
system has effectively become continuously accumulated full-shot. Future
memory benchmarks should include versioned references, deletion tests,
and contamination recovery, not only compression ratios.

\subsubsection{Foundation representations under quality and operational constraints}\label{capability-ceilings-of-foundation-representations-and-constraints-from-quality-standards}

DINOv2/v3 may remain strong for local correspondence; CLIP is valuable
for open defect descriptions; SAM can refine regions; and LVLMs can
explain and coordinate workflows
\citep{z3PV649Z3,z38TUL7DG,zMS7VVL82,zDZZ4PVL9}. The likely future is compositional,
not a single winning backbone. Stronger foundation models increase the
need to state which component supplies normality, anomaly knowledge,
memory, and calibration.

BTF provides an important 3D counterexample: classical
rotation-invariant geometric descriptors can outperform complex learned
point-cloud features under a particular benchmark
\citep{horwitz_back_2023}. Foundation features should be justified
through stable correspondence, local-defect sensitivity, and
cross-device reproducibility rather than parameter count or pretraining
scale.

\subsubsection{Boundary exploration and evaluation bias in generative methods}\label{boundary-exploration-and-evaluation-bias-in-generative-methods}

Synthetic defects can support stress testing, active sampling, and
rare-failure rehearsal. Visual realism, Fr\'echet inception distance (FID), or text consistency does
not prove coverage of real quality risks. More durable work will use
process/physics constraints, quality-aware weighting, explicit
few-real-defect versus zero-target-defect protocols, and evaluation
under real batch false alarms \citep{zFKKUSWRY,zXG6FMHKX}.

DAF, GRAD, and RealNet improve synthetic supervision through reduced
appearance sensitivity, broader structural/logical boundary coverage,
and controllable anomaly strength respectively
\citep{cai_discrepancy_2024,dai_generating_2024,zhang_realnet_2024}.
Their common direction is not photorealism for its own sake, but
detector stability across generation policies and transfer to
real-defect boundaries.

\subsubsection{Robustness, explainability, and falsifiability as independent evaluation dimensions}\label{robustness-explainability-and-falsifiability-as-independent-evaluation-dimensions}

IAD papers often reduce robustness to cross-dataset AUROC, although
operational risks also include adversarial perturbations, sensor noise,
memory contamination, prompt variation, repeated anomalies that violate
rarity assumptions, and foundation-model version changes
\citep{zKCYKMXMD,zVL7DFPNA}. Class activation mapping (CAM) and gradient-weighted class activation mapping (Grad-CAM) can identify attended
regions, but visual agreement between a
heatmap and a defect does not establish a correct causal explanation.
Explainability can be separated into three layers: whether the score is
traceable to references or patches, whether the localized region matches
the defect, and whether textual or rule-based explanations remain
faithful to visual evidence. Each layer should admit counterexamples and
failure reports.

Training-memory contamination supplies complementary operational
evidence: noisy-normal GAN work shows that a small number of defect pixels
inside nominal training images can teach a generator to reproduce defects
\citep{kimura_anomaly_2018}. This failure is not visible in average
clean-test AUROC and should be tested independently of ranking accuracy.

Future benchmarks should include protocol stress tests that vary support
seeds, target anomaly rates, test-batch sizes, camera conditions, prompt
synonyms, and foundation-model versions. A method that leads in mean
AUROC but is highly sensitive to these changes may be less valuable than
a slightly weaker but predictable system.

\subsection{Governed Factory Deployment and Closed-Loop Updating}

\begin{figure}[t]
\centering
\includegraphics[width=\textwidth,height=0.78\textheight,keepaspectratio]{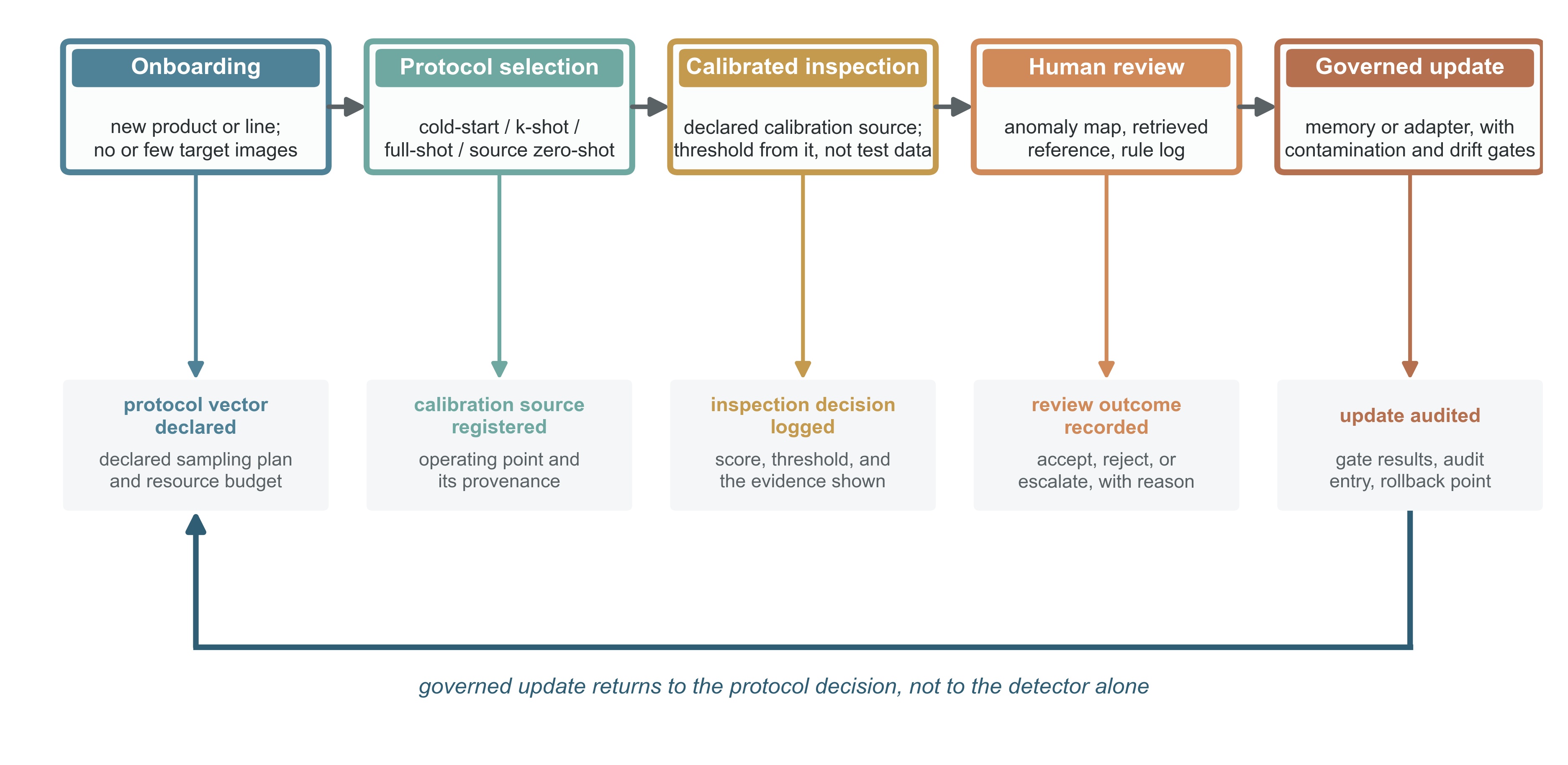}
\caption{The factory deployment loop. Onboarding, protocol selection, calibrated inspection, human review and governed update form one cycle, and each stage both declares its premises and leaves an auditable record. Maintenance and evidence governance are part of the detection problem rather than an afterthought}\label{fig:factory-closed-loop}
\end{figure}

Figure~\ref{fig:factory-closed-loop} shows how foundation representations, external memory, and lightweight calibration can be connected to an auditable quality loop. The loop treats model capability, data governance, threshold management, human review, and update rollback as parts of one operational system.

\subsubsection{Protocol selection across representative industrial scenarios}\label{protocol-selection-across-representative-industrial-scenarios}

Zero-data product launch favors fixed foundation models, training-free
inductive zero-shot, or source-trained zero-shot backed by a historical
industrial data platform \citep{zRQQA3FW2,zR6DYHXEF}. The initial
objective should be screening and data acquisition, not immediate
autonomous rejection. With 1--16 clean normal references,
target-training-free methods such as AnomalyDINO, SubspaceAD, and UniVAD
avoid a target gradient-fitting step, although safety and threshold validity still require testing
\citep{z2SHDAWHV,z39BSK438,z53MG9RT6}. Stable mature lines should
exploit full-shot normal data and efficient distillation/memory methods
rather than discard legitimate data to claim few-shot status
\citep{zGHYX8ITJ,zQZ4S2S85}. Cross-factory transfer requires explicit
camera, illumination, and process-shift evaluation
\citep{zU84U7WF6,zPQQXKRUQ}. Edge artificial intelligence (AI) emphasizes latency, peak memory,
offline operation, and model multiplicity; LiZAD, EfficientAD, and CFM
provide relevant engineering evidence
\citep{z448MFXZ4,zQZ4S2S85,zMXDVU3MX}. Human review benefits from
LVLMs only when anomaly maps, retrieved evidence, and rule logs remain
available \citep{z4YIUYMM5,zYX4E2VWZ}.

\begin{figure}[t]
\centering
\includegraphics[width=\textwidth,height=0.67\textheight,keepaspectratio]{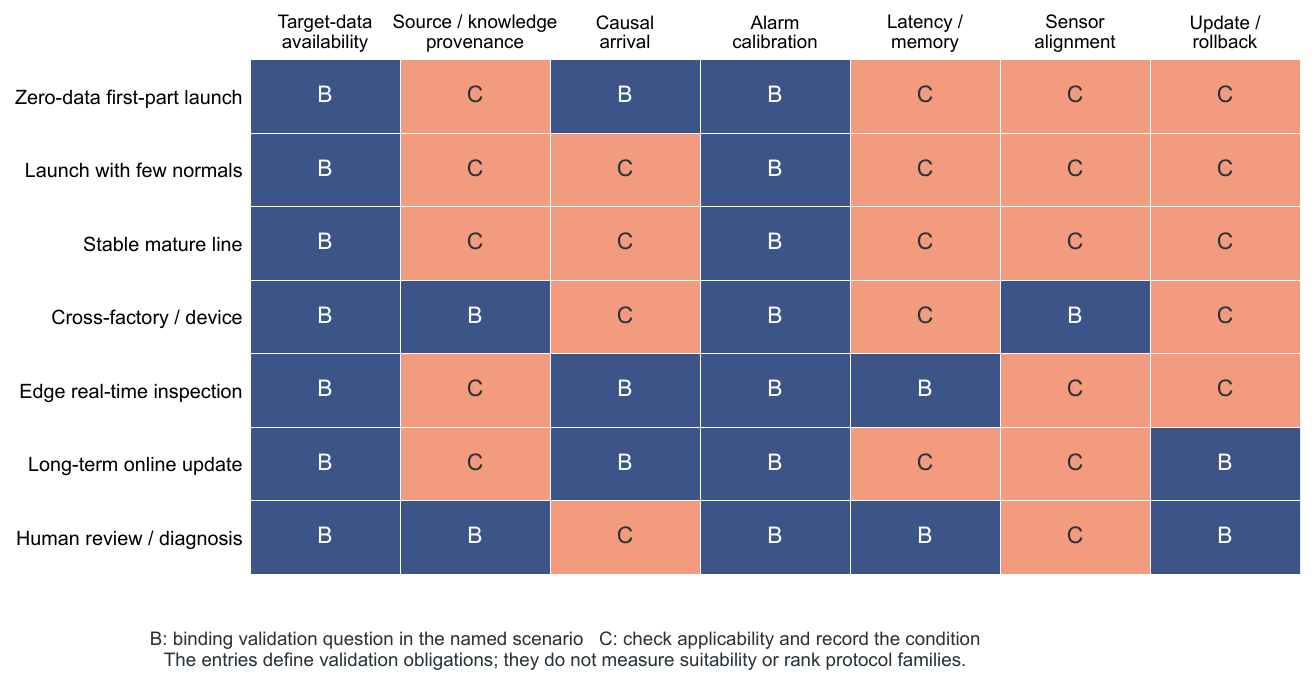}
\caption{Scenario constraints and required deployment evidence. Marks identify binding or conditional questions about target references, source information, test access, calibration, compute, sensing and governed updates. They express scenario definitions and validation obligations rather than measured suitability or preferred protocol families}\label{fig:deployment-scenarios}
\end{figure}

Figure~\ref{fig:deployment-scenarios} maps scenarios to the constraints that an admissible system must address. The graphic does not score or rank protocol families: an image-data budget alone does not determine memory, latency, calibration feasibility or update safety. Table~\ref{tab:deployment-scenarios} gives starting points and fallback policies to test against those constraints.

\begin{longtable}[]{@{}
 >{\raggedright\arraybackslash}p{(\linewidth - 8\tabcolsep) * \real{0.2000}}
 >{\raggedright\arraybackslash}p{(\linewidth - 8\tabcolsep) * \real{0.2000}}
 >{\raggedright\arraybackslash}p{(\linewidth - 8\tabcolsep) * \real{0.2000}}
 >{\raggedright\arraybackslash}p{(\linewidth - 8\tabcolsep) * \real{0.2000}}
 >{\raggedright\arraybackslash}p{(\linewidth - 8\tabcolsep) * \real{0.2000}}@{}}
\caption{Deriving protocols and validation priorities from industrial scenarios.}\label{tab:deployment-scenarios}\\

\toprule\noalign{}
\begin{minipage}[b]{\linewidth}\raggedright
Scenario
\end{minipage} & \begin{minipage}[b]{\linewidth}\raggedright
Data and constraints
\end{minipage} & \begin{minipage}[b]{\linewidth}\raggedright
Recommended starting point
\end{minipage} & \begin{minipage}[b]{\linewidth}\raggedright
Pre-deployment validation
\end{minipage} & \begin{minipage}[b]{\linewidth}\raggedright
Fallback
\end{minipage} \\
\midrule\noalign{}
\endfirsthead
\toprule\noalign{}
\begin{minipage}[b]{\linewidth}\raggedright
Scenario
\end{minipage} & \begin{minipage}[b]{\linewidth}\raggedright
Data and constraints
\end{minipage} & \begin{minipage}[b]{\linewidth}\raggedright
Recommended starting point
\end{minipage} & \begin{minipage}[b]{\linewidth}\raggedright
Pre-deployment validation
\end{minipage} & \begin{minipage}[b]{\linewidth}\raggedright
Fallback
\end{minipage} \\
\midrule\noalign{}
\endhead
\bottomrule\noalign{}
\endlastfoot
Zero-data product launch & No target images, short lead time & Strict
cold-start or source-trained zero-shot & Fixed threshold, prompt
stability, unknown-category false alarms & Full human inspection/rule
vision \\
Launch with few normals & 1--16 verified normal images &
Target-training-free k-shot & Support variance, coverage curve, memory
latency & Acquire representative references \\
Stable mature line & Large normal history & Full-shot memory,
distillation, or reconstruction & Fixed FAR, throughput, long-term drift
& Freeze incumbent and shadow new model \\
Cross-factory/device transfer & Source model, changed imaging & Source
zero-shot + limited calibration & Camera/\allowbreak illumination shift, threshold
transfer & Plant-specific adapter/\allowbreak threshold \\
Edge AI & Limited compute, memory, connectivity & EfficientAD or
lightweight zero/k-shot & Peak memory, offline operation, warm-up &
Cloud review or cascaded inspection \\
Online update & Continuously changing normality & Frozen backbone +
governed memory/adapter & Contamination, forgetting, rollback, audit &
Shadow model and human gate \\
Human-in-the-loop review & Secondary decision allowed & Detector +
retrieval + LVLM/agent & Evidence faithfulness, hallucination, latency,
privacy & Return maps and nearest references \\
\end{longtable}

Protocol selection can be refined by identifying the resource being substituted. If a new product has no images but a complete quality specification, knowledge-conditioned zero-shot systems such as AnomalyVLM can first convert the specification into candidate rules. If only k normal images exist and no stable stream is available, frozen reference methods are easier to control. PUFAD-style PU adaptation becomes attractive only when a large unlabelled stream exists and contamination gates are in place \citep{cao_personalizing_2025,an_few-shot_2024}. If defects may be internal, further RGB optimization is misplaced; a sensing design represented by MulSen-AD should be evaluated \citep{li_mulsen_2025}.

Edge deployment should also avoid assuming that a smaller foundation
model is always the right baseline. PCA/HBOS provides a low-compute
option for repetitive textures, FADeR repairs masking with a minimal
module, and SuperSimpleNet reports throughput, seed stability, and
supervision switching
\citep{zhang_rethinking_2023,park_feature_2025,rolih_supersimplenet_2024}.
They are resource-matched baselines for DINO/CLIP systems, rather than AUROC-only competitors.

\subsubsection{Economic cost and operational utility in industrial deployment}\label{industrial-economic-cost-and-operational-utility}

Industrial value depends on more than latency, memory, and AUROC.
Surveys of industrial applications repeatedly connect automated
inspection to operator workload, production efficiency, and quality
loss, while efficient IAD methods increasingly report throughput and
resource use \citep{z8EJZ39SW,zEZG26X3Z,zQZ4S2S85}. A non-normative
cost accounting lens is

\[
\begin{aligned}
C_{\mathrm{IAD}}={}&c_{\mathrm{FA}}N_{\mathrm{FA}}+c_{\mathrm{miss}}N_{\mathrm{miss}}+c_{\mathrm{op}}H_{\mathrm{review}}\\
&+c_{\mathrm{down}}T_{\mathrm{down}}+c_{\mathrm{rework}}N_{\mathrm{rework}}+C_{\mathrm{sensor}}+C_{\mathrm{compute}}.
\end{aligned}
\]

The coefficients are plant-specific and should not be compared as
universal constants. They force evaluation to state whether a method
reduces false alarms at the cost of slower inspection, requires more
operator review, increases changeover downtime, or adds sensors and
compute.

To avoid approximating industrial value by AUROC and throughput alone,
Table~\ref{tab:industrial-cost} maps major cost components to observable units and protocol
variables.

\begin{longtable}[]{@{}
 >{\raggedright\arraybackslash}p{(\linewidth - 4\tabcolsep) * \real{0.3333}}
 >{\raggedright\arraybackslash}p{(\linewidth - 4\tabcolsep) * \real{0.3333}}
 >{\raggedright\arraybackslash}p{(\linewidth - 4\tabcolsep) * \real{0.3333}}@{}}
\caption{Industrial cost variables that complement technical metrics.}\label{tab:industrial-cost}\\

\toprule\noalign{}
\begin{minipage}[b]{\linewidth}\raggedright
Cost component
\end{minipage} & \begin{minipage}[b]{\linewidth}\raggedright
Observable unit
\end{minipage} & \begin{minipage}[b]{\linewidth}\raggedright
Protocol relevance
\end{minipage} \\
\midrule\noalign{}
\endfirsthead
\toprule\noalign{}
\begin{minipage}[b]{\linewidth}\raggedright
Cost component
\end{minipage} & \begin{minipage}[b]{\linewidth}\raggedright
Observable unit
\end{minipage} & \begin{minipage}[b]{\linewidth}\raggedright
Protocol relevance
\end{minipage} \\
\midrule\noalign{}
\endhead
\bottomrule\noalign{}
\endlastfoot
False alarms & rejected normal parts, stops, reviews per shift &
Threshold and calibration policy \(T_t,C_t\) \\
Missed defects & escapes, warranty events, severity-weighted misses &
Boundary knowledge and risk tolerance \\
Operator review & review minutes, interventions, escalation rate &
LVLM/agent and human-in-the-loop assumptions \\
Downtime/changeover & minutes per product launch or model update &
k-shot/full-shot start-up cost and rollback \\
Rework and scrap & parts or monetary loss per batch & Decision policy,
localization quality, traceability \\
Inspection speed & parts per minute, tail latency, warm-up time & Edge
deployment and model multiplicity \\
Sensors and compute & camera/3D hardware, memory, energy, API cost &
Multimodal and foundation-model deployment \\
\end{longtable}

\subsubsection{Stability-plasticity trade-offs in online updates}\label{stability-plasticity-trade-offs-and-online-updates}

Online updates face a stability--plasticity trade-off. Plasticity is the ability to absorb legitimate normal variation from a new batch; stability is the ability to retain earlier, verified normal modes. An adapter or prototype updated with only one or two samples may instead absorb reflections, contamination, or mislabeled defects into the normal distribution
\citep{zKCYKMXMD,kimura_anomaly_2018}. Continual-learning research shows that the two requirements must be balanced through memory, regularization, structural isolation, or replay \citep{z777ZB7S4}. Two recent continual systems make the trade-off explicit: one anchors representations against visual drift using foundation-model priors as tasks arrive, and one reconstructs features from a memory of prompts across sequential tasks \citep{zhou_raipp_2026,chen_mpfr_2026}. Practical IAD safeguards include frozen
backbones, bounded LoRA/adapter updates, anchor memories, exponential moving average (EMA)
prototypes, shadow-mode pre/post-update false-alarm audits, minimum
update batches, human confirmation, complete data and parameter
versioning, and rollback; reference poisoning and uncertainty audits
show why such safeguards remain necessary even for frozen-feature
few-shot systems \citep{zKCYKMXMD,zVL7DFPNA}. The protocol should state when
a system moves from \(N_t=k\) to accumulated \(N_t>k\). These
safeguards synthesize reported continual-learning, memory, and
robustness practices rather than constituting a certified update
standard.

Dynamic memory offers concrete starting points for controlled online
updates. SMCC compresses normal patterns into cluster centers and a
fixed-capacity bank, while ITNM incrementally absorbs new templates
\citep{liu_unsupervised_2023,wang_incremental_2024}. Deployment still
requires shadow evaluation, versioned thresholds, and contamination
rollback; otherwise, incremental learning silently rewrites the
definition of normal.

\subsubsection{From anomaly detection to closed-loop quality management}\label{from-anomaly-detection-to-closed-loop-quality-management}

A factory-facing IAD system can be organized into five connected layers. A foundation model extracts visual or language representations. External memory stores normal references, defect cases, and process metadata. A lightweight adapter or prototype calibrates the system to local conditions. An LVLM or agent converts anomaly scores, retrieved neighbors, and quality rules into a reviewable report. Finally, the quality-management layer handles thresholds, work orders, human confirmation, update gates, and audits
\citep{zGHYX8ITJ,z4YIUYMM5}. This decomposition does not require every plant to deploy every module. It requires each layer to state which data it consumes, where the system falls back after failure, and who remains responsible for the final decision.

Cross-factory deployment also introduces privacy and governance. Source
anomaly data may be proprietary; cloud foundation-model APIs may not
accept factory images; and ``normal'' criteria can conflict across
plants \citep{zYG564IW6,sculley_hidden_2015}. Promising approaches include local frozen backbones, exportable
adapters, de-identified feature memories, federated prototype
aggregation, plant-specific thresholds, and centralized audit logs. Such
constraints belong in \(D_{\mathrm{op}}\), not only in a generic claim
of industrial applicability.

Edge deployment is the constraint that makes these quantities binding rather
than optional: adapting two widely used detectors to resource-limited hardware
requires stating a memory and compute budget alongside the detection result
\citep{stropeni_edgevad_2026}.

A quality loop must also separate detecting an anomaly from grouping and
treating it. AnomalyNCD converts anomaly maps into novel anomaly
classes, while MANTA and Anomaly-OV provide visual-text knowledge and
cause/recommendation evaluation
\citep{huang_anomalyncd_2025,fan_manta_2025,xu_anomalyov_2025}. These
modules fit after a calibrated detector: the visual model first supplies
evidence, then clustering, naming, retrieval, and work-order
recommendations operate with an explicit abstention path. An auditable
work order should retain evidence identifiers linking the anomalous
region, reference neighbors, and quality rules to the final
recommendation. The language layer must not overwrite the detector score
or silently modify an alarm threshold, and human confirmation and
subsequent disposition should be written back as versioned operational
records.

\subsection{A Protocol-Driven Research Agenda for Industrial Anomaly Detection}\label{sec:research-agenda}

The preceding synthesis yields research questions rather than a generic
list of future topics. Each agenda item follows the same chain:
\emph{observed gap} \(\rightarrow\) \emph{evidence synthesized in this
survey} \(\rightarrow\) \emph{research question} \(\rightarrow\)
\emph{required evaluation}. The resulting hypotheses are deliberately
falsifiable. They identify what should be measured when a future study
claims that an additional prompt, reference, memory update, threshold,
benchmark, or representation improves industrial anomaly detection.

Table~\ref{tab:research-agenda} condenses the six principal agendas. It is
intended as a research-design table, not as a ranking of methods or a
claim that the proposed experiments are already available in existing
benchmarks.

\begin{longtable}[]{@{}
 >{\raggedright\arraybackslash}p{(\linewidth - 6\tabcolsep) * \real{0.2500}}
 >{\raggedright\arraybackslash}p{(\linewidth - 6\tabcolsep) * \real{0.2500}}
 >{\raggedright\arraybackslash}p{(\linewidth - 6\tabcolsep) * \real{0.2500}}
 >{\raggedright\arraybackslash}p{(\linewidth - 6\tabcolsep) * \real{0.2500}}@{}}
\caption{Protocol-derived research agenda. Each row links a literature-observed gap to evidence, a research question, and an evaluation that could resolve it}\label{tab:research-agenda}\\

\toprule\noalign{}
\begin{minipage}[b]{\linewidth}\raggedright
Review-derived gap
\end{minipage} & \begin{minipage}[b]{\linewidth}\raggedright
Evidence synthesized in this survey
\end{minipage} & \begin{minipage}[b]{\linewidth}\raggedright
Research question
\end{minipage} & \begin{minipage}[b]{\linewidth}\raggedright
Required evaluation
\end{minipage} \\
\midrule\noalign{}
\endfirsthead
\toprule\noalign{}
\begin{minipage}[b]{\linewidth}\raggedright
Review-derived gap
\end{minipage} & \begin{minipage}[b]{\linewidth}\raggedright
Evidence synthesized in this survey
\end{minipage} & \begin{minipage}[b]{\linewidth}\raggedright
Research question
\end{minipage} & \begin{minipage}[b]{\linewidth}\raggedright
Required evaluation
\end{minipage} \\
\midrule\noalign{}
\endhead
\bottomrule\noalign{}
\endlastfoot
Prompt-only scaling & Weak language semantics for material-dependent and subtle texture defects; prompt and reference wording affects CLIP/LVLM results & When should visual evidence replace additional prompts? & Prompt-count curves across structural, texture, and logical anomalies; compare prompts, visual prototypes, retrieval, and hybrids \\
Static memory under drift & Fixed galleries face a coverage--contamination--forgetting conflict, while current benchmarks usually use one static split & What should memory add, retain, forget, or roll back under continuous production drift? & Temporally ordered streams with legitimate drift, rare old normal modes, contamination, repeated defects, and sensor shift; report detection, memory size, contamination, forgetting, and recovery \\
Per-target threshold calibration & Oracle or category-specific thresholds create hidden information and maintenance cost although papers often emphasize AUROC & Can an operating threshold transfer without target anomalies? & Compare oracle, per-category validation, source-calibrated, normal-support, and fixed false-positive rate (FPR) calibration; report operating FPR, misses, calibration error, transfer degradation, and recalibration frequency \\
Single-benchmark SOTA & Methods with different \(\boldsymbol{\mathcal{P}}\) consume unequal target data, source supervision, test visibility, and hardware resources & What constitutes a fair leaderboard across protocols? & Stratify by target-normal budget, target updates, source supervision and test access, allowing attributes to combine; then compare discrimination, localization, calibration, robustness, memory, latency and cost \\
LVLM reference scaling & More in-context references can increase visual-token competition; one-shot results may exceed three-shot results & What is the optimal evidence budget for LVLM-based IAD? & Evaluate \(k=0,1,2,4,8,16\) with reference ordering, normal/defect ratio, same- versus cross-product references, token budget, and irrelevant-reference contamination; report accuracy, localization, hallucination, latency, and token cost \\
Deep 3D superiority & Representation rankings change with rotation, registration, point density, missing points, and sensor transfer; classical geometry remains competitive in some regimes & Under which geometric conditions do learned representations dominate hand-crafted descriptors? & Stress-test FPFH-like, learned, and hybrid representations under controlled pose, density, registration, noise, cross-sensor, and sparse-defect conditions \\
\end{longtable}

\subsubsection{Prompt scaling beyond language templates}

The first hypothesis is that prompt-only scaling will show diminishing
returns as template diversity increases, particularly for weakly semantic
and material-dependent defects. WinCLIP, PromptAD, AnomalyCLIP, and
VCP-CLIP show that prompt construction and learned language interfaces
affect the score, but visual prototypes and retrieval can provide
evidence that a defect name cannot express
\citep{zRQQA3FW2,z7GUHELTS,zR6DYHXEF,zSRR6LIVK}. The question is when
additional prompts stop improving discrimination and when visual
references or adapters become the better resource. A decisive study
should fix the backbone, vary prompt count and wording, compare
prompt-only, visual-reference, retrieval, and hybrid systems, and plot
performance against prompt budget separately for structural, texture, and
logical anomalies.

\subsubsection{Governed memory under production drift}

The second hypothesis is that ungoverned static memory will fail under
long-term drift. PatchCore, AnomalyDINO, SubspaceAD, SMCC, and ITNM
demonstrate the value of explicit normal references, compressed
prototypes, or incremental templates, while the preceding synthesis
shows that coverage, contamination, and forgetting cannot be optimized
independently \citep{zGHYX8ITJ,z2SHDAWHV,z39BSK438,liu_unsupervised_2023,wang_incremental_2024}.
The unresolved question is how a memory should decide what to add,
retain, forget, and roll back when normality changes. Future work should
replace a shuffled static split with a temporally ordered stream that
contains legitimate normal drift, rare old normal modes, occasional
contamination, repeated defects, and sensor or illumination shifts. It
should report detection performance together with memory size,
contamination rate, forgetting of earlier normal modes, and recovery
after rollback.

\subsubsection{Risk-constrained threshold calibration}

The third hypothesis is that target-specific threshold tuning will not
scale across products. The literature distinguishes ranking metrics from
deployable operating points, but target-test F1, category-specific
thresholds, and undocumented post-processing still make the alarm
boundary difficult to audit \citep{zAIVRZ2W4,zQ8N3WZQT,z2S5NREA5}. The
protocol vector identifies this issue through \(T_t\) and \(C_t\): the
central question is whether calibration can be performed from normal
support, source data, or a fixed false-alarm budget without target anomaly
labels. A future benchmark should compare oracle target-test, per-category
validation, source-calibrated global, normal-only support, and fixed-FPR
policies. It should report operating FPR, missed defects, calibration
error, threshold-transfer degradation, and recalibration frequency rather
than AUROC alone.

\subsubsection{Protocol-stratified leaderboards}

The fourth hypothesis is that single-benchmark SOTA will lose
explanatory value when methods with different protocol vectors are ranked
together. The paired comparisons in this survey show the resource
differences directly: PatchCore versus AnomalyDINO changes normal
coverage, WinCLIP versus AnomalyCLIP changes source supervision, MuSc
versus fixed-model zero-shot changes test-pool visibility, and few-defect
methods versus few-normal-shot methods changes target-anomaly access
\citep{zGHYX8ITJ,z2SHDAWHV,zRQQA3FW2,zR6DYHXEF,zI9RP3Z7D,zW4TNEFZV,chen_patch_2024}.
The research question is what a fair leaderboard means when methods
consume unequal evidence. A useful evaluation should first partition by
protocol and only then compare discrimination, localization, calibration,
robustness, memory, latency, and deployment cost.

\subsubsection{Evidence budgets for LVLM-based inspection}

The fifth hypothesis is that more in-context references do not guarantee
better LVLM detection. Existing low-shot evidence reports improvement
from zero-shot to one-shot but a recall decrease with three references,
which is consistent with visual-token competition and context-order
effects rather than a simple monotonic data law
\citep{schiele_low-shot_2024}. The open question is whether an optimal
reference budget depends on anomaly type, image complexity, and context
allocation. Experiments should evaluate \(k=0,1,2,4,8,16\), vary
reference ordering, normal-to-defect ratio, same- versus cross-product
references, resolution, token budget, and irrelevant-reference
contamination, and report detection, localization, hallucination,
latency, and token cost as functions of \(k\).

\subsubsection{Geometric regimes for 3D representations}

The sixth hypothesis is that deep 3D representations will not
unconditionally replace classical geometric descriptors. The relevant
gap is not whether a learned model wins on average, but whether the
ranking changes under rotation, registration error, point density,
missing points, sensor noise, cross-sensor transfer, and sparse defects.
Evidence that FPFH-like descriptors remain competitive in some settings
shows why representation claims should be conditioned on the operating
regime \citep{horwitz_back_2023}. Future work should compare classical,
learned, and hybrid representations under controlled geometric stress
and report the conditions under which each representation is preferable.

\begin{figure}[t]
\centering
\includegraphics[width=\textwidth,height=0.62\textheight,keepaspectratio]{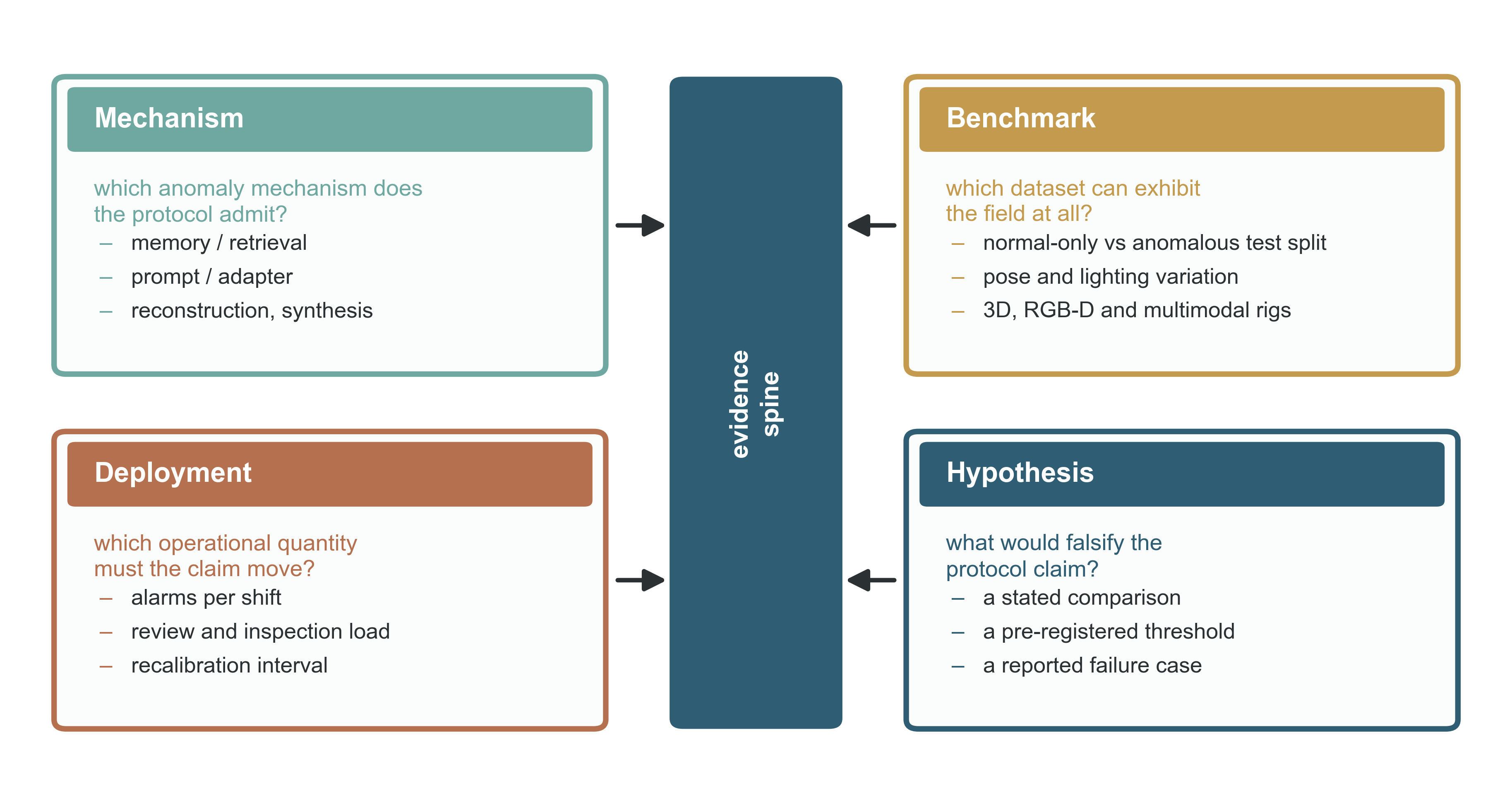}
\caption{Four questions that share one evidence spine. A protocol-driven study asks which mechanism the protocol admits, which dataset can exhibit the field, which operational quantity the claim must move, and what would falsify it}\label{fig:research-framework}
\end{figure}

Figure~\ref{fig:research-framework} consolidates the relationships among protocol premises, method
mechanisms, evaluation audits, deployment decisions, and falsifiable
hypotheses.

\FloatBarrier

\subsection{Active Multi-View Inspection and Adaptive Evidence Acquisition}

The six agendas above can be extended to active sensing, where the
system chooses which additional observation is worth acquiring. This
direction links protocol analysis to industrial sustainability because
each extra view consumes cycle time, motion, illumination, or hardware
capacity.

Active multi-view inspection provides another testable direction.
Real-IAD establishes the importance of viewpoint, occlusion, and
acquisition variation in realistic industrial data, while active
perception selects subsequent observations from current uncertainty
\citep{zPQQXKRUQ}. Instead of fusing every camera
view by default, a system could select the next viewpoint, robot pose, or
illumination condition from an anomaly region, occlusion estimate, or
confidence interval, and stop when the evidence is sufficient. This is a
research hypothesis rather than an established IAD standard. Its protocol
should disclose the initial view, additional-observation budget,
robot/illumination control, acquisition and motion latency, stopping
criterion, and safety constraints. Evaluation should report marginal
detection gain per additional view, total cycle time, repeatability of
re-localization, and fallback behavior.

\subsection{Limitations and Threats to Validity}\label{sec:limitations}

The scope of the evidence determines the scope of the claims.

\textbf{Selection and recency.} Retrieval is framework-driven over 2016--October 2026, not exhaustive. The 116-record visual inventory describes the material selected for this review; annual topic counts cannot estimate field-wide prevalence, growth rates or causal resource substitution. Earlier foundations and nonvisual calibration work remain in the argument without entering the visual inventory denominator.

\textbf{Setting extraction.} Thirty-three settings from thirty papers were selected to expose contrasting information flows. These are explanatory cases, not a representative sample. Each E/R entry has a matched source passage, but the extraction was assisted by language models and has not been independently double-annotated by human raters. Scripted matching verifies location and text, not semantic interpretation. U denotes an extraction limit, so no reporting-failure rate or paper-quality score is claimed.

\textbf{Versions and implementation.} A canonical paper may contain several settings; the setting ID, source version and page must be retained. Official code can differ from the paper and can change after publication. Any implementation-specific checkpoint or calibration claim requires a version or commit. The cases rely primarily on source papers rather than a comprehensive code audit.

\textbf{Benchmark evidence.} The experiment map contains positive source-verified links for the selected cases. Unlisted links are not negative observations and cannot establish research gaps. A successful result on RGB, logical or RGB--3D inspection does not establish performance under another sensor or task boundary.

\textbf{Validation and deployment.} No models are retrained under matched protocols, no protocol-induced effect size is estimated, and no factory performance is measured. The worked cases clarify which claims a comparison can support. The cost and review-capacity examples are arithmetic assumptions, while the constraint map specifies validation requirements. Longitudinal calibration, drift and rollback remain open empirical questions.

\textbf{Generality.} The vector is tailored to industrial visual inspection. Leakage and resource-aware comparison are general principles, but transfer of these twelve fields to another domain requires a new mapping and validation rather than a claim of demonstrated universality.

\FloatBarrier
\section{Conclusions}\label{sec:conclusion}

Industrial anomaly detection is best understood as a family of evidence-use protocols rather than as a single ladder from small models to large models. Full-shot normal-only, k-shot, zero-shot, training-free, transductive, LVLM-based, and multimodal systems differ in what they observe, inherit, update, retain, and use for calibration. Those differences define the information available to the detector before deployment and therefore delimit what a reported score can legitimately mean.

This review makes that information budget explicit through a protocol vector, a canonical literature inventory, source-linked method-setting cases, and a reporting and deployment framework. Together, these instruments provide a way to separate architectural capability from target-data coverage, source supervision, test visibility, calibration resources, and operational cost. The resulting comparisons are intended to be auditable and revisable, rather than to establish a new algorithmic ranking or a compulsory industrial standard.

The central implication is methodological: a higher AUROC or AUPRO is not, by itself, evidence of stronger industrial generalization. Future studies should report the support-set construction, threshold policy, calibration access, memory governance, false-alarm budget, latency, cross-domain robustness, and update or rollback behavior under a clearly stated protocol. Such reporting is particularly important when a method relies on large-scale pretraining, auxiliary anomalies, unlabeled target pools, or test-batch statistics.

A defensible algorithmic comparison traces performance differences to matched or controlled evidence budgets; a deployment comparison reports the trade-offs among different admissible resources and tests them under the intended operating conditions. Making those conditions explicit turns few-shot, zero-shot, and cold-start IAD from loose labels into comparable scientific and engineering problems, and provides a principled basis for deciding when a detector is ready to leave the benchmark and enter a governed production loop.

\FloatBarrier\backmatter\renewcommand{\theHtable}{appendix.\arabic{table}}\begin{appendices}

\FloatBarrier
\section{Protocol Annotation Standards and Method Matrix}\label{appendix-reproducible-annotation-standards-and-companion-resources}

\subsection{Protocol annotation guidelines}\label{a.1-protocol-annotation-guidelines}

The annotation unit is one field of one method setting. Locate the benchmark variant, source/target split and scoring path. Then code the field with its scope and a passage, table or equation. Use E for an explicit claim, R for a stated derivation and U for an unresolved value. An explicitly documented zero is distinct from U. Code candidate, support, fit, selection and calibration roles even when an image serves several of them.

\begin{longtable}{@{}p{0.12\linewidth}p{0.44\linewidth}p{0.36\linewidth}@{}}
\caption{Operational rules and one source-linked example per protocol field. Page numbers are PDF pages; the supplemental records identify the exact files.}\label{tab:annotation-rules}\\
\toprule
Field & Decision rule & Example \\
\midrule
\endfirsthead
\toprule
Field & Decision rule & Example \\
\midrule
\endhead
\bottomrule
\endlastfoot
\(N_t\) & Record eligible and inspected candidate counts, final support, and counts by role. Retain unknowns separately. & AnomalyDINO varies final support over 1, 2, 4, 8 and 16 normals (\citealp{z2SHDAWHV}, p.~6). \\
\(A_t\) & Record real target defects, supervision type and stage. Distinguish evaluation-only labels and unlabeled mixed pools. & EfficientAD uses nominal train/validation data in its default benchmark policy (\citealp{zQZ4S2S85}, p.~6). \\
\(S_s\) & Record method-specific source datasets, splits and supervision. Generic pretraining is recorded under \(P_{\mathrm{pre}}\). & AnomalyCLIP fits prompts on VisA for the MVTec AD evaluation (\citealp{zR6DYHXEF}, p.~6). \\
\(U_\theta\) & Record stage, optimized components, and whether gradients, statistical fitting or neither are used. & SubspaceAD fits PCA while freezing the backbone (\citealp{z39BSK438}, p.~3). \\
\(M_t\) & Identify the query gallery, prototype, subspace or pool, how it is made and when it is updated. & PatchCore stores a coreset of nominal patch embeddings (\citealp{zGHYX8ITJ}, p.~5). \\
\(B_t\) & Follow scores to their inputs. Distinguish fixed per-query, past-only history and joint-pool access. & MuSc matches a query with other unlabeled test images (\citealp{zI9RP3Z7D}, p.~3). \\
\(T_t\) & Record deployed or diagnostic threshold, unit, decision rule and origin. Keep an unverified alarm unresolved. & PatchCore's F1-optimal threshold is used to report diagnostic errors (\citealp{zGHYX8ITJ}, p.~6). \\
\(C_t\) & Record data and labels for normalization, fusion, selection and alarm calibration separately. State evaluation overlap. & EfficientAD uses normal-validation quantiles for map normalization (\citealp{zQZ4S2S85}, p.~6). \\
\(D_{\mathrm{op}}\) & Record operating constraints with unit, hardware, stage and scope. Separate model timing from line and operator timing. & PatchCore times benchmark inference under several memory budgets (\citealp{zGHYX8ITJ}, p.~7). \\
\(A_{\mathrm{syn}}\) & Record synthesis mechanism, conditioning, real input provenance and where synthetic outputs enter the pipeline. & DRAEM blends external textures into nominal images using sampled masks (\citealp{zSTGFXKJ7}, p.~3). \\
\(P_{\mathrm{pre}}\) & Record reused checkpoint, named corpus if stated, and verified or unresolved benchmark exposure. & AnomalyDINO uses a DINOv2 feature extractor (\citealp{z2SHDAWHV}, p.~4). \\
\(K_t\) & Record product names, rules, manuals or tolerances supplied to the method and their source. Separate generic prompts. & AnomalyVLM supplies benchmark defect names and empirical region/count rules (\citealp{cao_personalizing_2025}, p.~6). \\
\end{longtable}

The supplement includes 33 setting definitions, 396 field records, a blank annotation form and an agreement procedure. Agreement in evidence status and agreement in the coded value are assessed separately when independent annotations become available.

\FloatBarrier

\section{Source Evidence and Reproduction}\label{appendix-disclosure-audit}

\subsection{Evidence categories}
The codes E, R and U in Table~\ref{tab:annotation-rules} refer to individual field records. E requires an explicitly matching source passage; R additionally states the interpretive rule; U requires no claim about the source's reporting. No total score or protocol-family ranking is defined. A paper's multiple variants are separate settings, not a reporting penalty.

\subsection{Provenance and file relationships}
The setting table joins to the field evidence by \texttt{setting\_id} and to the supplied bibliography database by \texttt{citation\_key}. The field dictionary lists all twelve vector components, including separate \(T_t\), \(C_t\), \(A_{\mathrm{syn}}\), \(P_{\mathrm{pre}}\) and \(K_t\). An evidence record contains a value, status, source filename, PDF page, supporting excerpt, file hash and interpretation rule. The source PDF itself is not redistributed. Page numbers refer to PDF pages, which may differ from printed proceedings pagination.

The benchmark table contains positive actual-experiment records with source locations. Related-work mentions do not count. A blank cell in the graphic means that the focused extraction has no positive record for that pair. This convention avoids converting incomplete extraction into absence of scientific evidence.

\subsection{Reproduction and limits}
Run \texttt{reproduce\_evidence.py} in Online Resource~2 to validate keys, units, counts, status categories and source-locator completeness, and to reproduce the annual inventory totals. The 116 inventory records are separate from the 33 settings and 396 field slots. The latter contain 162 E, 94 R and 140 U records. These are extraction counts only. With lawfully obtained source PDFs, the additional excerpt check can match the released text to the indicated pages; hashes identify the exact local source versions used in this release.

The mapping is open to correction at the field and setting level. An independent interpretation may change an R entry without changing the quoted source. No independent human inter-rater agreement, disclosure prevalence or matched-model performance effect is implied by reproducibility of the files.

\end{appendices}

\section*{Supplementary information}

Online Resource~1 (\texttt{ESM\_1.xlsx}). Evidence workbook containing the visual reference inventory, setting definitions, field evidence, verified benchmark experiments, coding rules, screening decisions and the sample roles in the worked comparisons.

Online Resource~2 (\texttt{ESM\_2.zip}). Source-linked records, a bibliography for resolving all citation keys, figure data, coding rules and scripts for reproducing the descriptive statistics and checking field-level evidence. The archive also includes the materials for independent annotation.

\section*{Statements and Declarations}

\noindent\textbf{Funding.}
No funding was received for conducting this review or for preparing the
manuscript.

\noindent\textbf{Competing interests.}
The authors declare no financial or non-financial competing interests
related to this article.

\noindent\textbf{Ethics approval and consent to participate.}
Not applicable. This review used published literature and publicly
described benchmark information and involved no human participants or
animals.

\noindent\textbf{Consent for publication.}
Not applicable.

\noindent\textbf{Data availability.}
The derived reference inventory and source-linked setting evidence are provided as Online Resources~1 and~2.
The review generated no new experimental dataset; the public datasets and
published studies discussed in the manuscript are cited in the reference
list.

\noindent\textbf{Materials availability.}
Not applicable.

\noindent\textbf{Code availability.}
The reproduction scripts in Online Resource~2 validate the released evidence tables and regenerate descriptive counts from the supplied data. The code analyzes literature records and does not implement a new anomaly detector.

\noindent\textbf{Author contributions.}
The review methodology, literature investigation, evidence extraction and curation, protocol-framework development, formal analysis, visualization, and preparation of the original draft were primarily undertaken by Jinshan Zhang. Conceptual guidance and supervision of the research direction were provided by Weiyou Zhang and Yan Chai Hum. Methodological refinement and critical assessment of method comparisons were supported by Foo Wah Low. Evidence-consistency checks and refinement of figure and table presentation were supported by Hou Kit Mun. Literature organization and interpretation of deployment-related findings were supported by Panlong Tan. The manuscript was critically reviewed and revised by all authors, and the final version was read and approved by all authors. All authors agreed to be accountable for the work.
\bibliography{references}

\begin{thebibliography}{142}
\providecommand{\natexlab}[1]{#1}
\providecommand{\url}[1]{{#1}}
\providecommand{\urlprefix}{URL }
\providecommand{\doi}[1]{\url{https://doi.org/#1}}
\providecommand{\eprint}[2][]{\url{#2}}
 \bibcommenthead

\bibitem[{Alzarooni et~al.(2026)Alzarooni, Iqbal, Ullah~Khan, Javed, Moyo, and
  Abdulrahman}]{z8EJZ39SW}
Alzarooni A, Iqbal E, Ullah~Khan S, et~al (2026) Anomaly detection for
  industrial applications: challenges, solutions, and future directions.
  International Journal of Computer Integrated Manufacturing 39(11):1703--1728.
  \doi{10.1080/0951192X.2025.2599548}

\bibitem[{An et~al.(2024)An, Kim, Kim, Chikontwe, Jung, Jeon, and
  Park}]{an_few-shot_2024}
An S, Kim J, Kim S, et~al (2024) Few-shot anomaly detection using positive
  unlabeled learning with cycle consistency and co-occurrence features. Expert
  Syst Appl 256:124890. \doi{10.1016/j.eswa.2024.124890}

\bibitem[{Bai et~al.(2024)Bai, Dong, Ma, Yu, Chen, Ma, and
  Tian}]{bai_patchclip_2024}
Bai Y, Dong Y, Ma H, et~al (2024) {PatchCLIP}: enhencing {CLIP} with
  pair-images for zero-shot anomaly detection. In: 2024 {China} {Automation}
  {Congress} ({CAC}). IEEE, Qingdao, China, pp 4162--4167,
  \doi{10.1109/CAC63892.2024.10865319}

\bibitem[{Batzner et~al.(2024)Batzner, Heckler, and König}]{zQZ4S2S85}
Batzner K, Heckler L, König R (2024) Efficientad: Accurate visual anomaly
  detection at millisecond-level latencies. In: Proceedings of the IEEE/CVF
  Winter Conference on Applications of Computer Vision (WACV), pp 127--137,
  \doi{10.1109/wacv57701.2024.00020}

\bibitem[{Bergmann and Sattlegger(2023)}]{bergmann_anomaly_2023}
Bergmann P, Sattlegger D (2023) Anomaly detection in {3D} point clouds using
  deep geometric descriptors. In: 2023 {IEEE}/{CVF} {Winter} {Conference} on
  {Applications} of {Computer} {Vision} ({WACV}). IEEE, Waikoloa, HI, USA, pp
  2612--2622, \doi{10.1109/WACV56688.2023.00264}

\bibitem[{Bergmann et~al.(2020)Bergmann, Fauser, Sattlegger, and
  Steger}]{zTVXFF4UY}
Bergmann P, Fauser MM, Sattlegger D, et~al (2020) Uninformed students:
  Student-teacher anomaly detection with discriminative latent embeddings. In:
  Proceedings of the IEEE/CVF Conference on Computer Vision and Pattern
  Recognition (CVPR), pp 4182--4191, \doi{10.1109/cvpr42600.2020.00424}

\bibitem[{Bergmann et~al.(2021)Bergmann, Batzner, Fauser, Sattlegger, and
  Steger}]{zNQXFQUVV}
Bergmann P, Batzner K, Fauser M, et~al (2021) The mvtec anomaly detection
  dataset: A comprehensive real-world dataset for unsupervised anomaly
  detection. Int J Comput Vis 129(4):1038--1059.
  \doi{10.1007/s11263-020-01400-4}

\bibitem[{Bergmann et~al.(2022)Bergmann, Jin, Sattlegger, and
  Steger}]{zEXHXCRGX}
Bergmann P, Jin X, Sattlegger D, et~al (2022) The mvtec 3d-ad dataset for
  unsupervised 3d anomaly detection and localization. In: Proceedings of the
  17th International Joint Conference on Computer Vision, Imaging and Computer
  Graphics Theory and Applications (VISAPP), pp 202--213,
  \doi{10.5220/0010865000003124}

\bibitem[{Bi et~al.(2026)Bi, Wu, Teng, Wang, Chen, and Zeng}]{bi_mcdaas_2026}
Bi X, Wu P, Teng D, et~al (2026) Mcd-aas: domain-robust few-shot anomaly
  synthesis for aeroengine blades via mask-conditioned diffusion framework.
  IEEE Sensors Journal 26(17):26463--26476. \doi{10.1109/JSEN.2026.3715768},
  \urlprefix\url{https://ieeexplore.ieee.org/document/11627980/}

\bibitem[{Bommasani et~al.(2022)Bommasani, Hudson, Adeli et~al.}]{zYG564IW6}
Bommasani R, Hudson DA, Adeli E, et~al (2022) On the opportunities and risks of
  foundation models. Tech. rep., Stanford Center for Research on Foundation
  Models, \urlprefix\url{https://crfm.stanford.edu/report.html}, accessed 22
  August 2026

\bibitem[{Bonfiglioli et~al.(2023)Bonfiglioli, Toschi, Silvestri, Fioraio, and
  De~Gregorio}]{zPX2C2SXF}
Bonfiglioli L, Toschi M, Silvestri D, et~al (2023) The eyecandies dataset for
  unsupervised multimodal anomaly detection and localization. In: Computer
  Vision -- ACCV 2022. Springer, Lecture Notes in Computer Science, pp
  459--475, \doi{10.1007/978-3-031-26348-4_27}

\bibitem[{Božič et~al.(2021)Božič, Tabernik, and Skočaj}]{z8733L2HP}
Božič J, Tabernik D, Skočaj D (2021) Mixed supervision for surface-defect
  detection: from weakly to fully supervised learning. Comput Ind 129:103459.
  \doi{10.1016/j.compind.2021.103459}

\bibitem[{Bradley(1997)}]{z6D7289ZD}
Bradley AP (1997) The use of the area under the roc curve in the evaluation of
  machine learning algorithms. Pattern Recognit 30(7):1145--1159.
  \doi{10.1016/s0031-3203(96)00142-2}

\bibitem[{Cai et~al.(2025)Cai, Huang, Cao, Huang, Yuan, Zhang, and
  Wen}]{zBEYJ8N5K}
Cai W, Huang W, Cao Y, et~al (2025) Towards vlm-based hybrid explainable prompt
  enhancement for zero-shot industrial anomaly detection. In: Proceedings of
  the Thirty-Fourth International Joint Conference on Artificial Intelligence,
  pp 711--719, \doi{10.24963/ijcai.2025/80}

\bibitem[{Cai et~al.(2024)Cai, Liang, Luo, He, Yang, and
  Bai}]{cai_discrepancy_2024}
Cai Y, Liang D, Luo D, et~al (2024) A discrepancy aware framework for robust
  anomaly detection. IEEE Trans Ind Inform 20(3):3986--3995.
  \doi{10.1109/TII.2023.3318302}

\bibitem[{Cao et~al.(2024)Cao, Zhang, Frittoli, Cheng, Shen, and
  Boracchi}]{zVWFX8QY5}
Cao Y, Zhang J, Frittoli L, et~al (2024) Adaclip: Adapting clip with hybrid
  learnable prompts for zero-shot anomaly detection. In: European conference on
  computer vision, pp 55--72, \doi{10.1007/978-3-031-72761-0_4}

\bibitem[{Cao et~al.(2025)Cao, Xu, Cheng, Sun, Du, Gao, and
  Shen}]{cao_personalizing_2025}
Cao Y, Xu X, Cheng Y, et~al (2025) Personalizing vision-language models with
  hybrid prompts for zero-shot anomaly detection. IEEE Trans Cybern
  55(4):1917--1929. \doi{10.1109/TCYB.2025.3536165}

\bibitem[{Cawley and Talbot(2010)}]{z2S5NREA5}
Cawley GC, Talbot NLC (2010) On over-fitting in model selection and subsequent
  selection bias in performance evaluation. J Mach Learn Res 11(70):2079--2107

\bibitem[{Chen(2025)}]{zRR43Z6MU}
Chen J (2025) Mapl: Memory augmentation and pseudo-labeling for semi-supervised
  anomaly detection. In: Poster Volume III, 21st International Conference on
  Intelligent Computing, pp 3106--3122, \doi{10.65286/icic.v21i3.16092}

\bibitem[{Chen et~al.(2024{\natexlab{a}})Chen, Luo, Lv, and Zhang}]{zI3X8Y9MU}
Chen Q, Luo H, Lv C, et~al (2024{\natexlab{a}}) A unified anomaly synthesis
  strategy with gradient ascent for industrial anomaly detection and
  localization. In: European Conference on Computer Vision, pp 37--54,
  \doi{10.1007/978-3-031-72855-6_3}

\bibitem[{Chen et~al.(2024{\natexlab{b}})Chen, Yu, Qin, Song, Tu, Jiang, Liang,
  and Peng}]{chen_patch_2024}
Chen R, Yu G, Qin Z, et~al (2024{\natexlab{b}}) Patch matching for few-shot
  industrial defect detection. IEEE Trans Instrum Meas 73:1--11.
  \doi{10.1109/TIM.2024.3413170}

\bibitem[{Chen et~al.(2022)Chen, Ge, Tong, Wang, Song, Wang, and
  Luo}]{zTCYJWFKL}
Chen S, Ge C, Tong Z, et~al (2022) Adaptformer: Adapting vision transformers
  for scalable visual recognition. In: Proceedings of the Advances in Neural
  Information Processing Systems (NeurIPS), pp 16664--16675,
  \doi{10.52202/068431-1212}

\bibitem[{Chen et~al.(2026)Chen, Tao, Chen, Wang, Zhang, Chun, Li, and
  Zhou}]{chen_mpfr_2026}
Chen Y, Tao X, Chen B, et~al (2026) Mpfr: memory prompt feature reconstruction
  for continual anomaly detection and segmentation. Pattern Recognition
  175:112946. \doi{10.1016/j.patcog.2025.112946},
  \urlprefix\url{https://linkinghub.elsevier.com/retrieve/pii/S0031320325016097}

\bibitem[{Costanzino et~al.(2024)Costanzino, Ramirez, Lisanti, and
  Di~Stefano}]{zMXDVU3MX}
Costanzino A, Ramirez PZ, Lisanti G, et~al (2024) Multimodal industrial anomaly
  detection by crossmodal feature mapping. In: 2024 IEEE/CVF Conference on
  Computer Vision and Pattern Recognition (CVPR), pp 17234--17243,
  \doi{10.1109/CVPR52733.2024.01631}

\bibitem[{Dai et~al.(2024)Dai, Wu, Li, and Xue}]{dai_generating_2024}
Dai S, Wu Y, Li X, et~al (2024) Generating and reweighting dense contrastive
  patterns for unsupervised anomaly detection. Proc AAAI Conf Artif Intell
  38(2):1454--1462. \doi{10.1609/aaai.v38i2.27910}

\bibitem[{Dai et~al.(2025)Dai, Zeng, Liu, Li, Xue, and Zhou}]{zEYUNCBFE}
Dai Z, Zeng S, Liu H, et~al (2025) Seas: few-shot industrial anomaly image
  generation with separation and sharing fine-tuning. In: Proceedings of the
  IEEE/CVF International Conference on Computer Vision, pp 23135--23144,
  \doi{10.1109/iccv51701.2025.02148}

\bibitem[{Damm et~al.(2025)Damm, Laszkiewicz, Lederer, and Fischer}]{z2SHDAWHV}
Damm S, Laszkiewicz M, Lederer J, et~al (2025) Anomalydino: Boosting
  patch-based few-shot anomaly detection with dinov2. In: 2025 IEEE/CVF Winter
  Conference on Applications of Computer Vision (WACV), pp 1319--1329,
  \doi{10.1109/WACV61041.2025.00136}

\bibitem[{Davis and Goadrich(2006)}]{zQ8N3WZQT}
Davis J, Goadrich M (2006) The relationship between precision-recall and roc
  curves. In: Proceedings of the International Conference on Machine Learning
  (ICML), pp 233--240, \doi{10.1145/1143844.1143874}

\bibitem[{Defard et~al.(2021)Defard, Setkov, Loesch, and Audigier}]{zY7NAQZ2W}
Defard T, Setkov A, Loesch A, et~al (2021) Padim: a patch distribution modeling
  framework for anomaly detection and localization. In: International
  conference on pattern recognition, pp 475--489,
  \doi{10.1007/978-3-030-68799-1_35}

\bibitem[{Deng and Li(2022)}]{z4S985P3D}
Deng H, Li X (2022) Anomaly detection via reverse distillation from one-class
  embedding. In: Proceedings of the IEEE/CVF Conference on Computer Vision and
  Pattern Recognition (CVPR), pp 9727--9736, \doi{10.1109/cvpr52688.2022.00951}

\bibitem[{Fan et~al.(2025)Fan, Fan, Hu, Ding, Di, Yi, Pagnucco, and
  Song}]{fan_manta_2025}
Fan L, Fan D, Hu Z, et~al (2025) {MANTA}: a large-scale multi-view and
  visual-text anomaly detection dataset for tiny objects. In: Proceedings of
  the IEEE/CVF Conference on Computer Vision and Pattern Recognition. IEEE,
  Nashville, TN, USA, pp 25518--25527, \doi{10.1109/CVPR52734.2025.02376}

\bibitem[{Fang et~al.(2023)Fang, Wang, Li, Liu, Hu, and Xiao}]{zWQGGI7UZ}
Fang Z, Wang X, Li H, et~al (2023) Fastrecon: few-shot industrial anomaly
  detection via fast feature reconstruction. In: 2023 IEEE/CVF International
  Conference on Computer Vision (ICCV), pp 17435--17444,
  \doi{10.1109/ICCV51070.2023.01603}

\bibitem[{Fawcett(2006)}]{zAIVRZ2W4}
Fawcett T (2006) An introduction to roc analysis. Pattern Recognit Lett
  27(8):861--874. \doi{10.1016/j.patrec.2005.10.010}

\bibitem[{Ferrari et~al.(2026)Ferrari, Zanarini, Fraccaroli, Bizzarri, and
  Lamma}]{ferrari_bfs_2026}
Ferrari N, Zanarini N, Fraccaroli M, et~al (2026) Integration of deep
  generative anomaly detection algorithm in high-speed industrial line. arXiv
  preprint arXiv:260307577 \doi{10.48550/arXiv.2603.07577}

\bibitem[{Gong and Lin(2026)}]{gong_fixedfpr_2026}
Gong CS, Lin CY (2026) Deployment-oriented causal decision stabilization for
  fixed-fpr constrained streaming industrial acoustic anomaly detection in
  iiot. IEEE Internet of Things Journal 13(17):41237--41253.
  \doi{10.1109/JIOT.2026.3711873},
  \urlprefix\url{https://ieeexplore.ieee.org/document/11602035/}

\bibitem[{Gu et~al.(2024{\natexlab{a}})Gu, Zhu, Zhu, Chen, Tang, and
  Wang}]{z4YIUYMM5}
Gu Z, Zhu B, Zhu G, et~al (2024{\natexlab{a}}) Anomalygpt: Detecting industrial
  anomalies using large vision-language models. In: Proceedings of the AAAI
  Conference on Artificial Intelligence, pp 1932--1940,
  \doi{10.1609/aaai.v38i3.27963}

\bibitem[{Gu et~al.(2024{\natexlab{b}})Gu, Zhu, Zhu, Chen, Li, Tang, and
  Wang}]{zERVY6FE8}
Gu Z, Zhu B, Zhu G, et~al (2024{\natexlab{b}}) Filo: zero-shot anomaly
  detection by fine-grained description and high-quality localization. In:
  Proceedings of the 32nd ACM International Conference on Multimedia, pp
  2041--2049, \doi{10.1145/3664647.3680685}

\bibitem[{Gu et~al.(2025)Gu, Zhu, Zhu, Chen, Tang, and Wang}]{z53MG9RT6}
Gu Z, Zhu B, Zhu G, et~al (2025) Univad: a training-free unified model for
  few-shot visual anomaly detection. In: 2025 IEEE/CVF Conference on Computer
  Vision and Pattern Recognition (CVPR), pp 15194--15203,
  \doi{10.1109/CVPR52734.2025.01415}

\bibitem[{Gudovskiy et~al.(2022)Gudovskiy, Ishizaka, and Kozuka}]{zJA3KJ5VK}
Gudovskiy D, Ishizaka S, Kozuka K (2022) Cflow-ad: Real-time unsupervised
  anomaly detection with localization via conditional normalizing flows. In:
  Proceedings of the IEEE/CVF winter conference on applications of computer
  vision, pp 1819--1828, \doi{10.1109/wacv51458.2022.00188}

\bibitem[{Guo et~al.(2026)Guo, Li, Yu, Liang, and Wang}]{z2J9XY83F}
Guo B, Li H, Yu R, et~al (2026) Iec3d-ad: A 3d dataset of industrial equipment
  components for unsupervised point cloud anomaly detection. IEEE Trans
  Circuits Syst Video Technol pp 1--1. \doi{10.1109/TCSVT.2026.3723149}, early
  access

\bibitem[{Guo et~al.(2017)Guo, Pleiss, Sun, and
  Weinberger}]{guo_calibration_2017}
Guo C, Pleiss G, Sun Y, et~al (2017) On calibration of modern neural networks.
  In: Proceedings of the 34th International Conference on Machine Learning, pp
  1321--1330

\bibitem[{Guo et~al.(2025)Guo, Lu, Zhang, Chen, Li, and Liao}]{z874S5BY4}
Guo J, Lu S, Zhang W, et~al (2025) Dinomaly: the less is more philosophy in
  multi-class unsupervised anomaly detection. In: Proceedings of the Computer
  Vision and Pattern Recognition Conference, pp 20405--20415,
  \doi{10.1109/cvpr52734.2025.01900}

\bibitem[{Heckler-Kram et~al.(2026{\natexlab{a}})Heckler-Kram, Henning, Vaidya,
  Neudeck, Scheler, Milan, Akcay, Ramos, and Höfer}]{hecklerkram_vand_2026}
Heckler-Kram L, Henning D, Vaidya A, et~al (2026{\natexlab{a}}) Detecting
  defects that matter: an application-driven benchmark for anomaly detection in
  manufacturing and retail logistics (vand 4.0 challenge). arXiv.org,
  \doi{10.48550/arXiv.2610.04392},
  \urlprefix\url{http://arxiv.org/abs/2610.04392}

\bibitem[{Heckler-Kram et~al.(2026{\natexlab{b}})Heckler-Kram, Neudeck,
  Scheler, König, and Steger}]{zVMGTFLA9}
Heckler-Kram L, Neudeck JH, Scheler U, et~al (2026{\natexlab{b}}) The mvtec ad
  2 dataset: Advanced scenarios for unsupervised anomaly detection. Int J
  Comput Vis 134(4):175. \doi{10.1007/s11263-026-02743-0}

\bibitem[{Heddoub et~al.(2026)Heddoub, Diallo, Homri, Dantan, and
  Siadat}]{heddoub_conformal_2026}
Heddoub A, Diallo AR, Homri L, et~al (2026) Conformal prediction for
  multivariate quality assurance - application on coordinate measuring
  machines. Procedia CIRP 145:91--96. \doi{10.1016/j.procir.2026.03.151},
  \urlprefix\url{https://linkinghub.elsevier.com/retrieve/pii/S2212827126007353}

\bibitem[{Horwitz and Hoshen(2023)}]{horwitz_back_2023}
Horwitz E, Hoshen Y (2023) Back to the feature: classical {3D} features are
  (almost) all you need for {3D} anomaly detection. In: 2023 {IEEE}/{CVF}
  {Conference} on {Computer} {Vision} and {Pattern} {Recognition} {Workshops}
  ({CVPRW}). IEEE, Vancouver, BC, Canada, pp 2968--2977,
  \doi{10.1109/CVPRW59228.2023.00298}

\bibitem[{Hu et~al.(2022)Hu, Shen, Wallis, Allen-Zhu, Li, Wang, Wang, and
  Chen}]{zIGWXIWFC}
Hu EJ, Shen Y, Wallis P, et~al (2022) Lora: Low-rank adaptation of large
  language models. In: International Conference on Learning Representations
  (ICLR), \urlprefix\url{https://openreview.net/forum?id=nZeVKeeFYf9}

\bibitem[{Hu et~al.(2024)Hu, Zhang, Yi, Du, Chen, Liu, Wang, and
  Wang}]{zW4TNEFZV}
Hu T, Zhang J, Yi R, et~al (2024) Anomalydiffusion: few-shot anomaly image
  generation with diffusion model. In: Proceedings of the AAAI conference on
  artificial intelligence, pp 8526--8534, \doi{10.1609/aaai.v38i8.28696}

\bibitem[{Huang et~al.(2022)Huang, Guan, Jiang, Zhang, Spratling, and
  Wang}]{z5ZMKP8IX}
Huang C, Guan H, Jiang A, et~al (2022) Registration based few-shot anomaly
  detection. In: European conference on computer vision, pp 303--319,
  \doi{10.1007/978-3-031-20053-3_18}

\bibitem[{Huang et~al.(2024)Huang, Kang, and Wu}]{huang_prototype-based_2023}
Huang C, Kang Z, Wu H (2024) A prototype-based neural network for image anomaly
  detection and localization. Neural Process Lett 56(3):169.
  \doi{10.1007/s11063-024-11466-7}

\bibitem[{Huang et~al.(2025)Huang, Li, Liu, Xue, Wang, and
  Zhou}]{huang_anomalyncd_2025}
Huang Z, Li X, Liu H, et~al (2025) {AnomalyNCD}: towards novel anomaly class
  discovery in industrial scenarios. In: 2025 IEEE/CVF Conference on Computer
  Vision and Pattern Recognition (CVPR). IEEE, Nashville, TN, USA, pp
  4755--4765, \doi{10.1109/CVPR52734.2025.00448}

\bibitem[{Höfer et~al.(2025)Höfer, Henning, Amiranashvili, Morrison, Tzes,
  Posner, Matvienko, Rennola, and Milan}]{zKAPUTT2025}
Höfer S, Henning DF, Amiranashvili A, et~al (2025) Kaputt: A large-scale
  dataset for visual defect detection. In: Proceedings of the IEEE/CVF
  International Conference on Computer Vision (ICCV), pp 24224--24233,
  \doi{10.1109/ICCV51701.2025.02245}

\bibitem[{Jeong et~al.(2023)Jeong, Zou, Kim, Zhang, Ravichandran, and
  Dabeer}]{zRQQA3FW2}
Jeong J, Zou Y, Kim T, et~al (2023) Winclip: Zero-/few-shot anomaly
  classification and segmentation. In: Proceedings of the IEEE/CVF Conference
  on Computer Vision and Pattern Recognition (CVPR), pp 19606--19616,
  \doi{10.1109/cvpr52729.2023.01878}

\bibitem[{Jezek et~al.(2021)Jezek, Jonak, Burget, Dvorak, and
  Skotak}]{zMPDD2021}
Jezek S, Jonak M, Burget R, et~al (2021) Deep learning-based defect detection
  of metal parts: evaluating current methods in complex conditions. In: 2021
  13th International Congress on Ultra Modern Telecommunications and Control
  Systems and Workshops (ICUMT), pp 66--71,
  \doi{10.1109/ICUMT54235.2021.9631567}

\bibitem[{Jia et~al.(2022)Jia, Tang, Chen, Cardie, Belongie, Hariharan, and
  Lim}]{zQ9SVVLW4}
Jia M, Tang L, Chen BC, et~al (2022) Visual prompt tuning. In: Proceedings of
  the European Conference on Computer Vision (ECCV), pp 709--727,
  \doi{10.1007/978-3-031-19827-4_41}

\bibitem[{Jiang et~al.(2025)Jiang, Li, Deng, Liu, Gao, Zhou, Li, Wang, and
  Zheng}]{zDZZ4PVL9}
Jiang X, Li J, Deng H, et~al (2025) Mmad: a comprehensive benchmark for
  multimodal large language models in industrial anomaly detection. In: The
  Thirteenth International Conference on Learning Representations (ICLR),
  published as a conference paper at ICLR 2025

\bibitem[{Jin et~al.(2025)Jin, Peng, He, Hu, Wu, Chen, Wang, Zhu, Chi, Liu, and
  Wang}]{zNW9WZZGG}
Jin Y, Peng J, He Q, et~al (2025) Dual-interrelated diffusion model for
  few-shot anomaly image generation. In: 2025 IEEE/CVF Conference on Computer
  Vision and Pattern Recognition (CVPR), pp 30420--30429,
  \doi{10.1109/CVPR52734.2025.02832}

\bibitem[{Johnson et~al.(2021)Johnson, Douze, and Jégou}]{zUWK8V4YB}
Johnson J, Douze M, Jégou H (2021) Billion-scale similarity search with gpus.
  IEEE Transactions on Big Data 7(3):535--547.
  \doi{10.1109/TBDATA.2019.2921572}

\bibitem[{Kapoor and Narayanan(2023)}]{kapoor_leakage_2023}
Kapoor S, Narayanan A (2023) Leakage and the reproducibility crisis in
  machine-learning-based science. Patterns 4(9):100804.
  \doi{10.1016/j.patter.2023.100804}

\bibitem[{Khan and Krawczyk(2026)}]{zKCYKMXMD}
Khan AM, Krawczyk B (2026) Adversarially robust few-shot anomaly detection with
  vision foundation models. In: Proceedings of the British Machine Vision
  Conference (BMVC). British Machine Vision Association, \doi{10.5244/C.40.181}

\bibitem[{Khan et~al.(2026)Khan, Capogrosso, Aqeel, Setti, Magno, and
  Cristani}]{z448MFXZ4}
Khan U, Capogrosso L, Aqeel M, et~al (2026) Lizad: A lightweight zero-shot
  anomaly detection framework for industrial manufacturing. In: IEEE
  International Conference on Omni-Layer Intelligent Systems (COINS). IEEE, pp
  1--6, \doi{10.1109/COINS69995.2026.11715591}

\bibitem[{Kimura and Yanagihara(2018)}]{kimura_anomaly_2018}
Kimura M, Yanagihara T (2018) Anomaly detection using {GANs} for visual
  inspection in noisy training data. In: Asian conference on computer vision.
  Springer, pp 373--385, \doi{10.1007/978-3-030-21074-8_31}

\bibitem[{Kirillov et~al.(2023)Kirillov, Mintun, Ravi, Mao, Rolland, Gustafson,
  Xiao, Whitehead, Berg, Lo, Doll'ar, and Girshick}]{zMS7VVL82}
Kirillov A, Mintun E, Ravi N, et~al (2023) Segment anything. In: Proceedings of
  the IEEE/CVF International Conference on Computer Vision (ICCV), pp
  3992--4003, \doi{10.1109/ICCV51070.2023.00371}

\bibitem[{Kurrey et~al.(2025)Kurrey, Pujari, and Gupta}]{kurrey_rolling_2025}
Kurrey V, Pujari S, Gupta GR (2025) Process integrated computer vision for
  real-time failure prediction in steel rolling mill. arXiv preprint
  arXiv:251026684 \doi{10.48550/arXiv.2510.26684}

\bibitem[{Le-Gia and Ahn(2025)}]{zVL7DFPNA}
Le-Gia T, Ahn J (2025) On the problem of consistent anomalies in zero-shot
  industrial anomaly detection. Transactions on Machine Learning Research
  \urlprefix\url{https://openreview.net/forum?id=o2RMb5QZ34}

\bibitem[{Lendering et~al.(2026)Lendering, Akdag, and Bondarau}]{z39BSK438}
Lendering C, Akdag E, Bondarau E (2026) Subspacead: Training-free few-shot
  anomaly detection via subspace modeling. In: Proceedings of the IEEE/CVF
  Conference on Computer Vision and Pattern Recognition, pp 28557--28566

\bibitem[{Lewis et~al.(2020)Lewis, Perez, Piktus, Petroni, Karpukhin, Goyal,
  Kuttler, Lewis, Yih, Rocktaschel, Riedel, and Kiela}]{zX37R6LGQ}
Lewis P, Perez E, Piktus A, et~al (2020) Retrieval-augmented generation for
  knowledge-intensive nlp tasks. In: Advances in Neural Information Processing
  Systems, pp 9459--9474

\bibitem[{Li et~al.(2021)Li, Sohn, Yoon, and Pfister}]{zNNDWH37V}
Li CL, Sohn K, Yoon J, et~al (2021) Cutpaste: Self-supervised learning for
  anomaly detection and localization. In: Proceedings of the IEEE/CVF
  Conference on Computer Vision and Pattern Recognition (CVPR), pp 9659--9669,
  \doi{10.1109/cvpr46437.2021.00954}

\bibitem[{Li et~al.(2026{\natexlab{a}})Li, Zhou, Hu, Jiang, and
  Gao}]{li_vlanodiff_2026}
Li M, Zhou S, Hu W, et~al (2026{\natexlab{a}}) Vl-anodiff: vision-language
  guided diffusion for few-shot industrial anomaly synthesis. In: ICASSP 2026 -
  2026 IEEE International Conference on Acoustics, Speech and Signal Processing
  (ICASSP). IEEE, Barcelona, Spain, pp 11232--11236,
  \doi{10.1109/ICASSP55912.2026.11461878},
  \urlprefix\url{https://ieeexplore.ieee.org/document/11461878/}

\bibitem[{Li et~al.(2026{\natexlab{b}})Li, Li, Wang, Zheng, and Lu}]{zLGPM5L7C}
Li S, Li Z, Wang W, et~al (2026{\natexlab{b}}) Dnpr: zero-shot industrial
  anomaly detection via dynamic normal prototype refinement. Expert Syst Appl
  312:131331. \doi{10.1016/j.eswa.2026.131331}

\bibitem[{Li et~al.(2024{\natexlab{a}})Li, Xu, Gu, Zheng, Gaol, and
  Wu}]{li_towards_2024}
Li W, Xu X, Gu Y, et~al (2024{\natexlab{a}}) Towards scalable {3D} anomaly
  detection and localization: a benchmark via {3D} anomaly synthesis and a
  self-supervised learning network. In: 2024 {IEEE}/{CVF} {Conference} on
  {Computer} {Vision} and {Pattern} {Recognition} ({CVPR}). IEEE, Seattle, WA,
  USA, pp 22207--22216, \doi{10.1109/CVPR52733.2024.02096}

\bibitem[{Li et~al.(2025{\natexlab{a}})Li, Zheng, Xu, Gan, Lu, Li, Ni, Tian,
  Huang, Gao, and Wu}]{li_mulsen_2025}
Li W, Zheng B, Xu X, et~al (2025{\natexlab{a}}) Multi-sensor object anomaly
  detection: unifying appearance, geometry, and internal properties. In:
  Proceedings of the IEEE/CVF Conference on Computer Vision and Pattern
  Recognition, pp 9984--9993, \doi{10.1109/CVPR52734.2025.00933}

\bibitem[{Li et~al.(2024{\natexlab{b}})Li, Huang, Xue, and Zhou}]{zI9RP3Z7D}
Li X, Huang Z, Xue F, et~al (2024{\natexlab{b}}) Musc: Zero-shot industrial
  anomaly classification and segmentation with mutual scoring of the unlabeled
  images. In: The Twelfth International Conference on Learning Representations

\bibitem[{Li et~al.(2024{\natexlab{c}})Li, Zhang, Tan, Chen, Qu, Xie, and
  Ma}]{z7GUHELTS}
Li X, Zhang Z, Tan X, et~al (2024{\natexlab{c}}) Promptad: Learning prompts
  with only normal samples for few-shot anomaly detection. In: Proceedings of
  the IEEE/CVF Conference on Computer Vision and Pattern Recognition, pp
  16848--16858, \doi{10.1109/cvpr52733.2024.01594}

\bibitem[{Li et~al.(2024{\natexlab{d}})Li, Zhang, Tan, Chen, Qu, Xie, and
  Ma}]{promptad_official_code_2024}
Li X, Zhang Z, Tan X, et~al (2024{\natexlab{d}}) {PromptAD}: Official
  implementation. \urlprefix\url{https://github.com/FuNz-0/PromptAD}, accessed
  27 July 2026

\bibitem[{Li et~al.(2026{\natexlab{c}})Li, Xue, and Zhou}]{zJMS2NK76}
Li X, Xue F, Zhou Y (2026{\natexlab{c}}) Musc-v2: zero-shot multimodal
  industrial anomaly classification and segmentation with mutual scoring of
  unlabeled samples. IEEE Trans Pattern Anal Mach Intell 48(9):10713--10727.
  \doi{10.1109/TPAMI.2026.3688174}

\bibitem[{Li(2026)}]{li_protoxmodal_2026}
Li Y (2026) Protoxmodal: few-shot anomaly detection via gated prototype-level
  cross-modal knowledge transfer. In: 2026 6th International Symposium on
  Computer Technology and Information Science (ISCTIS). IEEE, Xi'an, China, pp
  217--222, \doi{10.1109/ISCTIS70043.2026.11572331},
  \urlprefix\url{https://ieeexplore.ieee.org/document/11572331/}

\bibitem[{Li et~al.(2025{\natexlab{b}})Li, Yuan, Wang, Li, Liu, Xu, Shi, and
  Zuo}]{zYX4E2VWZ}
Li Y, Yuan S, Wang H, et~al (2025{\natexlab{b}}) {Triad}: Empowering
  {LMM}-based anomaly detection with expert-guided region-of-interest tokenizer
  and manufacturing process. In: 2025 IEEE/CVF International Conference on
  Computer Vision (ICCV). IEEE, pp 21917--21926,
  \doi{10.1109/ICCV51701.2025.02035}

\bibitem[{Li et~al.(2024{\natexlab{e}})Li, Ge, Wang, and Meng}]{li_3d_2024}
Li Z, Ge Y, Wang X, et~al (2024{\natexlab{e}}) {3D} industrial anomaly
  detection via dual reconstruction network. Appl Intell 54(20):9956--9970.
  \doi{10.1007/s10489-024-05700-x}

\bibitem[{Li et~al.(2025{\natexlab{c}})Li, Yan, Wang, Ge, and Meng}]{zBII9PYJ2}
Li Z, Yan Y, Wang X, et~al (2025{\natexlab{c}}) A survey of deep learning for
  industrial visual anomaly detection. Artif Intell Rev 58(9):279.
  \doi{10.1007/s10462-025-11287-7}

\bibitem[{Liu et~al.(2021)Liu, Song, Feng, Yan, Tu, and
  Zhu}]{liu_semi-supervised_2021}
Liu J, Song K, Feng M, et~al (2021) Semi-supervised anomaly detection with dual
  prototypes autoencoder for industrial surface inspection. Opt Lasers Eng
  136:106324. \doi{10.1016/j.optlaseng.2020.106324}

\bibitem[{Liu et~al.(2023{\natexlab{a}})Liu, Xie, Chen, Li, Wang, Liu, Wang,
  and Zheng}]{zBLMEFI8L}
Liu J, Xie G, Chen R, et~al (2023{\natexlab{a}}) Real3d-ad: a dataset of point
  cloud anomaly detection. In: Advances in Neural Information Processing
  Systems, pp 30402--30415, \doi{10.52202/075280-1324}

\bibitem[{Liu et~al.(2024)Liu, Xie, Wang, Li, Wang, Zheng, and Jin}]{zJ2RZM9HY}
Liu J, Xie G, Wang J, et~al (2024) Deep industrial image anomaly detection: A
  survey. Mach Intell Res 21(1):104--135. \doi{10.1007/s11633-023-1459-z}

\bibitem[{Liu et~al.(2026{\natexlab{a}})Liu, Koch, Kaiser, and
  Stamer}]{liu_mllmqa_2026}
Liu S, Koch D, Kaiser JP, et~al (2026{\natexlab{a}}) Automating industrial
  quality assurance: a zero-shot mllm framework for defect detection and 3r.
  Procedia CIRP 139:313--318. \doi{10.1016/j.procir.2025.09.037},
  \urlprefix\url{https://linkinghub.elsevier.com/retrieve/pii/S2212827125010054}

\bibitem[{Liu et~al.(2026{\natexlab{b}})Liu, Wang, Leng, and Zhang}]{zMH6CAB6W}
Liu X, Wang J, Leng B, et~al (2026{\natexlab{b}}) Tuned reverse distillation:
  Enhancing multimodal industrial anomaly detection with crossmodal tuners.
  IEEE Transactions on Multimedia pp 1--11. \doi{10.1109/TMM.2026.3729129},
  \urlprefix\url{https://ieeexplore.ieee.org/document/11673066/}

\bibitem[{Liu et~al.(2023{\natexlab{b}})Liu, Gao, Wen, and
  Luo}]{liu_unsupervised_2023}
Liu Y, Gao X, Wen JZ, et~al (2023{\natexlab{b}}) Unsupervised image anomaly
  detection and localization in industry based on self-updated memory and
  center clustering. IEEE Trans Instrum Meas 72:1--10.
  \doi{10.1109/TIM.2023.3271754}

\bibitem[{Liu et~al.(2023{\natexlab{c}})Liu, Zhou, Xu, and Wang}]{zCSLY7GA8}
Liu Z, Zhou Y, Xu Y, et~al (2023{\natexlab{c}}) Simplenet: A simple network for
  image anomaly detection and localization. In: 2023 IEEE/CVF Conference on
  Computer Vision and Pattern Recognition (CVPR), pp 20402--20411,
  \doi{10.1109/CVPR52729.2023.01954}

\bibitem[{Ma et~al.(2025)Ma, Zhang, Yao, Tang, Wu, Li, Yan, Jiang, and
  Zhou}]{zIFKIQSF2}
Ma W, Zhang X, Yao Q, et~al (2025) Aa-clip: enhancing zero-shot anomaly
  detection via anomaly-aware clip. In: 2025 IEEE/CVF Conference on Computer
  Vision and Pattern Recognition (CVPR), pp 4744--4754,
  \doi{10.1109/CVPR52734.2025.00447}

\bibitem[{Ma et~al.(2026)Ma, Liu, Jiang, Zhou, Bian, Wang, and
  Wang}]{ma_zuma_2026}
Ma Y, Liu M, Jiang S, et~al (2026) Zuma: training-free zero-shot unified
  multimodal anomaly detection. IEEE Transactions on Pattern Analysis and
  Machine Intelligence 48(6):6601--6614. \doi{10.1109/TPAMI.2026.3658856},
  \urlprefix\url{https://ieeexplore.ieee.org/document/11367454/}

\bibitem[{Mao et~al.(2025{\natexlab{a}})Mao, Wei, Lian, Wang, and
  Zheng}]{z4369HM2Z}
Mao K, Wei P, Lian Y, et~al (2025{\natexlab{a}}) Beyond single-modal boundary:
  cross-modal anomaly detection through visual prototype and harmonization. In:
  2025 IEEE/CVF Conference on Computer Vision and Pattern Recognition (CVPR),
  pp 9964--9973, \doi{10.1109/CVPR52734.2025.00931}

\bibitem[{Mao et~al.(2025{\natexlab{b}})Mao, Chen, Liu, Dong, and
  Song}]{zEZG26X3Z}
Mao Y, Chen Z, Liu Y, et~al (2025{\natexlab{b}}) A survey on industrial image
  anomaly detection: methods, benchmarks and rethinks. Measurement 256:118377.
  \doi{10.1016/j.measurement.2025.118377}

\bibitem[{Mishra et~al.(2021)Mishra, Verk, Fornasier, Piciarelli, and
  Foresti}]{zU78F5UL7}
Mishra P, Verk R, Fornasier D, et~al (2021) Vt-adl: a vision transformer
  network for image anomaly detection and localization. In: 2021 IEEE 30th
  International Symposium on Industrial Electronics (ISIE), pp 01--06,
  \doi{10.1109/ISIE45552.2021.9576231}

\bibitem[{Oquab et~al.(2024)Oquab, Darcet, Moutakanni, Vo, Szafraniec,
  Khalidov, Fernandez, Haziza, Massa, El-Nouby, Assran, Ballas, Galuba, Howes,
  Huang, Li, Misra, Rabbat, Sharma, Synnaeve, Xu, J'egou, Mairal, Labatut,
  Joulin, and Bojanowski}]{z3PV649Z3}
Oquab M, Darcet T, Moutakanni T, et~al (2024) Dinov2: Learning robust visual
  features without supervision. Trans Mach Learn Res
  \urlprefix\url{https://openreview.net/forum?id=a68SUt6zFt}

\bibitem[{Pang et~al.(2022)Pang, Shen, Cao, and van~den Hengel}]{zUVC32UTQ}
Pang G, Shen C, Cao L, et~al (2022) Deep learning for anomaly detection: A
  review. ACM Computing Surveys 54(2):1--38. \doi{10.1145/3439950}

\bibitem[{Parisi et~al.(2019)Parisi, Kemker, Part, Kanan, and
  Wermter}]{z777ZB7S4}
Parisi GI, Kemker R, Part JL, et~al (2019) Continual lifelong learning with
  neural networks: A review. Neural Netw 113:54--71.
  \doi{10.1016/j.neunet.2019.01.012}

\bibitem[{Park et~al.(2025)Park, Kang, Kim, Kim, and Yi}]{park_feature_2025}
Park Y, Kang S, Kim MJ, et~al (2025) Feature attenuation of defective
  representation can resolve incomplete masking on anomaly detection. In: 2025
  IEEE/CVF Conference on Computer Vision and Pattern Recognition Workshops
  (CVPRW). IEEE, Nashville, TN, USA, pp 3922--3932,
  \doi{10.1109/CVPRW67362.2025.00377}

\bibitem[{Peng et~al.(2024)Peng, Zheng, Zhao, and Zheng}]{peng_industrial_2024}
Peng T, Zheng Y, Zhao L, et~al (2024) Industrial product surface anomaly
  detection with realistic synthetic anomalies based on defect map prediction.
  Sensors 24(1):264. \doi{10.3390/s24010264}

\bibitem[{Qian et~al.(2026{\natexlab{a}})Qian, Zhu, Chen, Tang, and
  Wang}]{zFKKUSWRY}
Qian L, Zhu B, Chen Y, et~al (2026{\natexlab{a}}) Mathphys-guided
  coarse-to-fine anomaly synthesis with sqe-driven bi-level optimization for
  anomaly detection. In: ICASSP 2026 - 2026 IEEE International Conference on
  Acoustics, Speech and Signal Processing (ICASSP), pp 8547--8551,
  \doi{10.1109/ICASSP55912.2026.11462078}

\bibitem[{Qian et~al.(2026{\natexlab{b}})Qian, Zhu, Chen, Tang, and
  Wang}]{zXG6FMHKX}
Qian L, Zhu B, Chen Y, et~al (2026{\natexlab{b}}) Quality-aware
  language-conditioned local auto-regressive anomaly synthesis and detection.
  Proc AAAI Conf Artif Intell 40(18):15626--15634.
  \doi{10.1609/aaai.v40i18.38592}

\bibitem[{Qu et~al.(2024)Qu, Tao, Prasad, Shen, Zhang, Gong, and
  Ding}]{zSRR6LIVK}
Qu Z, Tao X, Prasad M, et~al (2024) Vcp-clip: a visual context prompting model
  for zero-shot anomaly segmentation. In: European Conference on Computer
  Vision, pp 301--317, \doi{10.1007/978-3-031-72890-7_18}

\bibitem[{Qu et~al.(2025)Qu, Tao, Gong, Qu, Zhang, Wang, Shen, Zhang, Prasad,
  and Ding}]{z827PT2GF}
Qu Z, Tao X, Gong X, et~al (2025) Dictas: a framework for class-generalizable
  few-shot anomaly segmentation via dictionary lookup. In: 2025 IEEE/CVF
  International Conference on Computer Vision (ICCV), pp 20519--20528,
  \doi{10.1109/ICCV51701.2025.01908}

\bibitem[{Radford et~al.(2021)Radford, Kim, Hallacy, Ramesh, Goh, Agarwal,
  Sastry, Askell et~al.}]{z38TUL7DG}
Radford A, Kim JW, Hallacy C, et~al (2021) Learning transferable visual models
  from natural language supervision. In: Proceedings of the International
  Conference on Machine Learning (ICML), pp 8748--8763

\bibitem[{Rolih et~al.(2024)Rolih, Fučka, and
  Skočaj}]{rolih_supersimplenet_2024}
Rolih B, Fučka M, Skočaj D (2024) Supersimplenet: unifying unsupervised and
  supervised learning for fast and reliable surface defect detection. In:
  International {Conference} on {Pattern} {Recognition}. Springer, pp 47--65,
  \doi{10.1007/978-3-031-78192-6_4}

\bibitem[{Roth et~al.(2022)Roth, Pemula, Zepeda, Scholkopf, Brox, and
  Gehler}]{zGHYX8ITJ}
Roth K, Pemula L, Zepeda J, et~al (2022) Towards total recall in industrial
  anomaly detection. In: 2022 IEEE/CVF Conference on Computer Vision and
  Pattern Recognition (CVPR), pp 14298--14308,
  \doi{10.1109/CVPR52688.2022.01392}

\bibitem[{Ruff et~al.(2021)Ruff, Kauffmann, Vandermeulen, Montavon, Samek,
  Kloft, Dietterich, and Müller}]{z4XGIF7MH}
Ruff L, Kauffmann JR, Vandermeulen RA, et~al (2021) A unifying review of deep
  and shallow anomaly detection. Proceedings of the IEEE 109(5):756--795.
  \doi{10.1109/jproc.2021.3052449}

\bibitem[{Schiele et~al.(2024)Schiele, Kern, DeSilva, and
  Klauck}]{schiele_low-shot_2024}
Schiele T, Kern D, DeSilva A, et~al (2024) Low-shot visual anomaly detection
  with multimodal large language models. Procedia Comput Sci 246:2587--2596.
  \doi{10.1016/j.procs.2024.09.439}

\bibitem[{Sculley et~al.(2015)Sculley, Holt, Golovin, Davydov, Phillips, Ebner,
  Chaudhary, Young, Crespo, and Dennison}]{sculley_hidden_2015}
Sculley D, Holt G, Golovin D, et~al (2015) Hidden technical debt in machine
  learning systems. In: Advances in Neural Information Processing Systems, pp
  2503--2511

\bibitem[{Sener and Savarese(2018)}]{zYQHF4NXT}
Sener O, Savarese S (2018) Active learning for convolutional neural networks: A
  core-set approach. In: Proceedings of the International Conference on
  Learning Representations (ICLR)

\bibitem[{Shao et~al.(2026)Shao, Wang, Li, Chen, and Liu}]{z3N6FURKM}
Shao Y, Wang L, Li C, et~al (2026) Promptmoe: generalizable zero-shot anomaly
  detection via visually-guided prompt mixtures. Proc AAAI Conf Artif Intell
  40(11):8878--8886. \doi{10.1609/aaai.v40i11.37842}

\bibitem[{Stropeni et~al.(2026)Stropeni, Genilotti, Borsatti, Barusco, Pezze,
  and Susto}]{stropeni_edgevad_2026}
Stropeni A, Genilotti F, Borsatti F, et~al (2026) Efficient visual anomaly
  detection at the edge: enabling real-time industrial inspection on
  resource-constrained devices. In: 2026 12th International Conference on
  Control, Decision and Information Technologies (CoDIT). IEEE, Bari, Italy, pp
  849--854, \doi{10.1109/CoDIT70676.2026.11630815},
  \urlprefix\url{https://ieeexplore.ieee.org/document/11630815/}

\bibitem[{Tabernik et~al.(2020)Tabernik, Šela, Skvarč, and
  Skočaj}]{z2ZTQTGDV}
Tabernik D, Šela S, Skvarč J, et~al (2020) Segmentation-based deep-learning
  approach for surface-defect detection. J Intell Manuf 31(3):759--776.
  \doi{10.1007/s10845-019-01476-x}

\bibitem[{Tran and Le(2027)}]{tran_robotics_2026}
Tran TH, Le XB (2027) Industrial visual anomaly detection in robotics: methods,
  datasets, and deployable system architectures. In: Fujita H, Selamat A,
  Ghazali M, et~al (eds) Advances and Trends in Artificial Intelligence. Theory
  and Applications (IEA/AIE 2026), Lecture Notes in Computer Science, vol
  16616. Springer, Singapore, p 105--119, \doi{10.1007/978-981-92-2888-1_9}

\bibitem[{Tsai et~al.(2022)Tsai, Wu, and Lai}]{tsai_multi-scale_2022}
Tsai CC, Wu TH, Lai SH (2022) Multi-scale patch-based representation learning
  for image anomaly detection and segmentation. In: 2022 IEEE/CVF Winter
  Conference on Applications of Computer Vision (WACV). IEEE, Waikoloa, HI,
  USA, pp 3065--3073, \doi{10.1109/WACV51458.2022.00312}

\bibitem[{Vo et~al.(2026)Vo, Pham, Pham, and Nguyen}]{vo_benchmarkscores_2026}
Vo VP, Pham LPC, Pham TD, et~al (2026) Beyond benchmark scores: an analysis of
  resolution, spatial structure, illumination, and seed sensitivity in
  training-free industrial anomaly localization on mvtec ad 2. IEEE Access
  14:145972--145991. \doi{10.1109/ACCESS.2026.3735579},
  \urlprefix\url{https://ieeexplore.ieee.org/document/11701006/}

\bibitem[{Wang et~al.(2024{\natexlab{a}})Wang, Zhu, Gao, Gan, Zhang, Gu, Qian,
  Chen, and Ma}]{zPQQXKRUQ}
Wang C, Zhu W, Gao BB, et~al (2024{\natexlab{a}}) Real-iad: A real-world
  multi-view dataset for benchmarking versatile industrial anomaly detection.
  In: Proceedings of the IEEE/CVF Conference on Computer Vision and Pattern
  Recognition, pp 22883--22892, \doi{10.1109/cvpr52733.2024.02159}

\bibitem[{Wang et~al.(2021)Wang, Han, Ding, and Huang}]{zLI6S5SIP}
Wang G, Han S, Ding E, et~al (2021) Student-teacher feature pyramid matching
  for anomaly detection. In: Proceedings of the British Machine Vision
  Conference (BMVC), \doi{10.5244/C.35.349}

\bibitem[{Wang et~al.(2024{\natexlab{b}})Wang, Wang, Hao, Yin, Huang, Xu, and
  Liu}]{wang_incremental_2024}
Wang J, Wang X, Hao R, et~al (2024{\natexlab{b}}) Incremental template
  neighborhood matching for {3D} anomaly detection. Neurocomputing 581:127483.
  \doi{10.1016/j.neucom.2024.127483}

\bibitem[{Wang et~al.(2026{\natexlab{a}})Wang, Yue, Guo, and
  Yu}]{wang_iec3dimad_2026}
Wang M, Yue M, Guo B, et~al (2026{\natexlab{a}}) Iec3d-imad: a real-world 3d
  dataset of industrial equipment components for imbalanced micro anomaly
  detection. In: 2026 41st Youth Academic Annual Conference of Chinese
  Association of Automation (YAC). IEEE, Changsha, China, pp 1905--1910,
  \doi{10.1109/YAC71005.2026.11615442},
  \urlprefix\url{https://ieeexplore.ieee.org/document/11615442/}

\bibitem[{Wang et~al.(2026{\natexlab{b}})Wang, Hu, Liu, Wang, Wang, Xu, Liu,
  and Chen}]{zKVPSCZM2}
Wang S, Hu Y, Liu X, et~al (2026{\natexlab{b}}) "stones from other hills can
  polish jade": Zero-shot anomaly synthesis via cross-domain anomaly injection.
  IEEE Trans Image Process 35:3662--3674. \doi{10.1109/TIP.2026.3675432}

\bibitem[{Wang et~al.(2023)Wang, Peng, Zhang, Yi, Wang, and Wang}]{zDUQW6DZ2}
Wang Y, Peng J, Zhang J, et~al (2023) Multimodal industrial anomaly detection
  via hybrid fusion. In: 2023 IEEE/CVF Conference on Computer Vision and
  Pattern Recognition (CVPR), pp 8032--8041, \doi{10.1109/CVPR52729.2023.00776}

\bibitem[{Wu et~al.(2026)Wu, Lu, Lu, He, Sun, Wang, Han, and Yu}]{zF9SVPF8D}
Wu W, Lu Z, Lu Z, et~al (2026) Improving anomaly detection with
  foundation-model synthesis and wavelet-domain attention. Neural Netw
  200:108859. \doi{10.1016/j.neunet.2026.108859}

\bibitem[{Xiang et~al.(2025)Xiang, Huang, Gao, Ye, and Xu}]{zCHGVPFTJ}
Xiang A, Huang Z, Gao X, et~al (2025) Bridgenet: a unified multimodal framework
  for bridging 2d and 3d industrial anomaly detection. In: Proceedings of the
  33rd ACM International Conference on Multimedia, pp 1579--1587,
  \doi{10.1145/3746027.3755261}

\bibitem[{Xu et~al.(2025)Xu, Lo, Safaei, Patel, and
  Dwivedi}]{xu_anomalyov_2025}
Xu J, Lo SY, Safaei B, et~al (2025) Towards zero-shot anomaly detection and
  reasoning with multimodal large language models. In: Proceedings of the
  IEEE/CVF Conference on Computer Vision and Pattern Recognition, pp
  20370--20382, \doi{10.1109/CVPR52734.2025.01897}

\bibitem[{Yang et~al.(2026)Yang, Hu, Wang, Hong, Wang, Wang, Song, and
  Liu}]{yang_bclipader_2026}
Yang H, Hu K, Wang H, et~al (2026) Bclip-ader: a bayesian prompt contrastive
  language-image pretraining method for catenary component anomaly detection in
  electrified railways. IEEE Transactions on Transportation Electrification
  12(5):7522--7534. \doi{10.1109/TTE.2026.3689522},
  \urlprefix\url{https://ieeexplore.ieee.org/document/11503450/}

\bibitem[{Yao et~al.(2026)Yao, Qian, Shi, Song, and Zhang}]{zGNJ5X9LQ}
Yao X, Qian Z, Shi C, et~al (2026) Mmr-ad: a large-scale multimodal dataset for
  benchmarking general anomaly detection with multimodal large language models.
  In: Proceedings of the IEEE/CVF Conference on Computer Vision and Pattern
  Recognition, pp 43072--43082

\bibitem[{You et~al.(2022)You, Cui, Shen, Yang, Lu, Zheng, and Le}]{zUGG5YTME}
You Z, Cui L, Shen Y, et~al (2022) A unified model for multi-class anomaly
  detection. In: Proceedings of the Advances in Neural Information Processing
  Systems (NeurIPS), pp 4571--4584, \doi{10.52202/068431-0330}

\bibitem[{Yuan et~al.(2026)Yuan, Li, Wang, and Zhang}]{yuan_conformal_2026}
Yuan S, Li J, Wang C, et~al (2026) Conformal machine learning for reliable
  anomaly detection in industrial cyber-physical systems. Reliability
  Engineering \& System Safety 274:112417. \doi{10.1016/j.ress.2026.112417},
  \urlprefix\url{https://linkinghub.elsevier.com/retrieve/pii/S0951832026002334}

\bibitem[{Zavrtanik et~al.(2021)Zavrtanik, Kristan, and Skocaj}]{zSTGFXKJ7}
Zavrtanik V, Kristan M, Skocaj D (2021) Draem -- a discriminatively trained
  reconstruction embedding for surface anomaly detection. In: 2021 IEEE/CVF
  International Conference on Computer Vision (ICCV), pp 8310--8319,
  \doi{10.1109/ICCV48922.2021.00822}

\bibitem[{Zeiser et~al.(2023)Zeiser, Özcan, Van~Stein, and
  Bäck}]{zeiser_evaluation_2023}
Zeiser A, Özcan B, Van~Stein B, et~al (2023) Evaluation of deep unsupervised
  anomaly detection methods with a data-centric approach for on-line
  inspection. Comput Ind 146:103852. \doi{10.1016/j.compind.2023.103852}

\bibitem[{Zhang et~al.(2023{\natexlab{a}})Zhang, Zhong, and
  Dian}]{zhang_rethinking_2023}
Zhang N, Zhong Y, Dian S (2023{\natexlab{a}}) Rethinking unsupervised texture
  defect detection using {PCA}. Opt Lasers Eng 163:107470.
  \doi{10.1016/j.optlaseng.2022.107470}

\bibitem[{Zhang et~al.(2023{\natexlab{b}})Zhang, Li, Li, Huang, Shan, and
  Chen}]{zF4QL5X2B}
Zhang X, Li S, Li X, et~al (2023{\natexlab{b}}) Destseg: Segmentation guided
  denoising student-teacher for anomaly detection. In: Proceedings of the
  IEEE/CVF Conference on Computer Vision and Pattern Recognition (CVPR), pp
  3914--3923, \doi{10.1109/cvpr52729.2023.00381}

\bibitem[{Zhang et~al.(2024)Zhang, Xu, and Zhou}]{zhang_realnet_2024}
Zhang X, Xu M, Zhou X (2024) {RealNet}: a feature selection network with
  realistic synthetic anomaly for anomaly detection. In: 2024 {IEEE}/{CVF}
  {Conference} on {Computer} {Vision} and {Pattern} {Recognition} ({CVPR}).
  IEEE, Seattle, WA, USA, pp 16699--16708, \doi{10.1109/CVPR52733.2024.01580}

\bibitem[{Zhang et~al.(2023{\natexlab{c}})Zhang, Zhao, Zhang, Sun, and
  Chen}]{zU84U7WF6}
Zhang Z, Zhao Z, Zhang X, et~al (2023{\natexlab{c}}) Industrial anomaly
  detection with domain shift: a real-world dataset and masked multi-scale
  reconstruction. Comput Ind 151:103990. \doi{10.1016/j.compind.2023.103990}

\bibitem[{Zhang et~al.(2026)Zhang, Zhong, Liu, Jiang, Chen, Gao, and
  Jiang}]{zhang_maskdiffusion_2024}
Zhang Z, Zhong Z, Liu J, et~al (2026) {Mask-Attention Regularized Blended
  Diffusion for Controllable Industrial Defect Generation}. In: 2026 9th
  International Conference on Computer Information Science and Application
  Technology (CISAT). IEEE, Hangzhou, China, pp 284--287,
  \doi{10.1109/CISAT71030.2026.11682585}

\bibitem[{Zhao et~al.(2026)Zhao, Zhuang, Zhi, Lv, Yang, and
  Zhang}]{zhao_bpmf_2026}
Zhao Y, Zhuang X, Zhi Y, et~al (2026) Bpmf: bidirectional prediction by
  multi-scale features for multimodal industrial anomaly detection. In: ICASSP
  2026 - 2026 IEEE International Conference on Acoustics, Speech and Signal
  Processing (ICASSP). IEEE, Barcelona, Spain, pp 3671--3675,
  \doi{10.1109/ICASSP55912.2026.11463000},
  \urlprefix\url{https://ieeexplore.ieee.org/document/11463000/}

\bibitem[{Zhou et~al.(2026{\natexlab{a}})Zhou, Chen, Li, Xie, Zhou, Li, Wang,
  and Wu}]{zhou_mswaclip_2026}
Zhou L, Chen L, Li T, et~al (2026{\natexlab{a}}) Mswa-clip: multi-scale window
  attention adaptation of clip for zero-shot industrial anomaly detection. In:
  2026 41st Youth Academic Annual Conference of Chinese Association of
  Automation (YAC). IEEE, Changsha, China, pp 2497--2501,
  \doi{10.1109/YAC71005.2026.11616192},
  \urlprefix\url{https://ieeexplore.ieee.org/document/11616192/}

\bibitem[{Zhou et~al.(2023)Zhou, Li, Jiang, Wang, Zhou, Zhang, and
  Zhao}]{zIGZAHUWU}
Zhou Q, Li W, Jiang L, et~al (2023) Pad: A dataset and benchmark for
  pose-agnostic anomaly detection. In: Advances in Neural Information
  Processing Systems, pp 44558--44571, \doi{10.52202/075280-1930}

\bibitem[{Zhou et~al.(2024)Zhou, Pang, Tian, He, and Chen}]{zR6DYHXEF}
Zhou Q, Pang G, Tian Y, et~al (2024) Anomalyclip: Object-agnostic prompt
  learning for zero-shot anomaly detection. In: Proceedings of the
  International Conference on Learning Representations (ICLR)

\bibitem[{Zhou et~al.(2026{\natexlab{b}})Zhou, Zhao, Zeng, Luo, Liang, and
  Wu}]{zhou_raipp_2026}
Zhou Y, Zhao J, Zeng D, et~al (2026{\natexlab{b}}) Raipp: anchoring visual
  drift via foundation model priors for unsupervised incremental anomaly
  detection. Pattern Recognition 180:114367.
  \doi{10.1016/j.patcog.2026.114367},
  \urlprefix\url{https://linkinghub.elsevier.com/retrieve/pii/S0031320326013324}

\bibitem[{Zhu et~al.(2025)Zhu, Wang, Zhou, Wang, Pan, Zhang, Chen, Cheng, Gao,
  Zhang, Gan, Wang, Chen, Qian, Chi, Peng, and Ma}]{zhu_real-iad_2025}
Zhu W, Wang L, Zhou Z, et~al (2025) {Real-IAD D3}: A real-world
  {2D/pseudo-3D/3D} dataset for industrial anomaly detection. In: Proceedings
  of the IEEE/CVF Conference on Computer Vision and Pattern Recognition. IEEE,
  Nashville, TN, USA, pp 15214--15223, \doi{10.1109/CVPR52734.2025.01417}

\bibitem[{Zhu et~al.(2026)Zhu, Wang, Gao, Zhang, Jiang, Hu, Gan, Wang, Zhou,
  Zhang, Cheng, Pan, Peng, Chi, and Ma}]{zhu_realiad_variety_2026}
Zhu W, Wang C, Gao BB, et~al (2026) Real-iad variety: pushing industrial
  anomaly detection dataset to a modern era. Pattern Recognition 178:113354.
  \doi{10.1016/j.patcog.2026.113354},
  \urlprefix\url{https://linkinghub.elsevier.com/retrieve/pii/S0031320326003195}

\bibitem[{Zou et~al.(2022)Zou, Jeong, Pemula, Zhang, and Dabeer}]{z8SKHIXN4}
Zou Y, Jeong J, Pemula L, et~al (2022) Spot-the-difference self-supervised
  pre-training for anomaly detection and segmentation. In: Proceedings of the
  European Conference on Computer Vision (ECCV), pp 392--408,
  \doi{10.1007/978-3-031-20056-4_23}

\end{thebibliography}

\end{document}